%% file: paper.tex
\RequirePackage{fix-cm}
\documentclass[10pt]{hy}
\usepackage{lmodern}

\usepackage{amsmath,amssymb,amsthm,mathtools}
\usepackage{array,tabularx,longtable,enumitem,float,tikz,placeins,needspace}
\floatstyle{plaintop}
\newfloat{algorithm}{tbp}{loa}
\floatname{algorithm}{Algorithm}
\usetikzlibrary{arrows.meta,positioning,fit,calc}
\usepackage{listings}
\setcitestyle{square,comma,numbers,sort&compress}
\setlist[itemize]{leftmargin=*,itemsep=3pt,topsep=3pt}
\setlist[enumerate]{leftmargin=*,itemsep=3pt,topsep=3pt}
\definecolor{flowblue}{HTML}{0052D9}
\definecolor{flowteal}{HTML}{008B8B}
\definecolor{floworange}{HTML}{D87B22}
\newcommand{\method}{\mbox{Multi-Turn FlowBalance}}
\newcommand{\flowrl}{\mbox{Multi-Turn FlowRL}}
\newcommand{\pref}{\pi_{\mathrm{ref}}}
\newcommand{\pold}{\pi_{\mathrm{old}}}
\newcommand{\E}{\mathbb{E}}
\newcommand{\Var}{\operatorname{Var}}
\newcommand{\Cov}{\operatorname{Cov}}
\newcommand{\KL}{\operatorname{KL}}
\newcommand{\sg}{\operatorname{sg}}
\newcommand{\sign}{\operatorname{sgn}}

\newcommand{\code}[1]{\texttt{\detokenize{#1}}}

\newtheorem{theorem}{Theorem}
\newtheorem{proposition}[theorem]{Proposition}

\newtheorem{corollary}[theorem]{Corollary}
\theoremstyle{remark}

\title{Multi-Turn FlowBalance: Outcome-Grounded Self-Improvement for Interactive Agents}
\author[1,\dagger]{Kishan Panaganti}
\author[1,2]{Zixun Huang}
\author[1]{Haitao Mi}
\author[1]{Leowei Liang}
\affiliation[1]{Tencent Hunyuan}
\affiliation[2]{University of Pennsylvania}
\contribution{\textsuperscript{\(\dagger\)}Project lead}
\projectlinks{Code: \url{https://github.com/Tencent-Hunyuan/Multi-Turn_FlowBalance}}
\input{sections/abstract}
\hypersetup{pdftitle={Multi-Turn FlowBalance: Outcome-Grounded Self-Improvement for Interactive Agents},pdfauthor={Kishan Panaganti, Zixun Huang, Haitao Mi, Leowei Liang}}
\begin{document}
\thispagestyle{firstheader}
\maketitle
\pagestyle{plain}
\input{sections/introduction}
\input{sections/method}
\input{sections/experiments}
\FloatBarrier
\input{sections/theory}
\input{sections/theory_statistical}
\FloatBarrier
\input{sections/related_work}
\input{sections/conclusion}
{\fontsize{9}{10.8}\selectfont
\setlength{\bibsep}{0.5pt}
\bibliographystyle{plainnat}
\bibliography{paper}
}
\clearpage
\appendix
\input{sections/appendix_theory}

\input{sections/appendix_statistical}
\input{sections/appendix_statistical_checks}
\input{sections/appendix_causal_feasibility}
\input{sections/appendix_setup}
\input{sections/appendix_dynamics_x22}
\input{sections/appendix_qualitative}
\end{document}

%% file: sections/abstract.tex
\abstract{
Multi-turn reasoning agents must coordinate information gathering and action execution to complete a task. Learning from their own interactions requires preserving episode-level feedback across long histories that mix policy actions with environment observations. We introduce \textbf{\method} and \textbf{Multi-Turn FlowRL} for outcome-grounded self-improvement. Both methods score only policy actions against a frozen reference, construct targets from complete episodes of the same task, and carry those targets into training segments through fixed group offsets and action-token weights. FlowRL uses terminal outcomes alone; FlowBalance adds guidance held fixed during each update. On finite interaction trees with fixed dynamics and terminal scores, we prove an exact improvement identity for the ideal outcome-only target, bound outcome degradation quadratically in residual guidance misalignment, and quantify the effects of episode segmentation. Across eight ALFWorld and AppWorld model--environment settings, a flow method leads every comparison with matched training budgets. FlowRL improves task success over group relative policy optimization (GRPO) by up to \textbf{4.69 percentage points on ALFWorld} and \textbf{5.91 points on AppWorld}. FlowBalance also improves on GRPO in AppWorld settings where competing baselines collapse. Focused behavioral studies show fewer state revisits with action-score normalization, successful completion of workflows left unfinished by baselines, and lower interaction cost. Together, these results support learning complete reasoning and execution strategies from agents' own outcomes.
}

%% file: sections/introduction.tex
\section{Introduction}
\label{sec:intro}
Multi-turn reasoning requires an agent to gather information, choose actions, and use the resulting observations to complete a task. One complete sequence of actions and observations forms an episode. A useful strategy must coordinate these decisions: individually valid commands can leave the goal unmet, and declaring completion does not establish that the requested state has been reached. We study reasoning through this interaction process, where later decisions depend on earlier observations and success requires the complete workflow to satisfy the task.

The agent's own attempts provide experience for self-improvement~\citep{wang2026antipersistence}. Feedback at the end of an episode distinguishes outcomes without requiring an expert action sequence, but evaluates many decisions together without labeling each turn's contribution. Outcome-based methods such as group relative policy optimization (GRPO) use this feedback to improve the policy~\citep{shao2024deepseekmath}. Additional guidance available during training can refine preferences among sampled interactions. Its usefulness depends on how those preferences relate to the task outcome. The learning objective must connect both sources of information to complete interaction strategies.

Extending learning from a complete response to an interactive episode requires accounting for two issues. First, the policy chooses actions, while the environment supplies observations. Action probabilities depend on those observations, but the environment's response law is fixed for a given history and action. Second, long histories may be divided for training, separating early information gathering from task completion. Computing task-group statistics within individual training segments (rows) or microbatches can change an episode's target, and fitting the segments separately can change its loss even if the target is retained. The extension must therefore specify both which tokens are scored and how complete-episode feedback is carried into training.

\input{figures/overview}

\Needspace{7\baselineskip}
\paragraph{Research question.}
\emph{How can agents learn better multi-turn strategies from their own interaction experience while keeping complete task outcomes as the basis for improvement?}
We seek an objective that uses training-time guidance, respects fixed environment dynamics, and preserves each episode's target when its history is divided for training.

Flow-based learning compares the probabilities that a policy and a frozen reference assign to sampled solutions, and fits these comparisons to targets derived from terminal outcomes~\citep{zhu2025flowrl}. FlowBalance combines verifier feedback with training-time guidance for self-improvement in mathematical reasoning~\citep{huang2026flowbalance}. This distributional view makes the complete solution the unit of comparison. Here we develop its interactive counterpart, in which a solution includes actions interleaved with environment observations.

We introduce \textbf{\method} and \textbf{Multi-Turn FlowRL} through a common multi-turn construction. We score policy actions relative to a frozen reference and convert histories into training rows. Task and episode identifiers let us aggregate masked scores over each complete interaction and compute its energy and task-group offset before policy-loss fitting. Every row receives these quantities and is weighted by its share of the episode's action tokens. FlowRL fits this objective using terminal outcomes alone. FlowBalance adds guidance for the sampled actions to the episode energy, with its contribution determined by the sign of the terminal advantage. The acting policy requires no guidance at evaluation time. Section~\ref{sec:method} defines the complete objectives and Algorithm~\ref{alg:method} gives the training procedure.

\paragraph{Improvement through controllable decisions.}
Our theory studies an ideal target distribution over interactions that a policy can generate under fixed environment dynamics. For FlowRL, the improvement in expected terminal score equals a positive multiple of the sum of two weighted divergences between target and reference. The score function is fixed, and improvement is strict exactly when policy decisions can change its expectation. This identity compares the ideal target with the frozen reference; the experiments compare trained policies with trained GRPO.

Guidance changes preferences among available actions. We characterize its local effect through agreement between guidance and outcome continuation scores at the agent's decision points, accounting for future action lengths. Correlation over complete transcripts is insufficient because environment randomness can make both scores vary together even when they favor opposing actions. For finite guidance strength, we bound the possible decrease in expected score quadratically in the residual misalignment after removing outcome-aligned and policy-independent components (Theorem~\ref{thm:finite-guidance-anchoring}). A complementary stability result bounds target changes and population objective loss under score perturbations (Theorem~\ref{thm:causal-energy-stability}). These results specify how the quality and strength of guidance affect the outcome-grounded target.

The training representation introduces a separate source of error. An exact loss decomposition identifies the additional penalty from fitting episode rows independently. If rows preserve conditional action log-ratios, partition action tokens, and are weighted by token shares, action-token averaging preserves the complete-episode gradient with the same fixed offset at reference initialization. A further bound relates expected terminal score to population fitting error and data coverage. The theory therefore distinguishes the target's outcome preferences from the errors involved in learning them. Its guarantees concern the stated population targets and fitting conditions, rather than convergence of the neural training procedure.

\paragraph{Task completion across interactive environments.}
ALFWorld and AppWorld test household manipulation and application workflows~\citep{shridhar2021alfworld,trivedi2024appworld}. We compare with GRPO and interactive adaptations of OPSD, RLSD, and SDPO~\citep{zhao2026opsd,yang2026rlsd,hubotter2026sdpo}. Across the eight main model--environment settings, FlowBalance and FlowRL have mean relative gains over GRPO of \textbf{12.3\%} and \textbf{16.3\%}, respectively.\footnote{We compute each relative change from the displayed method and GRPO means, then average the eight changes with equal weights before rounding. For percentage-point gains, we average the signed differences in success rates.} The corresponding success-rate gains are \textbf{1.81} and \textbf{3.36 percentage points}. A flow method leads every comparison with matched training budgets. Guidance remains task-dependent: FlowBalance trails both FlowRL and GRPO on AppWorld/Qwen3-8B, so its benefit is not uniform across backbones.

FlowBalance also maintains task completion in settings where OPSD collapses. On AppWorld/Qwen3.5-4B, OPSD collapses to \textbf{0.00\%} success, while FlowBalance reaches \textbf{$57.79\pm1.90\%$}. On Qwen3.5-9B, FlowBalance reaches \textbf{$67.86\pm0.68\%$}; the 17.41\% OPSD result from a ten-update run evaluated just before collapse is marked separately from matched-budget comparisons. FlowBalance exceeds RLSD and SDPO on both backbones, with smaller reported three-run standard deviations. Training histories provide another measure of consistency: all \textbf{twelve FlowBalance runs} in the four AppWorld comparisons with complete histories improve mean reward between their initial and final five updates (Appendix~\ref{app:completed-training}).

Execution analyses show how these gains appear in complete workflows. On ALFWorld/Qwen3.5-4B, action-token averaging improves success in all ten matched FlowBalance pairs and reduces recorded-state revisits on average. A selected FlowRL clean-and-place trace finishes in \textbf{six commands}, while GRPO remains unsuccessful after twenty (Figure~\ref{fig:actions-case}). On AppWorld/Qwen3.5-9B, FlowBalance combines higher success with \textbf{31.1\% fewer episodes reaching the turn limit} and \textbf{11.9\% fewer total interaction turns per successful rollout} than GRPO. This cost includes turns spent on failed attempts. Repeated evaluations also show complete workflows executed successfully across multiple sampled attempts (Appendix~\ref{app:all-results}).

\paragraph{Contributions.}
We make three contributions toward outcome-grounded self-improvement:
\begin{enumerate}
\item \textbf{Flow learning for multi-turn reasoning and execution.}
Observations condition later actions but are not policy outputs, and fitting separate history segments can change the comparison between complete episodes. We construct action-only scores and retain task and episode identifiers during history conversion. These identifiers let us recover complete-episode scores, compute offsets over the full group of sibling episodes, and fit rows with inherited episode targets and action-token weights. This gives Multi-Turn FlowRL for outcome-only learning and Multi-Turn FlowBalance with training-time guidance (Section~\ref{sec:method}).

\item \textbf{A theory of causal improvement, guidance, and episode fitting.}
We prove an exact improvement identity for the ideal outcome-only target and bound finite guidance harm quadratically in residual misalignment. Score-stability bounds, an exact row-loss decomposition, and a conditional fitting bound quantify errors from imperfect scores and episode segmentation (Sections~\ref{sec:theory} and~\ref{sec:score-uncertainty}).

\item \textbf{Improved task completion and consistent learning across environments.}
Across eight settings, a flow method leads every matched-budget comparison. FlowBalance maintains successful learning in settings with severe baseline collapse, and all twelve runs in the four complete-history AppWorld comparisons improve mean reward from the initial to the final five updates. Normalization studies, repeated task completion, and execution costs connect the success gains to learned interaction behavior (Section~\ref{sec:experiments}).
\end{enumerate}

%% file: figures/overview.tex
\begin{figure}[t]
\centering
\begin{tikzpicture}[
  font=\fontsize{8.5}{10.5}\selectfont\sffamily,
  note/.style={anchor=north west,align=left,inner sep=0pt},
  arrow/.style={-{Latex[length=1.8mm]},line width=.75pt},
  action/.style={draw=flowblue!35,fill=flowblue!7,rounded corners=2pt,
    minimum height=.48cm,text width=2.05cm,align=center,inner sep=3pt},
  context/.style={draw=black!14,fill=black!3,rounded corners=2pt,
    minimum height=.48cm,text width=2.35cm,align=center,inner sep=3pt}
]
\path[use as bounding box] (0,0) rectangle (16.10,8.60);
\node[anchor=south west,inner sep=0pt] at (.61,3.70)
  {\includegraphics[width=9.12cm]{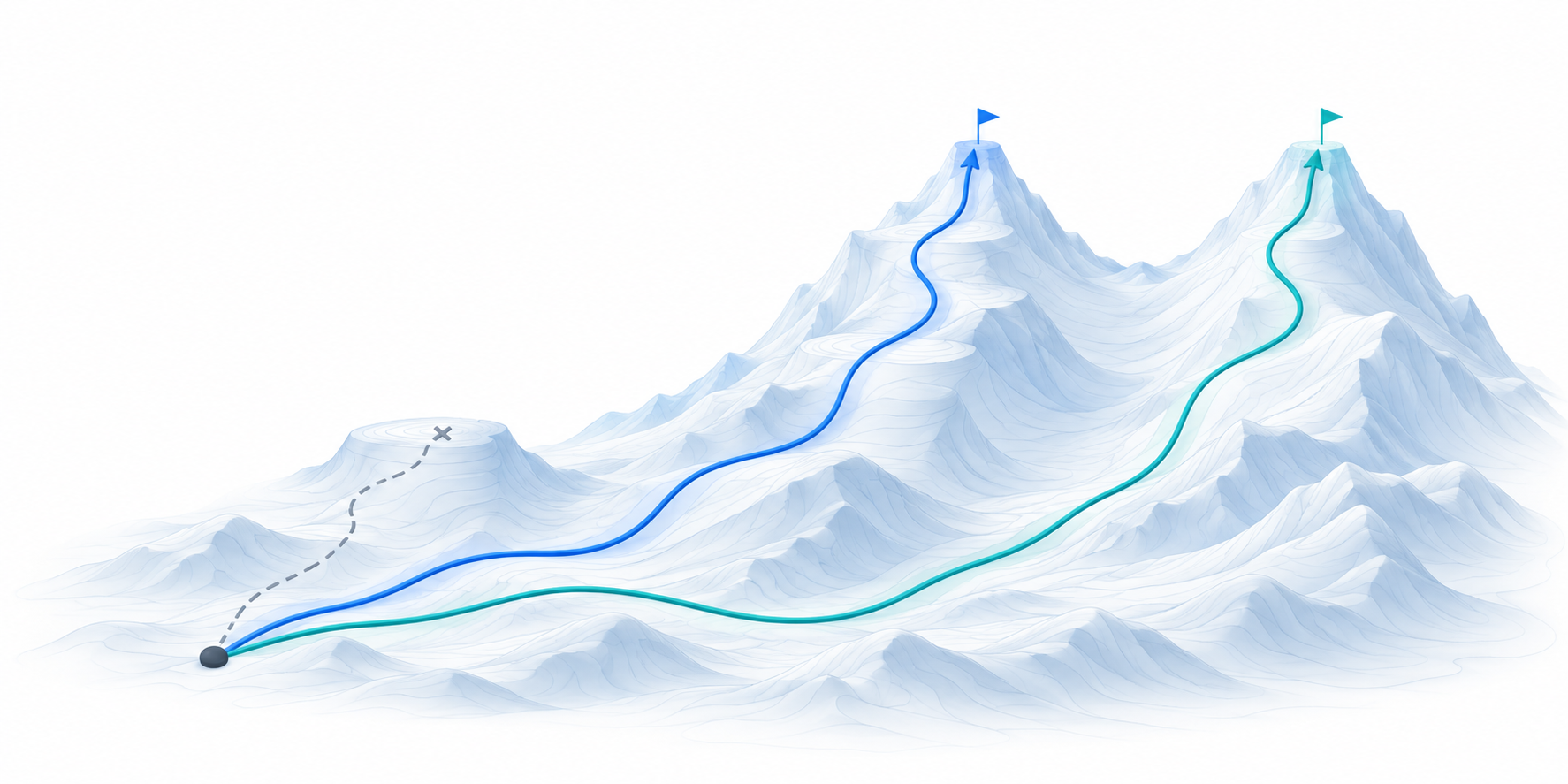}};
\node[note,font=\small\sffamily\bfseries] at (.45,8.50)
  {Learn strategies that finish the task};
\draw[arrow,black!50] (.47,4.18)--(.47,7.90);
\node[rotate=90,anchor=south,text=black!65] at (.31,6.02)
  {Final task outcome};
\node[anchor=center,inner sep=1.5pt,fill=white,text=black!80] at (7.16,8.02)
  {\textbf{Verified task completion}};
\node[note,text width=3.15cm,text=black!70] at (1.03,6.69)
  {Valid actions,\\unmet task goal};
\draw[arrow,black!45] (2.64,6.05)--(3.14,5.83);
\node[note,text=flowblue,fill=white,inner sep=2pt] at (4.04,7.15)
  {\textbf{FlowRL}};
\node[note,text=flowteal,fill=white,inner sep=2pt] at (7.36,6.93)
  {\textbf{FlowBalance}};
\node[anchor=north west,inner sep=0pt,text=black!65] at (1.14,4.10)
  {Initial policy};
\node[anchor=center,inner sep=0pt,text=black!70] at (5.08,3.57)
  {Routes show policy improvement across complete episodes};
\draw[black!15,line width=.6pt] (9.92,.25)--(9.92,8.45);
\node[note,font=\small\sffamily\bfseries] at (10.25,8.50)
  {Preserve the complete interaction};
\node[note,text width=5.55cm] at (10.25,7.97)
  {Goal: clean the object, then put it back.};
\node[anchor=center,text=flowblue] at (11.42,7.30) {\textbf{Policy actions}};
\node[anchor=center,text=black!65] at (14.45,7.30) {Environment context};
\foreach \y/\a/\o in {6.76/Locate/Location,6.00/Take/Inventory,5.24/Clean/Object state,4.48/Place/Resulting state}{
  \node[action] at (11.42,\y) {\a};
  \node[context] at (14.45,\y) {\o};
  \draw[arrow,black!35] (12.65,\y)--(13.08,\y);
}
\draw[arrow,black!32] (15.77,6.65)--(15.92,6.65)--(15.92,6.32)--(10.16,6.32)--(10.16,6.00)--(10.18,6.00);
\draw[arrow,black!32] (15.77,5.89)--(15.92,5.89)--(15.92,5.56)--(10.16,5.56)--(10.16,5.24)--(10.18,5.24);
\draw[arrow,black!32] (15.77,5.13)--(15.92,5.13)--(15.92,4.80)--(10.16,4.80)--(10.16,4.48)--(10.18,4.48);
\node[anchor=center,draw=flowteal!35,fill=flowteal!6,rounded corners=2pt,
  text width=5.28cm,align=center,inner sep=5pt] at (13.13,3.58)
  {\textbf{One terminal check judges the whole sequence.}};
\draw[draw=flowblue!24,fill=flowblue!3,rounded corners=3pt] (.45,1.83) rectangle (4.91,3.17);
\node[note,text=flowblue,font=\small\sffamily\bfseries] at (.65,2.96) {Multi-Turn FlowRL};
\node[anchor=center] at (2.68,2.49) {$E=\eta A$};
\node[anchor=center,text=black!70] at (2.68,2.08) {Learn from terminal outcomes};
\draw[draw=flowteal!28,fill=flowteal!4,rounded corners=3pt] (5.11,1.83) rectangle (9.57,3.17);
\node[note,text=flowteal,font=\small\sffamily\bfseries] at (5.31,2.96) {Multi-Turn FlowBalance};
\node[anchor=center] at (7.34,2.49) {$E=\eta A+\beta G\,\sign(A)$};
\node[anchor=center,text=black!70] at (7.34,2.08) {Add training-only guidance};
\node[note,text width=9.10cm,text=black!70] at (.45,1.49)
  {$E$: target energy. $A$: relative terminal outcome.\\
   $G$: guidance score held fixed during the update.\\
   $\eta,\beta$: weights. $\sign(A)$: the sign of $A$.};
\node[note,text width=5.55cm,font=\small\sffamily\bfseries] at (10.25,2.93)
  {Split the history, keep its target};
\node[action,text width=2.18cm] at (11.55,2.21) {Locate \quad Take};
\node[action,text width=2.18cm] at (14.45,2.21) {Clean \quad Place};
\node[anchor=north,text=black!60] at (11.55,1.86) {Training row 1};
\node[anchor=north,text=black!60] at (14.45,1.86) {Training row 2};
\node[note,text width=5.55cm] at (10.25,1.35)
  {Score and normalize only the action tokens.\\[3pt]
   Aggregate rows by episode to compute the shared task offset. Every row uses its episode target.};
\end{tikzpicture}
\caption{\textbf{Learn strategies that finish the task.} The mountain schematically illustrates the final task outcomes of complete interaction strategies. The low plateau represents valid actions that still leave the task goal unmet. FlowRL learns from terminal outcomes, while FlowBalance adds guidance during training. The energy expressions specify target components; the complete objectives also use action-only scores, task-group offsets, and weighted row fitting (Section~\ref{sec:method}). The right panel shows how an interaction enters training. Observations provide context for choosing actions, and one terminal check evaluates the complete sequence. The outcome advantage $A$ and guidance score $G$ are standardized within the group of episodes sampled for the same task. After history conversion, we aggregate the masked row scores by episode and compute the target energy and shared offset over the complete task group. Each row receives these quantities before policy-loss fitting. Guidance scores are held fixed during the policy update and are used only during training.}
\label{fig:overview}
\end{figure}

%% file: sections/method.tex
\section{Outcome-Grounded Learning from Interactive Experience}
\label{sec:method}

\subsection{Interaction, terminal feedback, and action scores}
A clean-and-place task requires the agent to locate an object, take it, clean it, and return it to the required receptacle. The evaluator judges whether the final state satisfies the task. Between commands, the agent receives observations that inform its next decision. Our objective compares the outcomes of complete interactions and assigns likelihood scores to the actions chosen by the policy. Figure~\ref{fig:actions-case} gives a recorded six-action example.

For a task $x$, let $h_t$ be the interaction history before decision $t$, with $h_0$ containing the task and initial context. The agent samples an action string $a_t\sim\pi_\theta(\cdot\mid h_t)$, and the environment supplies an observation according to $P(o_{t+1}\mid h_t,a_t)$. An episode $\xi=(h_0,a_0,o_1,\ldots,a_{T-1},o_T)$ contains $T$ decisions and ends at task completion or a protocol-defined limit. The evaluator returns terminal utility $R(\xi)$. We distinguish the binary task-success metric from the possibly multi-valued terminal utility used during training.

An agent's completion command does not determine task success. The evaluator still checks whether the requested state has been reached. This distinction matters because two interactions can both terminate normally and execute without errors while satisfying different parts of the task.

For each task, we sample a group $\mathcal G_x=\{\xi_i\}_{i=1}^K$ of $K$ episodes under the rollout policy $\pold$. With a positive numerical stabilizer $\epsilon$, we standardize the terminal utilities within this group and hold the resulting advantages fixed during the policy update:
\begin{equation}
 \overline R_x=K^{-1}\sum_iR(\xi_i),\quad
 \sigma_x^2=K^{-1}\sum_i(R(\xi_i)-\overline R_x)^2,\qquad
 A_i=\frac{R(\xi_i)-\overline R_x}{\sigma_x+\epsilon}.
 \label{eq:advantage}
\end{equation}
If every episode in the group has the same terminal utility, $A_i=0$ for every episode. The algorithm therefore uses no outcome preference among these episodes.

Let $y_{ik}$ be token $k$ in the serialized history of episode $i$, and let $h_{ik}$ be its conditioning prefix. The mask $M_{ik}\in\{0,1\}$ identifies trainable action tokens, and $L_i=\sum_k M_{ik}$ counts those tokens. The equations below assume $L_i>0$. For a frozen reference policy $\pref$ and a length exponent $\alpha$, define the policy-to-reference log-ratio and its normalized score by
\begin{equation}
 \ell_i(\theta)=\sum_kM_{ik}\log\frac{\pi_\theta(y_{ik}\mid h_{ik})}{\pref(y_{ik}\mid h_{ik})},
 \qquad q_i^{(\alpha)}(\theta)=\frac{\ell_i(\theta)}{L_i^\alpha}.
 \label{eq:action-logratio}
\end{equation}
The reference $\pref$ is a fixed copy of the policy at the start of training. Environment observations, prompts, and other excluded tokens remain in the conditioning context. They contribute neither to the loss nor to the action-token count. In the cleaning example, the commands contribute to the action score, while the intervening environment text supplies information for choosing the next command. Adding observation text therefore leaves the normalization denominator unchanged, although it can change the policy's conditional predictions.

The exponent $\alpha$ determines how action length affects the score. Setting $\alpha=0$ gives a summed log-ratio, whereas $\alpha=1$ gives its average over action tokens. We normalize only the log-ratio. The terminal energy defined below is not divided by length. Length normalization already appears in single-response FlowRL~\citep{zhu2025flowrl}. Our construction identifies which tokens enter that normalization in an interactive history and examines how it changes the objective when an episode is divided for training.

\subsection{Episode targets and task-group offsets}
The target compares complete episodes even when their histories require several training rows. The outcome-dependent guidance energy from single-response FlowBalance~\citep{huang2026flowbalance} supplies one component of this construction. Let $s_i$ be the guidance score of episode $i$, held fixed during the update. Write $\overline s_x$ and $\sigma_{s,x}$ for its group mean and standard deviation, with variance computed using divisor $K$. The main comparisons standardize guidance within the task group. For numerical stability, set $\widehat\sigma_{s,x}=\sigma_{s,x}$ when $\sigma_{s,x}\ge10^{-8}$ and $\widehat\sigma_{s,x}=1$ otherwise. For outcome weight $\eta>0$ and guidance weight $\beta\ge0$, define
\begin{equation}
 G_i=\frac{s_i-\overline s_x}{\widehat\sigma_{s,x}},\qquad
 E_i=\eta A_i+\beta G_i\sign(A_i).
 \label{eq:energy}
\end{equation}
Here $\sign(A_i)$ is $1$, $0$, or $-1$ according to the sign of the advantage. It reverses the guidance contribution on episodes with negative advantages and removes it when $A_i=0$. This rule does not ensure that an arbitrarily large guidance term preserves the ordering induced by terminal outcomes.

\paragraph{Comparison within a complete task group.}
An ideal objective fits each complete episode as a single unit. For log-ratio scale $\tau>0$, let $d_i(\theta)=\tau q_i^{(\alpha)}(\theta)-E_i$ be the episode residual and $\overline d_x(\theta)=K^{-1}\sum_i d_i(\theta)$ its group mean. The centered objective is
\begin{equation}
 \mathcal L_{\mathrm{traj}}(\theta)
 =\frac{1}{2K}\sum_i\bigl(d_i(\theta)-\overline d_x(\theta)\bigr)^2.
 \label{eq:ideal-loss}
\end{equation}
Subtracting the group mean removes an energy offset shared by all episodes for the task while preserving their relative preferences. Consider the summed log-ratio when the mask includes all variable policy decisions, or when the excluded probability factors are fixed and cancel. If the trajectory distribution is unconstrained and the centered residual is zero over its full support, this objective recovers the usual reference-reweighted target of trajectory balance~\citep{whitammer2022trajectory,huang2026flowbalance}. With length normalization, varying action lengths can change this target. Fixed observation probabilities further restrict the distributions a policy can realize. We therefore treat the normalized objective as a surrogate whose associated distributional target requires a separate analysis.

\paragraph{Offset from complete-episode aggregates.}
Splitting a task group across rows or microbatches must not redefine which complete episodes are compared. The converter preserves action masks and episode identifiers. We aggregate masked rollout and reference scores and action counts across each episode's rows, recover its task-group membership, and compute one offset over the complete group before policy-loss fitting. Guidance scores are also aggregated by episode before group standardization. Write $q_i^{(\alpha)}(\pold)$ for the episode score in \eqref{eq:action-logratio} using recorded rollout-policy log-probabilities. The stop-gradient operation $\sg[\cdot]$ retains a quantity's value but does not differentiate through it. The offset is
\begin{equation}
 b_x=\sg\!\left[\frac1K\sum_i\left(\tau q_i^{(\alpha)}(\pold)-E_i\right)\right].
 \label{eq:offset}
\end{equation}
The loss uses log-probabilities evaluated by the trainable model. When row conditioning preserves the episode scores and rollout and training evaluations agree, $b_x$ equals the ideal centering term at the rollout policy; it remains fixed as the policy changes during the update. We broadcast $E_i$ and $b_x$ to every row of episode $i$. Recomputing the offset from one fitting microbatch could compare only a subset of the episodes and change their targets.

\subsection{Fitting the multi-turn objectives}
A long interactive history can produce several training sequences, which we call rows, while receiving only one terminal evaluation. These rows can separate early information gathering from the actions that complete the task. Every row therefore inherits the energy $E_i$ of its original episode and the offset $b_x$ of its complete task group. Observation tokens remain conditioning context and are excluded from the score and its normalization.

Let $r$ index the nonempty rows of episode $i$. Each row has an action-token count $L_{ir}>0$ and a summed action log-ratio $\ell_{ir}(\theta)$ evaluated in that row's conditioning context. Set $w_{ir}=L_{ir}/L_i$, its share of the episode's action tokens. When the rows partition those tokens without overlap, the weights sum to one for each episode and the row-fitting surrogate is
\begin{equation}
 \mathcal L_{\mathrm{row}}(\theta)
 =\frac{1}{2K}\sum_i\sum_r w_{ir}
 \left(\tau\frac{\ell_{ir}(\theta)}{L_{ir}^{\alpha}}-E_i-b_x\right)^2.
 \label{eq:row-loss}
\end{equation}
The weights distribute each episode's contribution across its rows. The residual is squared separately for each row, so retaining the episode target does not preserve the complete-episode loss. Theorem~\ref{thm:row-decomposition} identifies the additional within-episode penalty under the stated scoring and partition conditions. Additional rows can arise when a chat template prevents an earlier action sequence from being merged exactly into the history. Appendix~\ref{app:implementation} specifies these conversion details and the conditions under which \eqref{eq:row-loss} describes the implementation.

\paragraph{The complete multi-turn objectives.}
We call \eqref{eq:row-loss}, together with the action mask, complete-episode energies, and fixed task-group offsets defined above, \textbf{\flowrl} when $\beta=0$ and \textbf{\method} when $\beta>0$. The former learns from terminal outcomes alone; the latter adds a fixed guidance feature to the episode energy. Both carry complete-episode feedback through history conversion, compute offsets from episode aggregates, and fit rows with action-token weights. Algorithm~\ref{alg:method} gives the complete training procedure. A guidance prompt has no effect on the objective when $\beta=0$.

\begin{algorithm}[tbp]
\caption{Multi-Turn FlowRL and FlowBalance from interactive episodes}
\label{alg:method}
\small
\begin{tcolorbox}[colback=flowblue!2,colframe=flowblue!30,boxrule=.5pt,
  arc=2pt,left=7pt,right=7pt,top=7pt,bottom=7pt,before skip=2pt,after skip=0pt]
\textbf{Input:} policy $\pi_\theta$; frozen reference $\pref$; terminal evaluator $R$; $K,\eta,\beta,\tau,\alpha$.\\
\textbf{Method:} $\beta=0$ gives \flowrl; $\beta>0$ gives \method.
\newcommand{\flowstep}[2]{\item\hspace*{#1em}\begin{minipage}[t]{\dimexpr\linewidth-#1em\relax}#2\strut\end{minipage}}
\newcommand{\flowkw}[1]{\textcolor{flowblue}{\textbf{#1}}}
\begin{enumerate}[label=\textcolor{black!45}{\scriptsize\arabic*},
  leftmargin=1.8em,labelsep=.6em,itemsep=1pt,topsep=6pt,parsep=0pt]
\flowstep{0}{\flowkw{for} each training update \flowkw{do}}
\flowstep{1}{Snapshot the rollout policy: $\pold\leftarrow\sg[\pi_\theta]$.}
\flowstep{1}{\flowkw{for} each task $x$ in the batch \flowkw{do}}
\flowstep{2}{Sample $K$ complete interactions under $\pold$ and environment $P$; evaluate $R(\xi_i)$.}
\flowstep{2}{Compute $A_i$ by \eqref{eq:advantage} and hold it fixed.}
\flowstep{2}{Convert histories to rows, retaining action masks, episode and task identifiers, $A_i$, and recorded rollout log-probabilities.}
\flowstep{2}{Collect frozen-reference and optional guidance scores for the recorded actions; aggregate masked scores and token counts by episode.}
\flowstep{2}{Compute $L_i=\sum_rL_{ir}>0$, $q_i^{(\alpha)}(\pold)$, and $w_{ir}=L_{ir}/L_i$; initialize $G_i\leftarrow0$.}
\flowstep{2}{\flowkw{if} $\beta>0$ \flowkw{then}}
\flowstep{3}{Standardize episode guidance scores within the complete task group by \eqref{eq:energy}; hold $G_i$ fixed.}
\flowstep{2}{\flowkw{end if}}
\flowstep{2}{$E_i\leftarrow\sg[\eta A_i+\beta G_i\sign(A_i)]$.}
\flowstep{2}{Compute the shared offset
$b_x\leftarrow\sg[K^{-1}\sum_i(\tau q_i^{(\alpha)}(\pold)-E_i)]$ over the complete task group.}
\flowstep{2}{Assign $E_i$ and $b_x$ to every nonempty row of episode $i$; hold both fixed during fitting.}
\flowstep{1}{\flowkw{end for}}
\flowstep{1}{\flowkw{for} each distributed fitting microbatch \flowkw{do}}
\flowstep{2}{Evaluate trainable action log-probabilities and accumulate gradients of \eqref{eq:row-loss}; keep $E_i,b_x$ and reference scores fixed.}
\flowstep{1}{\flowkw{end for}}
\flowstep{1}{Update $\theta$ using the accumulated gradients.}
\flowstep{0}{\flowkw{end for}}
\end{enumerate}
\end{tcolorbox}
\end{algorithm}

\paragraph{Guidance configurations.}
Reference guidance scores the recorded actions under the frozen reference policy. Hindsight guidance rescores successful recorded interactions using a frozen snapshot of the rollout policy and additional context available only during training. These are choices within the same FlowBalance objective: the scoring context determines the information supplied by guidance, and $\beta$ controls its contribution. Guidance scores actions already sampled by the policy; it does not require a replacement trajectory. The acting policy receives no hindsight preamble during rollout or evaluation. Appendix~\ref{app:flowbalance-configurations} specifies the score aggregation, standardization, and weights used in each configuration.

\paragraph{Connection to the analysis.}
Training uses terminal feedback and requires no intermediate reward labels. The policy chooses actions but leaves the environment's conditional observation probabilities fixed. Action-token normalization also affects the associated ideal target: continuations of the same history can have different action lengths and therefore weight their shared prefix differently. Section~\ref{sec:theory} analyzes this target under fixed environment dynamics and separately characterizes the loss introduced by row fitting. The interaction protocols and controls are specified in Appendix~\ref{app:setup}.

%% file: sections/experiments.tex
\section{Experiments}
\label{sec:experiments}

\subsection{Evaluation protocol}
Our evaluation asks whether flow learning improves terminal task success, how guidance and action-score normalization affect the learned behavior, and whether gains translate into repeated completion and lower execution cost. ALFWorld uses a fixed 64-task development subset of the seen validation split, with four sampled episodes per task. We evaluate checkpoint 9 after ten training updates, each containing sixteen tasks and four episodes per task. AppWorld uses 168 tasks from its normal evaluation set, again with four sampled episodes per task. Each AppWorld training update contains eighteen tasks and eight episodes per task. For each backbone, the main flow and GRPO comparisons use the same numbers of training updates and rollouts (Appendix~\ref{app:training-budgets}). Appendix~\ref{app:instruction-results} reports the additional Qwen3-4B-Instruct-2507 experiment. We also evaluate this instruction model on a separate AppWorld challenge set of 139 tasks. Appendix~\ref{app:setup} specifies the full protocols and baseline adaptations.

\paragraph{Methods and reporting.}
FlowRL and FlowBalance use the shared objective in Section~\ref{sec:method} and the configurations specified in Appendix~\ref{app:flowbalance-configurations}. We compare them with GRPO and interactive adaptations of on-policy self-distillation (OPSD)~\citep{zhao2026opsd}, RLSD, and SDPO. ALFWorld's configured GRPO control includes the terminal subgoal term described in Appendix~\ref{app:setup}. Table~\ref{tab:cross-model-gains} reports the mean success rate followed by the sample standard deviation in smaller type. The colored percentage gives the relative change from GRPO for the same model and environment. ALFWorld uses the three highest-scoring runs per fixed configuration, or all available runs if fewer than three. AppWorld uses three runs except for the marked OPSD entries. Appendix~\ref{app:completed-provenance} gives the reporting details. The normalization experiments and execution analyses report their own sample sizes. We concentrate the detailed qualitative and behavioral study on ALFWorld/Qwen3.5-4B, with nine common training seeds for comparison with GRPO and ten or eleven matched pairs for normalization. This focused study supports closer examination of execution patterns without requiring equally extensive qualitative coverage across every model--environment setting.

\input{tables/x26_headline}

\subsection{Cross-model terminal success}
In all eight main model--environment settings, a flow method has the highest reported mean among methods evaluated after the same number of training updates. FlowRL exceeds trained GRPO in all eight settings, and FlowBalance does so in seven. Each flow method leads four settings. These counts summarize the evaluated configurations. We measure variation across training seeds within each configuration. The model tiers describe different experimental settings rather than additional training replications.

\paragraph{ALFWorld: broad gains with complementary method strengths.}
FlowBalance reaches success rates of 34.24\%, 37.20\%, 45.35\%, and 56.64\% on Qwen3-4B, Qwen3-8B, Qwen3.5-4B, and Qwen3.5-9B, respectively. It exceeds all four reported baselines on each model. FlowRL reaches 33.16\%, 36.91\%, 46.55\%, and 59.38\% in the same order. On Qwen3.5-4B, FlowBalance and FlowRL improve on the configured GRPO score of 43.68\% by \textbf{1.66} and \textbf{2.86 percentage points}, using unrounded means. On Qwen3.5-9B, FlowRL's 59.38\% is \textbf{4.69 points} above GRPO and 6.38 points above RLSD. FlowBalance performs better than FlowRL on both Qwen3 models, while FlowRL performs better on both Qwen3.5 models. Thus both versions of the multi-turn objective improve performance, with the benefit of guidance depending on the backbone.

\paragraph{AppWorld: complementary gains across model families.}
FlowBalance reaches 9.87\% on Qwen3-4B, compared with 5.46\% for GRPO. This is a gain of 4.41 percentage points, or \textbf{80.8\% relative to GRPO}. FlowRL reaches \textbf{25.40\%} on Qwen3-8B compared with GRPO's 19.99\%, and \textbf{61.76\%} on Qwen3.5-4B compared with GRPO's 55.85\%. These are relative gains of \textbf{27.1\%} and \textbf{10.6\%}, respectively. On Qwen3.5-9B, FlowBalance reaches \textbf{67.86\%} and FlowRL reaches 67.66\%, compared with 65.18\% for GRPO. Using the displayed means, the leading flow method improves on GRPO by 4.41, 5.41, 5.91, and 2.68 points across the four backbones. FlowBalance's Qwen3-8B result of 18.70\% is below GRPO, so reference guidance does not improve every setting. The additional instruction-model experiment favors guidance: FlowBalance reaches 25.30\%, compared with 20.34\% for GRPO and 20.14\% for FlowRL (Appendix~\ref{app:instruction-results}).

\paragraph{Outcome gains and empirical consistency.}
On ALFWorld/Qwen3.5-9B, FlowBalance and FlowRL improve by \textbf{3.6\%} and \textbf{8.6\%} relative to GRPO, while OPSD, RLSD, and SDPO decrease by 21.9\%, 3.1\%, and 2.6\%. On both Qwen3.5 AppWorld models, both flow methods score above GRPO, a control already optimized from terminal outcomes. OPSD reaches zero success on Qwen3.5-4B; its Qwen3.5-9B entry is the 17.41\% ten-update result evaluated just before collapse (Table~\ref{tab:cross-model-gains}). FlowBalance also has smaller reported three-run standard deviations than RLSD and SDPO on both backbones. Section~\ref{sec:guidance-theory} characterizes how guidance alignment affects the ideal target and bounds its possible harm. The empirical comparisons concern the trained policies under the documented protocols.

\subsection{Guidance and action normalization}
The effect of reference guidance varies across AppWorld backbones. Subtracting FlowRL's success rate from FlowBalance's gives $+0.64,-6.70,-3.97,+0.20$ percentage points in the column order of Table~\ref{tab:cross-model-gains}, and $+5.16$ on the instruction model. These comparisons use different training runs for the two methods. The task records show where their behavior differs: the methods complete different tasks and reduce different types of failed execution. Appendix~\ref{app:appworld-complementarity} quantifies these differences, and Appendix~\ref{app:normalization-results} reports the complete ALFWorld normalization comparisons under both guidance settings. Theorem~\ref{thm:tree-causal-response} characterizes when guidance and terminal outcomes favor the same available actions in the ideal target; we do not estimate that alignment directly in these experiments.

\label{sec:normalization}
Averaging action-token log-ratios improves ALFWorld/Qwen3.5-4B success compared with summing them. The gain is \textbf{+4.38 points} for FlowBalance over ten matched training seeds (95\% interval $[3.22,5.55]$) and \textbf{+3.40 points} for FlowRL over eleven ($[1.20,5.60]$). All ten FlowBalance pairs improve. Table~\ref{tab:alf-normalization} in Appendix~\ref{app:normalization-results} reports all eight model--guidance ablations, including the negative effects on Qwen3-4B. Each comparison changes the action log-ratio aggregation while holding the guidance setting fixed. The row analysis states when averaging preserves the initial whole-episode gradient, and the causal analysis describes the associated length-weighted target. The experiment measures the resulting change in task success after training.

\begin{figure}[t]\centering
\includegraphics[width=\linewidth]{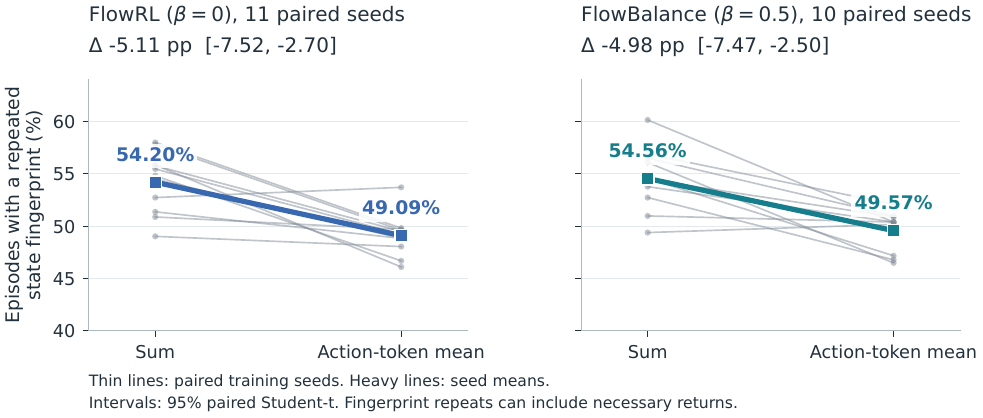}
\caption{\textbf{Action-token averaging accompanies fewer recorded-state revisits in both methods.} Each thin line connects the summed and averaged configurations trained with the same seed on ALFWorld/Qwen3.5-4B. Thick lines show the means, with equal weight for each training seed. The plotted percentage counts episodes with at least one repeated state fingerprint, after pooling evaluation repetitions within each seed. These are the same eleven FlowRL and ten FlowBalance pairs used in the task-success ablation.}
\label{fig:normalization-behavior}
\end{figure}

In the same paired runs, averaging also reduces the percentage of episodes that revisit a recorded state by \textbf{4.98 points} for FlowBalance and \textbf{5.11 points} for FlowRL. We detect a revisit when a logged state identifier, or fingerprint, repeats within an episode. The paired intervals are $[-7.47,-2.50]$ and $[-7.52,-2.70]$, respectively (Figure~\ref{fig:normalization-behavior}). Mean episode lengths change by only $-0.01$ and $+0.10$ turns, so the success gains occur at similar interaction lengths. Appendix~\ref{app:normalization-behavior} gives the counting rule and full behavioral measurements, including the increased fraction of invalid actions. In a selected FlowBalance example, both configurations issue the same first ten commands. The normalized policy then completes two bottle placements in eighteen commands, while the summed configuration remains unsuccessful after twenty (Appendix~\ref{app:normalization-prefix-case}).

\FloatBarrier
\subsection{Complete outcomes and execution behavior}
\label{sec:behavior}
\begin{figure}[t]
\centering
\includegraphics[width=\linewidth]{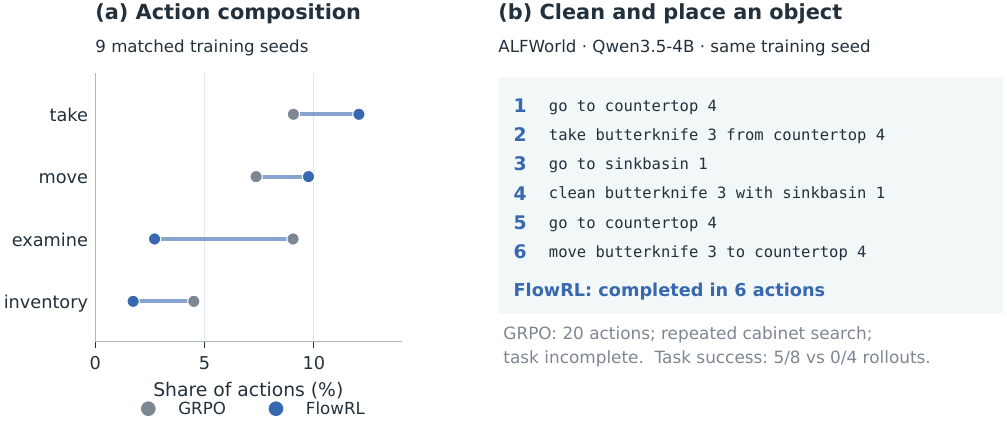}
\caption{\textbf{Multi-Turn FlowRL execution in ALFWorld/Qwen3.5-4B.} The left panel shows the proportion of commands in each action category, pooled across the nine-seed comparison with configured GRPO and normalized separately for each method. The right panel shows the first sampled episode from the first evaluation repetition of the selected run on the clean-and-place task. FlowRL finishes the task in six commands. The control for the same task and training seed searches cabinets for twenty commands without completing it. Across all supplied samples for this task and seed, the success counts are 5/8 and 0/4. The selection rule is given in Appendix~\ref{app:qualitative-populations}; the success counts include all recorded samples for this task and training run.}
\label{fig:actions-case}
\end{figure}

\paragraph{FlowRL completes the requested manipulation sequence.}
A six-action ALFWorld trace locates a butterknife, takes it, cleans it at the sink, and returns it to the countertop. A configured-GRPO sample for the same task and training seed spends twenty commands searching cabinets without completing the task. Across the supplied evaluations for this task and seed, FlowRL succeeds in five of eight samples and the control succeeds in none of four. Figure~\ref{fig:actions-case} shows the recorded sequence alongside the aggregate frequencies of each action type. The largest gains across task families occur in light inspection (\textbf{+8.60 points}, 45 task--seed pairs) and two-object placement (\textbf{+6.80 points}, 144 pairs). Both require a specific terminal condition beyond navigation. Appendix~\ref{app:qualitative-reliability} reports all six task families. Appendix~\ref{app:alf-case-atlas} gives both successful executions and examples in which a required transformation remains incomplete.

\begin{figure}[t]\centering
\includegraphics[width=\linewidth]{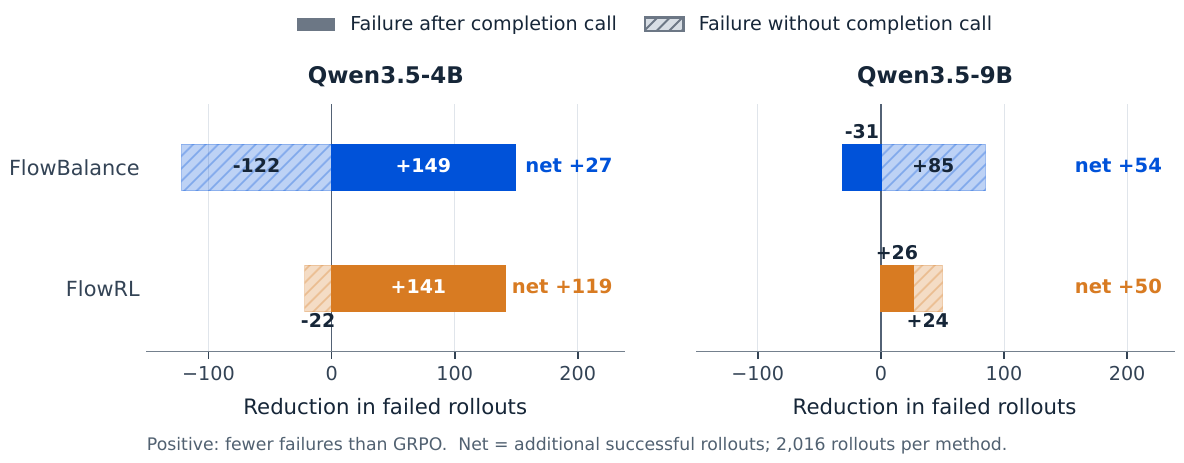}
\caption{\textbf{AppWorld gains arise through different completion patterns.} Each method--model comparison contains 2,016 episodes per method. The two bar segments show the reductions from GRPO in failures without a completion call and failures after a call. A negative segment means that the method has more failures of that type. Adding the segments gives the total number of additional successes. The bars compare aggregate counts from separate policy evaluations; they do not track changes in paired episodes. Appendix~\ref{app:appworld-completed-diagnostics} specifies the evaluation populations.}
\label{fig:app-completed-failures}
\end{figure}

\paragraph{AppWorld: resolving unfinished and incorrectly completed workflows.}
For each method and model in the execution analysis, we evaluate 168 tasks with four samples under each of three training seeds, giving 2,016 episodes. The records include execution details and final success. We divide failed episodes into those that call the task-completion API, \code{complete_task}, and those that do not. This separates failures with a completion declaration from failures without one. Because every failure belongs to exactly one group, the changes in these two counts account for the entire success difference (Figure~\ref{fig:app-completed-failures}).

On Qwen3.5-4B, FlowRL has \textbf{141 fewer failures after a completion call} than GRPO and 22 more failures without a call. It therefore produces $141-22=119$ additional successes. On Qwen3.5-9B, FlowBalance has \textbf{85 fewer failures without a completion call} and 31 more failed declarations, giving $85-31=54$ additional successes. Its mean episode length is 17.3 turns, compared with 18.8 for GRPO. FlowRL on the same 9B model reduces both types of failure: 24 fewer without a completion call and 26 fewer after a call, for 50 additional successes. These differences show why an evaluation must check the final task state as well as whether the agent declares completion.

\paragraph{Complete workflows expose complementary method strengths.}
On Qwen3.5-9B with one common training seed, FlowBalance completes Todoist task \code{8ce6779_2} in \textbf{all four samples}, using 14--18 turns. FlowRL succeeds in none of its samples, and GRPO succeeds in one. On Spotify task \code{986aa4e_3}, FlowRL completes three samples in 24--25 turns, while both other methods complete none. A Phone task provides another example of successful guided execution. FlowBalance succeeds in all four samples, while two GRPO samples declare completion with a recorded partial-completion score of $\approx6/7$ on a 0--1 scale. These records illustrate the need to finish every required state change, including those missing from a nearly completed workflow. Appendix~\ref{app:appworld-case-atlas} reports all samples for the contrasting tasks, including an example of unsuccessful guided completion.

\paragraph{Application coverage and evaluation cost.}
The gains extend across application types. On Qwen3.5-9B, FlowRL improves on GRPO in \textbf{seven of all eight application groups} and ties it in the eighth. FlowBalance adds 32 successful draws on Note and ten on Todoist, corresponding to gains of 9.88 and 13.89 percentage points. On Qwen3.5-4B, FlowRL improves five groups: Spotify, Venmo, Note, Phone, and File System. Figure~\ref{fig:appworld-completed-per-app} reports all categories and their task counts.

Higher completion rates coincide with lower evaluation cost in these settings. On Qwen3.5-9B, FlowBalance reduces the number of episodes reaching the turn limit from 315 to 217, a reduction of \textbf{31.1\%}, while adding 54 successful rollouts. To include failed attempts, we divide total turns or recorded response tokens across all attempts by the number of successful rollouts. The response-token count includes intermediate observations as well as generated responses (Appendix~\ref{app:appworld-complementarity}). Under this measure, interaction turns and recorded response tokens decrease by \textbf{11.9\%} and \textbf{5.8\%}, respectively. FlowRL also lowers the number of response tokens per successful rollout on both Qwen3.5 models. Figure~\ref{fig:appworld-execution-cost} reports both measures for every method--model combination.

\subsection{Reward learning and repeated completion}
Four of the five AppWorld backbones, including the additional instruction model, have complete reward histories. In \textbf{all 24 recorded flow runs} on these backbones, the mean reward over the final five updates exceeds the mean over the first five. On Qwen3.5-4B, both flow methods have a lower mean over the first five updates than GRPO and a higher mean over the final five. Appendix~\ref{app:completed-training} gives the reward curves for all five backbones. Each curve uses the same three training runs throughout, and each panel includes only updates recorded for every run of every method shown.

The trained policies also complete selected evaluation tasks repeatedly. On the Qwen3.5-4B Spotify and Venmo examples, FlowRL succeeds on all four draws under each of three training runs. This gives \textbf{12/12 successes on each task}, compared with 6/12 and 8/12 for GRPO. On the Venmo task, FlowRL also uses 29.6\% fewer recorded response tokens across the twelve draws. A different Qwen3.5-9B Todoist task (\code{8ce6779_1}) provides a complementary FlowBalance example. All four FlowBalance draws succeed before the turn limit, while GRPO reaches the limit on every draw and succeeds once. Figure~\ref{fig:app-repeated-completion} shows every rollout for these tasks. On ALFWorld/Qwen3.5-4B, the paired normalization experiments likewise show higher terminal utility late in training and higher success under evaluation (Appendix~\ref{app:alf-training-diagnostics}). These analyses document both reward growth during training and the complete workflows executed by the resulting policies.

%% file: tables/x26_headline.tex
\begin{table}[t]
\centering\small
\caption{\textbf{Multi-Turn FlowBalance and FlowRL across eight model--environment settings.} Entries report task success (\%) as mean $\pm$ sample standard deviation over three training seeds where available. Colored values in parentheses give the relative change from GRPO for the same model and environment. Bold marks the highest mean among methods with comparable training budgets. The $\dagger$ entries are point estimates marking severe OPSD collapse relative to the other methods on the Qwen3.5 AppWorld backbones: Qwen3.5-4B reaches zero success, while Qwen3.5-9B is a single ten-update run evaluated just before collapse and is excluded from matched-budget comparisons. Appendix~\ref{app:setup} specifies the reporting procedure and training budgets.}
\label{tab:cross-model-gains}
\setlength{\tabcolsep}{4pt}
\renewcommand{\arraystretch}{1.10}
\providecommand{\headlinestat}[3]{\mbox{$#1$\,{\scriptsize\normalfont$\pm\,#2$}\,{\scriptsize\normalfont #3}}}
\begin{tabular*}{\linewidth}{@{\extracolsep{\fill}}lrrrr@{}}
\toprule
\multicolumn{5}{@{}l}{\textcolor{flowblue}{\textbf{(a) ALFWorld}}}\\[3pt]
Method & Qwen3-4B & Qwen3-8B & Qwen3.5-4B & Qwen3.5-9B\\
\midrule
\method & \headlinestat{\mathbf{34.24}}{0.45}{\textcolor{green!45!black}{$(+5.2\%)$}} & \headlinestat{\mathbf{37.20}}{0.99}{\textcolor{green!45!black}{$(+4.1\%)$}} & \headlinestat{45.35}{0.15}{\textcolor{green!45!black}{$(+3.8\%)$}} & \headlinestat{56.64}{2.03}{\textcolor{green!45!black}{$(+3.6\%)$}}\\[3pt]
\flowrl & \headlinestat{33.16}{0.40}{\textcolor{green!45!black}{$(+1.9\%)$}} & \headlinestat{36.91}{0.20}{\textcolor{green!45!black}{$(+3.3\%)$}} & \headlinestat{\mathbf{46.55}}{0.30}{\textcolor{green!45!black}{$(+6.6\%)$}} & \headlinestat{\mathbf{59.38}}{1.17}{\textcolor{green!45!black}{$(+8.6\%)$}}\\[3pt]
\addlinespace[2pt]
GRPO & \headlinestat{32.55}{0.60}{\textcolor{black!55}{$(0.0\%)$}} & \headlinestat{35.74}{0.28}{\textcolor{black!55}{$(0.0\%)$}} & \headlinestat{43.68}{1.00}{\textcolor{black!55}{$(0.0\%)$}} & \headlinestat{54.69}{1.79}{\textcolor{black!55}{$(0.0\%)$}}\\[3pt]
OPSD & \headlinestat{30.99}{1.26}{\textcolor{red!75!black}{$(-4.8\%)$}} & \headlinestat{33.07}{1.58}{\textcolor{red!75!black}{$(-7.5\%)$}} & \headlinestat{44.01}{2.15}{\textcolor{green!45!black}{$(+0.7\%)$}} & \headlinestat{42.71}{2.15}{\textcolor{red!75!black}{$(-21.9\%)$}}\\[3pt]
RLSD & \headlinestat{33.59}{0.00}{\textcolor{green!45!black}{$(+3.2\%)$}} & \headlinestat{35.29}{2.35}{\textcolor{red!75!black}{$(-1.3\%)$}} & \headlinestat{44.53}{0.85}{\textcolor{green!45!black}{$(+1.9\%)$}} & \headlinestat{52.99}{2.39}{\textcolor{red!75!black}{$(-3.1\%)$}}\\[3pt]
SDPO & \headlinestat{30.47}{1.17}{\textcolor{red!75!black}{$(-6.4\%)$}} & \headlinestat{35.74}{1.93}{\textcolor{black!55}{$(0.0\%)$}} & \headlinestat{44.40}{0.98}{\textcolor{green!45!black}{$(+1.6\%)$}} & \headlinestat{53.26}{3.99}{\textcolor{red!75!black}{$(-2.6\%)$}}\\[3pt]
\midrule\addlinespace[4pt]
\multicolumn{5}{@{}l}{\textcolor{flowblue}{\textbf{(b) AppWorld}}}\\[3pt]
Method & Qwen3-4B & Qwen3-8B & Qwen3.5-4B & Qwen3.5-9B\\
\midrule
\method & \headlinestat{\mathbf{9.87}}{1.21}{\textcolor{green!45!black}{$(+80.8\%)$}} & \headlinestat{18.70}{4.46}{\textcolor{red!75!black}{$(-6.5\%)$}} & \headlinestat{57.79}{1.90}{\textcolor{green!45!black}{$(+3.5\%)$}} & \headlinestat{\mathbf{67.86}}{0.68}{\textcolor{green!45!black}{$(+4.1\%)$}}\\[3pt]
\flowrl & \headlinestat{9.23}{0.52}{\textcolor{green!45!black}{$(+69.0\%)$}} & \headlinestat{\mathbf{25.40}}{1.98}{\textcolor{green!45!black}{$(+27.1\%)$}} & \headlinestat{\mathbf{61.76}}{1.19}{\textcolor{green!45!black}{$(+10.6\%)$}} & \headlinestat{67.66}{0.09}{\textcolor{green!45!black}{$(+3.8\%)$}}\\[3pt]
\addlinespace[2pt]
GRPO & \headlinestat{5.46}{0.73}{\textcolor{black!55}{$(0.0\%)$}} & \headlinestat{19.99}{4.19}{\textcolor{black!55}{$(0.0\%)$}} & \headlinestat{55.85}{3.52}{\textcolor{black!55}{$(0.0\%)$}} & \headlinestat{65.18}{1.72}{\textcolor{black!55}{$(0.0\%)$}}\\[3pt]
OPSD & \headlinestat{9.03}{1.63}{\textcolor{green!45!black}{$(+65.4\%)$}} & \headlinestat{3.37}{0.56}{\textcolor{red!75!black}{$(-83.1\%)$}} & \mbox{$0.00^{\dagger}$\,{\scriptsize\normalfont\textcolor{red!75!black}{$(-100.0\%)$}}} & $17.41^{\dagger}$\\[3pt]
RLSD & \headlinestat{6.80}{1.27}{\textcolor{green!45!black}{$(+24.5\%)$}} & \headlinestat{19.89}{2.12}{\textcolor{red!75!black}{$(-0.5\%)$}} & \headlinestat{28.03}{7.13}{\textcolor{red!75!black}{$(-49.8\%)$}} & \headlinestat{47.87}{3.05}{\textcolor{red!75!black}{$(-26.6\%)$}}\\[3pt]
SDPO & \headlinestat{5.75}{2.50}{\textcolor{green!45!black}{$(+5.3\%)$}} & \headlinestat{8.88}{1.24}{\textcolor{red!75!black}{$(-55.6\%)$}} & \headlinestat{50.79}{4.25}{\textcolor{red!75!black}{$(-9.1\%)$}} & \headlinestat{52.88}{15.13}{\textcolor{red!75!black}{$(-18.9\%)$}}\\[3pt]
\bottomrule
\end{tabular*}
\end{table}

%% file: sections/theory.tex
\section{Outcome Improvement under Multi-Turn Constraints}
\label{sec:theory}
An interactive policy chooses actions based on the observed history. It cannot change the environment's conditional observation distribution after a given history and action. We therefore analyze flow-learning targets over trajectory distributions that preserve those conditional probabilities. The results establish when the ideal outcome-only target improves the expected terminal score, how guidance changes that improvement, and how fitting separate training rows changes the loss. We also quantify how errors in the outcome and guidance scores affect the resulting target.

For a fixed task, we consider a finite tree whose nodes record complete interaction histories. We remove environment edges with zero probability and let $\Omega$ be the remaining terminal interactions, or leaves. The environment transition probabilities are fixed, the reference assigns positive probability to every feasible action, and each leaf $\xi$ has a positive action length $L(\xi)$. The outcome and guidance features take finite values and are held fixed. The vector $A=(A_\xi)_{\xi\in\Omega}$ contains the terminal outcome scores. In this population analysis each leaf has one fixed score; the sampled advantages in \eqref{eq:advantage} depend on the other episodes in the group. When these scores represent standardized or shaped training utility, a guarantee for $A$ concerns that utility and does not automatically extend to binary task success. The identities for the row loss apply to the specified representation of action tokens. The variational target below is an ideal comparison distribution and need not minimize the squared row loss. Proposition~\ref{prop:rowfit-outcome} connects population fitting error to expected outcomes without assuming convergence of neural training. Appendix~\ref{app:theory} provides the proofs.

\subsection{Improve the outcomes the agent can control}
\label{sec:controllable-outcomes}
Let $\mathcal P_P$ be the set of leaf distributions that a policy can induce under the fixed environment kernel $P$. The reference policy induces $p_0\in\mathcal P_P$, with $p_{0\xi}>0$ for every $\xi\in\Omega$. We write $\langle p,f\rangle=\E_p f=\sum_{\xi\in\Omega}p_\xi f_\xi$. Let $v_\xi$ be the fixed guidance feature, including the sign factor in \eqref{eq:energy}, and set $E=\eta A+\beta v$. For terminal weights $D_\xi=L(\xi)^\alpha>0$, define the weighted divergence for $p\ge0$, $q>0$, and the causal population target by
\begin{align}
 \mathcal D_D(p\Vert q)&=\sum_\xi
 \frac{p_\xi\log(p_\xi/q_\xi)-p_\xi+q_\xi}{D_\xi},
 \label{eq:weighted-div}\\
 p^{\mathrm c}_{\eta,\beta}
 &=\arg\max_{p\in\mathcal P_P}
 \{\langle p,\eta A+\beta v\rangle-\tau\mathcal D_D(p\Vert p_0)\}.
 \label{eq:causal-variational-target}
\end{align}
We use the convention $0\log(0/q_\xi)=0$. The parameters $\eta>0$, $\beta\ge0$, and $\tau>0$ have the same roles as in the method. When $D$ differs across terminal interactions, the linear terms in the weighted divergence do not cancel and must be retained. If we optimize over all leaf distributions, the stationarity condition gives $p_\xi=p_{0\xi}\exp[D_\xi(E_\xi+b_E)/\tau]$, where the scalar $b_E$ ensures $\sum_\xi p_\xi=1$. This links the target to FlowRL and GFlowRL~\citep{zhu2025flowrl,liu2026gflowrl}. A feasible multi-turn policy must also preserve the environment's observation probabilities after each history and action. Appendix~\ref{app:causal-feasibility} characterizes this restriction and quantifies the mismatch when an unconstrained target violates it. The population normalizer $b_E$ is distinct from the sampled task offset $b_x$ used during training.

The derivatives with respect to $\eta$ and $\beta$ below hold the environment, reference law, terminal weights, score features, and $\tau$ fixed; only the indicated coefficient varies. At zero coefficients we use right derivatives, including at $\eta=\beta=0$ in the examples.

In ALFWorld, the policy chooses which cabinet to inspect, while the environment determines the observation returned after that choice. In AppWorld, an API call can alter the task state, but a call to \code{complete_task} does not determine the evaluator's result. The variation that a policy can use therefore comes from differences between the expected outcomes of its available actions. Let $\mathcal H_{\mathrm{act}}$ be the policy decision nodes. For a positive causal distribution $p$, write $p(h)$ for the probability of reaching history $h$ and $\pi_p(a\mid h)$ for its conditional action probability. Define the controllable outcome variance by
\begin{equation}
 \mathfrak V_p(A)=\sum_{h\in\mathcal H_{\mathrm{act}}}p(h)
 \Var_{a\sim\pi_p(\cdot\mid h)}\bigl(\E_p[A\mid h,a]\bigr).
 \label{eq:controllable-variance}
\end{equation}
\begin{theorem}[Causal verifier response]
\label{thm:causal-response}
Under the finite-tree assumptions above, the optimizer $p=p^{\mathrm c}_{\eta,\beta}$ is unique, positive on $\Omega$, and differentiable with respect to $\eta$ and $\beta$. With $D_{\min}=\min_\xi D_\xi$ and $D_{\max}=\max_\xi D_\xi$, it satisfies
\begin{equation}
 \frac{D_{\min}}{\tau}\mathfrak V_p(A)
 \le\frac{d}{d\eta}\E_pA
 \le\frac{D_{\max}}{\tau}\mathfrak V_p(A).
 \label{eq:causal-response-bounds}
\end{equation}
Both constants are sharp. When $D_\xi=d$ for every leaf, the derivative equals $d\mathfrak V_p(A)/\tau$. The response is positive exactly when causal policies can attain different expected values of $A$.
\end{theorem}

The response depends only on terminal-score variation that the policy can influence through its actions. The stationarity equation for the causal target also gives an exact improvement over the reference for a finite outcome coefficient:
\begin{corollary}[Finite improvement for multi-turn FlowRL]
\label{cor:causal-flowrl-improvement}
For $\eta>0$, $\beta=0$, and $p^*=p^{\mathrm c}_{\eta,0}$,
\begin{equation}
 \E_{p^*}A-\E_{p_0}A
 =\frac{\tau}{\eta}
 [\mathcal D_D(p^*\Vert p_0)+\mathcal D_D(p_0\Vert p^*)].
 \label{eq:causal-flowrl-finite-gain}
\end{equation}
The gain is strict exactly when policy decisions can change the expected value of $A$.
\end{corollary}

The ideal Multi-Turn FlowRL target therefore improves the expected fixed score whenever policy decisions can affect that expectation. The identity quantifies the finite gain over the reference through the divergence between the two trajectory distributions. We use this gain as the comparison point for the effects of guidance and imperfect fitting in the next two subsections. The identity concerns the population target, while the experiments evaluate policies produced by finite neural training.

\input{sections/theory_tree_response}

\subsection{One task outcome, many action rows}
\label{sec:row-outcomes}
The target above assigns a score to a complete interaction. Suppose, for illustration, that an ALFWorld episode is divided into one training row containing search commands and another containing take--clean--place commands. An AppWorld API workflow can be divided in the same way. Both rows still belong to the same evaluated episode. If the resulting rows replace the original episodes in the comparison group, the episode's target can change. Even when the original target is preserved, fitting each row separately changes where the squared residual is applied.

Assume that the rows partition the action tokens without overlap and preserve their original conditional log-ratios as differentiable functions of $\theta$. For $\alpha=1$, write the normalized row score as $q_{ir}=\ell_{ir}/L_{ir}$, the episode score as $q_i=\sum_rw_{ir}q_{ir}$, and the group mean residual as $\overline d=K^{-1}\sum_i(\tau q_i-E_i)$. Let $\theta_0$ denote reference initialization, where $\pi_{\theta_0}=\pref$.
\begin{theorem}[Row decomposition and initial invariance]
\label{thm:row-decomposition}
For a common offset $b$ that is held fixed during differentiation,
\begin{equation}
 \mathcal L_{\mathrm{row}}
 =\mathcal L_{\mathrm{traj}}
 +\frac{\tau^2}{2K}\sum_{i,r}w_{ir}(q_{ir}-q_i)^2
 +\frac12(b-\overline d)^2.
 \label{eq:row-threeway}
\end{equation}
Further splitting a row while preserving its action tokens and conditional scores adds a nonnegative within-row variance term to the loss. At $\theta_0$, the row loss and the complete-episode loss with the same fixed offset have identical gradients. Appendix~\ref{app:row-proofs} denotes this complete-episode loss by $\mathcal L_{\mathrm{full}}(\theta;b)$. With token-share weights $L_{ir}/L_i$, $\alpha=1$ is the unique length-power exponent that preserves this gradient equality for every choice of fixed targets and offset, token partition, and differentiable score model.
\end{theorem}

The first term is the loss for the complete-episode outcome comparison. The second penalizes differences between the scores of rows from the same episode, including score changes that cancel in the episode average. The third measures the discrepancy between the fixed offset and the current group mean. For example, two equal-length rows with normalized scores $u$ and $-u$, zero energy, and zero offset have zero complete-episode loss but row loss $\tau^2u^2/2$. Starting from equal scores for these equal-length rows, opposite score changes leave the episode average unchanged but increase the row loss. This penalty arises from the training representation and does not identify the causal contribution of an individual command.

With token-share row weights, action-token averaging preserves the gradient of the complete-episode loss with the same fixed offset at initialization. The denominator excludes observation tokens, although the conditional action scores still depend on those observations. This property motivates the normalization intervention. In the ten guided and eleven outcome-only ALFWorld pairs, averaging improves success by 4.38 and 3.40 percentage points, respectively, on Qwen3.5-4B (Table~\ref{tab:alf-normalization}). The theorem explains the equality of the initial gradients under its representation assumptions; it does not predict an empirical gain for every model tier. If formatting a row changes its conditioning history, its conditional scores can also change. Appendix~\ref{app:row-proofs} quantifies the resulting discrepancy.

\paragraph{How fitting error enters terminal improvement.}
The row identity also connects policy-fitting error to the improvement over the reference. For any positive causal distribution $q$, let $\mathcal L_{\mu,\mathrm{row}}(q;b)$ denote the population version of \eqref{eq:row-loss}, with the episode average replaced by expectation under a sampling distribution $\mu$. The distribution $\mu$ assigns positive probability to every leaf. The energy $\eta A+\beta v$ and the common task offset $b$ are held fixed during fitting. Define
\begin{equation}
 C_\mu(q,p_0)=\sum_\xi\frac{(q_\xi-p_{0\xi})^2}{\mu_\xi}.
 \label{eq:rowfit-coverage}
\end{equation}
This quantity becomes large when the fitted policy moves probability away from the reference on interactions that are rarely sampled.
\Needspace{12\baselineskip}
\begin{proposition}[From action-row fitting to terminal improvement]
\label{prop:rowfit-outcome}
Fix $\eta,\tau>0$ and $\beta\ge0$. Assume the mask contains all variable policy-action factors and the rows
partition those factors with unchanged conditional scores. Use $\alpha=1$,
token-share weights, and $D_\xi=L(\xi)>0$.
For any $\kappa\ge0$, let $a_\kappa$ and $\varepsilon_\kappa$ be as in
Theorem~\ref{thm:finite-guidance-anchoring}. Then
\begin{align}
 a_\kappa(\E_qA-\E_{p_0}A)
 \ge{}&\tau[\mathcal D_D(q\Vert p_0)+\mathcal D_D(p_0\Vert q)]
       -\beta\varepsilon_\kappa\|q-p_0\|_{\mathrm{TV}}
       \nonumber\\[-2pt]
      &-\sqrt{2C_\mu(q,p_0)\mathcal L_{\mu,\mathrm{row}}(q;b)}.
 \label{eq:rowfit-outcome-bound}
\end{align}
\end{proposition}

The first term is the positive divergence contribution that also appears in the FlowRL improvement identity. The second accounts for guidance that is misaligned with outcomes, and the third accounts for fitting error together with uneven sampling coverage. This bound applies to any fitted causal distribution satisfying the assumptions, including one that differs from the ideal target. In ALFWorld, fitting frequently observed search behavior provides little control over a successful manipulation sequence that is rarely sampled. Similarly, in AppWorld, a good fit to common API-call patterns may leave little information about interactions that reach the consequential terminal states. The bound therefore depends on the population fitting error and coverage, not only on the loss observed in a minibatch.

Appendix~\ref{app:rowfit-outcome-proof} sharpens the fitting-error term in two steps. It removes the contribution from variation among rows of the same episode, then removes score components that cannot distinguish feasible policies. The resulting full-episode residual is unchanged when rows are further divided consistently. Its projected component is zero at the exact causal target. The bound then recovers the outcome improvement and guidance cost even when stochastic observations prevent the uncorrected row loss from being zero.

%% file: sections/theory_tree_response.tex
\subsection{When guidance helps, and how much it can hurt}
\label{sec:guidance-theory}
The experiments favor FlowBalance and FlowRL in different settings. A theory of guidance must therefore allow both improvements and regressions. The response formula below measures the agreement between guidance and outcome continuation scores at each action node. When terminal weights vary, these scores also account for future action lengths.

When future interactions have different action lengths, their scores receive different weights. We compute the resulting continuation values backward through the tree. For a positive causal distribution $p$, write $m_h=p(h)$ and abbreviate $\pi_h(a)=\pi_p(a\mid h)$. An action node $h$ has children $ha$, indexed by actions; an environment node $c$ has children $co$, indexed by observations with probability $P(o\mid c)$. Let $d_h$ be the effective terminal weight below a node and $z_h^f$ the corresponding continuation score for a leaf statistic $f$. Starting from $d_\xi=D_\xi$ and $z_\xi^f=f_\xi$, define these quantities recursively by
\begin{align}
 d_c&=\left(\sum_o\frac{P(o\mid c)}{d_{co}}\right)^{-1},
 &z_c^f&=\sum_oP(o\mid c)z_{co}^f,
 \label{eq:tree-chance-messages}\\
 d_h&=\sum_a\pi_h(a)d_{ha},
 &\rho_h(a)&=\frac{\pi_h(a)d_{ha}}{d_h},
 \quad z_h^f=\sum_a\rho_h(a)z_{ha}^f.
 \label{eq:tree-action-messages}
\end{align}
At an environment node, the effective weight is a harmonic mean of the child weights. At a policy decision node, it is an arithmetic mean, and $\rho_h$ reweights the action distribution by the child weights. These two operations reflect different constraints on the next branch: observation probabilities are fixed by the environment, while action probabilities can be changed by the policy.
\Needspace{12\baselineskip}
\begin{theorem}[Sequential verifier and guidance response]
\label{thm:tree-causal-response}
Under Theorem~\ref{thm:causal-response}'s assumptions, at $p=p^{\mathrm c}_{\eta,\beta}$,
\begin{align}
 \frac{d}{d\eta}\E_pA
 &=\frac1\tau\sum_{h\in\mathcal H_{\mathrm{act}}}
 m_hd_h\Var_{a\sim\rho_h}(z_{ha}^A),
 \label{eq:tree-exact-verifier-response}\\
 \frac{d}{d\beta}\E_pA
 &=\frac1\tau\sum_{h\in\mathcal H_{\mathrm{act}}}
 m_hd_h\Cov_{a\sim\rho_h}(z_{ha}^A,z_{ha}^v).
 \label{eq:causal-guidance-response}
\end{align}
When $D_\xi=d$ for every leaf, $\rho_h=\pi_h$ and $z_h^f=\E_p[f\mid h]$. The derivative of the complete trajectory distribution can be computed by propagating these values backward through the tree and then allocating the probability changes forward. The computation takes linear time in the number of nodes of the explicitly represented finite tree.
\end{theorem}

Increasing the outcome coefficient changes the expected outcome through a sum of nonnegative action variances. Increasing the guidance coefficient instead produces a sum of action covariances, which can have either sign. Guidance helps locally when its continuation values and the outcome continuation values favor the same actions.

Correlation between the scores of complete trajectories can give the opposite prediction. Consider a four-leaf tree with a fair environment draw $c\in\{-1,1\}$ followed by a policy action $a\in\{-1,1\}$, and let $A=2c+a$ and $v=2c-a$. With a uniform reference, equal lengths, and $\eta=\beta>0$, the target is uniform and the two scores have correlation $0.6$. Nevertheless, increasing guidance lowers the expected outcome. Their shared $2c$ component comes from the environment and cannot be controlled by the policy, while their action-dependent components favor opposite choices. Appendix~\ref{app:guidance-anchoring} gives the exact calculation.

When action lengths vary, both the action weights and the continuation scores in the response formula change. Multiplying an ordinary action variance by the mean length does not account for these two changes. Appendix~\ref{app:tree-response} gives the backward and forward computation and an exact example. Thus the multi-turn response depends on agreement between guidance and outcomes at controllable action choices, which cannot in general be inferred from their correlation over complete transcripts.

\paragraph{A finite bound on guidance harm.}
The local response determines the effect of a small change in guidance strength. We next bound the possible reduction in expected outcome for a finite guidance strength. Write $\mathcal P_P=\{p\ge0:Bp=\mathbf c\}$, where the full-row-rank matrix $B$ contains independent environment constraints and the total-probability constraint. Its columns correspond to leaves, and $\mathbf c$ is the fixed vector of constraint values. For a leaf-score vector $e$, define
\begin{equation}
 \varepsilon_{\mathrm c}(e)
 =\inf_\lambda\operatorname{osc}(e-B^\top\lambda),
 \qquad \operatorname{osc}(r)=\max_\xi r_\xi-\min_\xi r_\xi.
 \label{eq:causal-quotient-span}
\end{equation}
The infimum ranges over coefficient vectors $\lambda$, with one coefficient per constraint. A score component $B^\top\lambda$ has expectation $\lambda^\top\mathbf c$ under every feasible policy. It therefore cannot affect the preference between policies. After removing such components, the remaining span measures the score variation that can influence policy choice. Subtracting $\kappa A$, with $\kappa\ge0$, also removes a component of guidance that favors the terminal outcome. We use total variation $\|p-q\|_{\mathrm{TV}}=\tfrac12\sum_\xi|p_\xi-q_\xi|$ and $\operatorname{atanh}(t)=\tfrac12\log[(1+t)/(1-t)]$.
\begin{theorem}[Outcome anchoring limits the cost of imperfect guidance]
\label{thm:finite-guidance-anchoring}
Under the finite-tree assumptions above, let $\eta>0$, $\beta\ge0$,
$p=p^{\mathrm c}_{\eta,\beta}$, and $T=\|p-p_0\|_{\mathrm{TV}}\in[0,1)$.
For any $\kappa\ge0$, set
$a_\kappa=\eta+\kappa\beta$ and
$\varepsilon_\kappa=\varepsilon_{\mathrm c}(v-\kappa A)$.
Then
\begin{align}
 \E_p A-\E_{p_0}A
 &\ge\frac{T}{a_\kappa}
 \left[\frac{4\tau}{D_{\max}}\operatorname{atanh}(T)
                 -\beta\varepsilon_\kappa\right]
 \label{eq:guided-finite-gain-lower}\\
 &\ge-\frac{D_{\max}\beta^2\varepsilon_\kappa^2}
              {16\tau a_\kappa}.
 \label{eq:guided-second-order-loss}
\end{align}
The first right-hand side is zero at $T=0$.
The factor $1/16$ is locally sharp uniformly over the stated problem class.
If $\varepsilon_\kappa=0$, the guided target strictly improves the expected outcome score whenever policy decisions can change that expectation.
\end{theorem}

The bound measures guidance misalignment after removing the components that either agree with the outcome or have the same expectation under every feasible policy. The maximum possible decrease in expected outcome is quadratic in the remaining misalignment. The bound holds for finite $\beta$ and is not limited to a first-order approximation. Perfectly aligned guidance preserves strict improvement whenever the expected score can be changed by the policy, while arbitrary guidance can still reduce it. The $1/16$ constant is locally sharp over the stated class of finite features; this does not assert sharpness for each fixed standardized score. The proof combines the causal stationarity identity with the sharp Jeffreys--total-variation inequality~\citep{sason2015tight}. Appendix~\ref{app:guidance-anchoring} gives an example attaining the local constant and a sufficient condition for positive gain. A separate calculation for mixed binary-outcome groups verifies positive success--failure energy margins at the standardized guidance scales used in the implementation (Appendix~\ref{app:finite-guidance}).

When continuation lengths differ, the optimal policy after a history can also depend on the probability $m$ of reaching that history. Let $\pi_h(a;m)$ be the action distribution obtained by optimizing the subtree below $h$ with incoming mass $m>0$, while holding the terminal energies and unconditional reference leaf probabilities fixed. Evaluate the effective weights at this subtree optimum. Then
\begin{equation}
 \frac{\partial\log\pi_h(a;m)}{\partial\log m}
 =\frac{d_{ha}}{d_h}-1.
 \label{eq:mass-policy-coupling-main}
\end{equation}
Appendix~\ref{app:causal-mass-dp} proves this identity using a dynamic program that keeps track of the probability mass reaching each history. When the child weights are equal, the derivative is zero and the action probabilities are unchanged to first order. The derivation applies established sequence-form optimization principles to a divergence weighted by inverse terminal action length~\citep{kroer2015faster,farina2021bandit,fan2024dilated}. Computing the response requires a supplied trajectory distribution, and the explicitly represented tree can grow exponentially with the interaction horizon. The response computation and dynamic program characterize the population target. They are not the neural training algorithm used in the experiments.

%% file: sections/theory_statistical.tex
\subsection{Robust targets from imperfect scores}
\label{sec:score-uncertainty}
The preceding bounds assume that the outcome and guidance scores are given. If these scores are estimated, the target energy can also be inaccurate. This error changes the target itself and is distinct from the error incurred when fitting a policy to a fixed target. We now quantify how the causal target changes when its energy is perturbed. As in \eqref{eq:causal-quotient-span}, a score component that has the same expectation under every feasible policy cannot affect the preference between policies. Removing these components lets us measure guidance misalignment and score-estimation error in the same way.

Fix the environment, reference, terminal weights, and $\tau>0$. For a finite energy vector $E$, define the regularized population objective $J_E(p)=\langle p,E\rangle-\tau\mathcal D_D(p\Vert p_0)$ and its maximizer $p_E=\arg\max_{p\in\mathcal P_P}J_E(p)$. We measure the difference between energy vectors $E$ and $F$ by $\varepsilon_{\mathrm c}(E-F)$. This quantity accounts only for differences that can change the preference between feasible policies.

\begin{theorem}[Sharp causal stability of energy fitting]
\label{thm:causal-energy-stability}
Under the finite-tree assumptions above, $p_E=p_F$ if and only if $E-F\in\operatorname{range}(B^\top)$. For arbitrary finite energies $E,F$,
\begin{align}
 \|p_E-p_F\|_{\mathrm{TV}}
 &\le\tanh\!\left(\frac{D_{\max}}{4\tau}
                       \varepsilon_{\mathrm c}(E-F)\right),
 \label{eq:causal-energy-tv}\\
 J_E(p_E)-J_E(p_F)
 &\le\frac{4\tau}{D_{\max}}\log\cosh\!\left(
       \frac{D_{\max}\varepsilon_{\mathrm c}(E-F)}{4\tau}\right)
 \le\frac{D_{\max}}{8\tau}\varepsilon_{\mathrm c}(E-F)^2.
 \label{eq:causal-energy-regret}
\end{align}
Symmetric binary targets with equal lengths attain the total-variation bound. The quadratic objective bound is locally sharp. The two target distributions also satisfy the exact finite identity
\begin{equation}
 \langle p_E-p_F,E-F\rangle
 =\tau[\mathcal D_D(p_E\Vert p_F)+\mathcal D_D(p_F\Vert p_E)].
 \label{eq:causal-energy-finite-identity}
\end{equation}
\end{theorem}

For any bounded outcome statistic $f$, the first bound controls $|\E_{p_E}f-\E_{p_F}f|$ by $\operatorname{osc}(f)$ times the stated total-variation bound. The second bounds the loss in the population objective when the policy is optimized for the perturbed energy. This objective loss is quadratic in the energy error after policy-independent components are removed. An energy change in the constraint row space $\operatorname{range}(B^\top)$ leaves the target exactly unchanged, regardless of its magnitude.

These finite bounds do not require a probabilistic model for the energy error. To characterize statistical estimation, let $\mathsf R:=\tau\,\partial p_E/\partial E$ be the symmetric scaled Jacobian of the target distribution with respect to energy. Equation~\eqref{eq:causal-response-matrix} expresses this matrix through the Hessian restricted to feasible probability changes. Consider energy estimates $\widehat E_N$ indexed by sample size $N$. Suppose $\sqrt N(\widehat E_N-E)\Rightarrow Z\sim\mathcal N(0,\Sigma)$ as $N\to\infty$, where $\Rightarrow$ denotes convergence in distribution and $\Sigma$ is the limiting covariance. Then
\begin{equation}
 \sqrt N(p_{\widehat E_N}-p_E)\Rightarrow\mathcal N(0,\mathsf R\Sigma\mathsf R/\tau^2),
 \qquad
 N[J_E(p_E)-J_E(p_{\widehat E_N})]
 \Rightarrow\frac{Z^\top\mathsf R Z}{2\tau}.
 \label{eq:causal-energy-asymptotic-main}
\end{equation}
It is sufficient for the estimation error projected onto the causal tangent space $\ker B=\{u:Bu=0\}$ to satisfy a central limit theorem. This space consists of probability changes that preserve the environment constraints. Under an additional measurement model, we can also determine how to allocate samples. Suppose each leaf permits independent, identically distributed bounded energy measurements, independent across leaves, with mean $E_\xi$ and variance $\sigma_\xi^2$. If the variances and response sensitivities are known, allocating measurements in proportion to $\sigma_\xi\sqrt{\mathsf R_{\xi\xi}}$ over coordinates where this quantity is positive minimizes the leading expected objective loss. This allocation depends on both measurement variability and the target's sensitivity to the corresponding score. Appendix~\ref{app:energy-allocation} specifies how to handle the remaining coordinates.

Appendix~\ref{app:statistical-energy} derives the asymptotic statements, a finite-confidence bound, and a joint bound for estimation and optimization error. Figure~\ref{fig:statistical-response} checks the predictions on controlled finite trees. The derivation uses the established delta method and variance-based allocation principles~\citep{vandervaart1998asymptotic,neyman1934representative}. The causal constraints and inverse-length weights determine the covariance and allocation factors that these principles use here. The analysis concerns a fixed population target whose energies are estimated. It does not describe uncertainty across the reported training seeds or guarantee convergence of the neural update.

%% file: sections/related_work.tex
\section{Related Work}
\label{sec:related}
\paragraph{Outcome-grounded self-improvement.}
GRPO estimates relative outcome advantages from groups of sampled responses without learning a separate critic~\citep{shao2024deepseekmath}. Reasoning post-training with group distributionally robust optimization adapts prompt sampling or rollout allocation across difficulty groups~\citep{panaganti2026gdro}. Staleness-adaptive trust regions contract the policy-gradient clipping interval for tokens with large train--rollout mismatch during asynchronous RL~\citep{yang2026stale}. FlowBalance combines verifier feedback with a guidance score held fixed during the update, then fits the resulting target distribution relative to a reference policy~\citep{huang2026flowbalance}. \method\ extends this formulation to complete interactions. Terminal utility sets the outcome advantage, and guidance can change the ordering of episodes. The training rows retain their episode targets and complete-group offsets while scoring only policy actions.

Self-improvement also depends on how tasks, feedback, and experience are reused. EVOL-RL combines majority-vote selection with novelty-aware rewards to preserve reasoning diversity during label-free self-improvement~\citep{zhou2025evolrl}. R-Few grounds self-play in a small set of human examples and trains on both human and generated questions~\citep{yu2025rfew}. For interactive agents, Anti-Persistence studies error reproduction in memory and retains trajectories and outcomes while generating task-specific guidance on demand~\citep{wang2026antipersistence}.

\paragraph{Flow learning for language models and agents.}
Generative flow networks (GFlowNets) match terminal distributions, and trajectory balance relates probability flow along complete generation paths~\citep{bengio2023gflownet,whitammer2022trajectory}. FlowRL fits trajectory scores relative to a reference policy and normalizes them by length for language-model reasoning~\citep{zhu2025flowrl}. GFlowRL estimates the partition term from a rollout group, holds this estimate fixed during the update, and analyzes the resulting length-dependent fixed point~\citep{liu2026gflowrl}. PowerFlow studies length-aware fitting for targets derived from internal feedback and its effect on the learned distribution~\citep{chen2026powerflow}. \flowrl\ extends trajectory-score fitting to interactive histories through action-only scores, complete-episode targets, task-group offsets computed from complete-episode aggregates, and weighted row fitting. \method\ adds training-time guidance to the same construction. SkillFlow provides a direct interactive precedent: a trainable supervisor uses action-only forward scores and a hindsight-conditioned backward policy within tempered trajectory balance, together with a skill library and frozen executor~\citep{zhang2026skillflow}. \method\ combines guidance with terminal outcomes, scores actions relative to a reference policy, and uses task and episode identifiers to compute complete-group offsets before policy-loss fitting. We analyze the additional fitting penalty introduced by these rows and the effect of action-score normalization.

\paragraph{Feedback and credit assignment for interactive agents.}
Training-time feedback can supply information beyond a terminal score. OPSD uses a privileged contextual view of the same model~\citep{zhao2026opsd}, SDPO converts feedback into token-level supervision~\citep{hubotter2026sdpo}, and RLSD uses teacher--student likelihood ratios to reweight outcome advantages at the token level~\citep{yang2026rlsd}. Skill-SD derives skills from completed trajectories and uses them to condition the teacher~\citep{wang2026skillsd}. SDAR gates token-level guidance within a reinforcement-learning procedure~\citep{lu2026sdar}. PCSD weights persistent local teacher support~\citep{lv2026pcsd}, and CRAFT estimates signed token credit from sibling rollouts~\citep{meng2026craft}. These methods study privileged conditioning and local credit assignment. Our objective combines fixed guidance scores and terminal outcomes into a comparison of complete interactions. Appendix~\ref{app:setup} specifies the interactive adaptations of OPSD, RLSD, and SDPO evaluated here. ALFWorld and AppWorld test the resulting policies through household manipulation and application-state checks~\citep{shridhar2021alfworld,trivedi2024appworld}; our execution analysis examines final-state correctness, recorded commands, completion declarations, and partial-completion scores.

\paragraph{Regularized control and causal trajectory targets.}
Convex regularization gives variational characterizations of policy updates and regularized Bellman operators~\citep{geist2019regularized}. Control-as-inference distinguishes reward-conditioned trajectory distributions from policies that must preserve the environment's stochastic transitions~\citep{levine2018control}. Stochastic GFlowNets address environmental randomness through additional learned dynamics and flow components~\citep{pan2023stochastic}. Divergence-regularized robust RL studies transition uncertainty with offline and online data~\citep{panaganti2024robustphi}. We analyze a length-weighted population objective associated with normalized action scores, separately from the row-fitting loss. The environment kernel is fixed; we compare unrestricted trajectory distributions with distributions that a policy can generate under this kernel. Theorem~\ref{thm:causal-response} quantifies how the expected verifier score changes through decisions available to the policy. Together with the row-loss decomposition, this result connects the training representation to the outcome preferences that an interactive policy can realize.

\paragraph{Sequential entropy geometry.}
Regularized control provides Bellman and convex-duality descriptions of
entropy-penalized policy optimization~\citep{geist2019regularized}.
Sequence-form methods for sequential decision-making develop weighted and dilated entropy geometry,
efficient tree traversals, and local inverse-Hessian
representations~\citep{kroer2015faster,farina2021bandit,fan2024dilated}.
Our analysis derives the causal response for the weights determined by
inverse terminal action length in Equation~\eqref{eq:weighted-div}.
These weights can differ across continuations of the same history.
The effective weight at a history must therefore account for both the
actions available to the policy and the observations supplied by the
environment. We show that the effective
weights combine through harmonic means at environment nodes and
arithmetic means at policy nodes, and derive the corresponding local
covariance formula. The associated dynamic program tracks how the
probability of reaching a history changes the optimal continuation
policy. This gives a response calculation with one backward and one
forward tree traversal, together with a corollary for
computing Newton directions. The optimization principles follow the
established sequence-form framework; our derivation specifies their
consequences for this length-weighted objective.

\paragraph{Statistical sensitivity of regularized targets.}
The delta method describes how estimation error propagates through a smooth target map~\citep{vandervaart1998asymptotic}, and variance-sensitive allocation follows classical sampling principles~\citep{neyman1934representative}. Guarantees for bounded measurements use Hoeffding's inequality~\citep{hoeffding1963probability}. Our statistical analysis determines which score errors can change the causal target, how the fixed-dynamics constraints affect its covariance, and how estimation error affects its objective value. We derive an exact invariance characterization, sharp finite stability bounds, and a quadratic limit for objective loss. The resulting measurement-allocation weights depend on the target's sensitivity as well as the measurement noise. The statistical tools and divergence inequalities are established results; the target's length-weighted causal geometry determines the quantities to which they apply. The finite stability bounds allow arbitrary energy perturbations. The measurement-allocation result assumes repeated noisy measurements of terminal energies. It does not describe repeated deterministic verification of a task or variation across training seeds in the empirical study.

%% file: sections/conclusion.tex
\section{Conclusion and Limitations}
\label{sec:conclusion}
We developed \method\ and Multi-Turn FlowRL for outcome-grounded self-improvement in multi-turn reasoning and execution. Both methods score policy actions relative to a frozen reference, aggregate row scores by episode to compute complete-group targets and offsets, and fit the rows with inherited targets and action-token weights. FlowRL learns from terminal outcome comparisons, while FlowBalance adds guidance during training. Across four backbones in each of ALFWorld and AppWorld, FlowRL exceeds trained GRPO in all eight main settings and FlowBalance does so in seven. One of the two methods leads each comparison with matched training budgets. The AppWorld and instruction-model experiments show that the value of guidance depends on the backbone and workflow. FlowBalance maintains strong completion in the Qwen3.5 AppWorld settings where OPSD collapses, while all twelve FlowBalance runs in the four comparisons with complete histories improve mean reward between the initial and final five updates. On AppWorld/Qwen3.5-9B, FlowBalance uses 11.9\% fewer interaction turns per successful rollout than GRPO, including turns spent on failed attempts. On Qwen3.5-4B, the paired ALFWorld normalization experiments further show higher terminal utility, fewer recorded-state revisits, and more completed tasks.

The theory explains how these design choices enter the learning objective. We prove an exact improvement identity for the ideal FlowRL target under fixed environment dynamics and characterize the local effect of guidance. A finite bound controls the possible loss from misaligned guidance quadratically. The row-loss decomposition identifies the additional penalty introduced by dividing an episode for training, and a fitting bound relates the expected outcome to approximation error and data coverage. Score errors that have the same expectation under every feasible policy leave the ideal target unchanged. The remaining error determines sharp stability bounds and an asymptotic distribution for objective loss. Under independent energy measurements with known population sensitivities, we derive the allocation that minimizes the leading asymptotic expected loss. These results concern the stated population targets and fitting conditions. They do not establish convergence of the neural training procedure, and a small logged training loss alone does not establish those conditions.

Our empirical conclusions apply to the ALFWorld and AppWorld protocols documented in Appendix~\ref{app:setup}, including their reporting choices, evaluation runs, and implementation differences. The headline comparisons are descriptive, and the selected cases illustrate how the agents complete or fail particular workflows. Further work can evaluate new task populations, fix seed and checkpoint choices before comparison, and vary guidance while holding the other training choices constant. These experiments would test how the observed gains extend to other interactive environments.

%% file: sections/appendix_theory.tex
\section{Theory: Assumptions and Proofs}
\label{app:theory}
We analyze the row loss used by the training procedure separately from the population variational objective. The row-loss identities condition on recorded histories, nonempty action masks, stopped energies, and a common stopped offset. For the population results, we assume a finite full-history tree with fixed environment kernels, a reference that assigns positive probability to every feasible action, positive terminal weights $D_\xi$, and fixed finite terminal functions. We remove environment edges with zero probability and represent a random initial observation by a chance node. To identify the action log-ratio with the ratio of trajectory probabilities, the action mask must include every variable policy-decision factor. Any excluded factors must be fixed so that they cancel in that ratio. Products, quotients, logarithms, and powers of leaf-indexed vectors are interpreted coordinatewise unless a matrix operation is specified.

\subsection{Row decomposition, invariance, and scoring consistency}
\label{app:row-proofs}
Write $\mathcal L_{\mathrm{full}}(\theta;b)=(2K)^{-1}\sum_i(\tau q_i-E_i-b)^2$ for the complete-interaction loss with the same fixed offset as the row loss.
\begin{proof}[Proof of Theorem~\ref{thm:row-decomposition}]
Since $\sum_rw_{ir}=1$ and $q_i=\sum_rw_{ir}q_{ir}$,
\[
 \sum_rw_{ir}(\tau q_{ir}-E_i-b)^2
 =(\tau q_i-E_i-b)^2+\tau^2\sum_rw_{ir}(q_{ir}-q_i)^2.
\]
Averaging over episodes and expanding around $\bar d$ gives
$K^{-1}\sum_i(d_i-b)^2=K^{-1}\sum_i(d_i-\bar d)^2+(b-\bar d)^2$,
which proves \eqref{eq:row-threeway}. To refine a coarse row $r$ into subrows $s$, let $L_{irs}$ be each subrow's action-token count and $q_{irs}$ its average log-ratio. The subrows have conditional weights $L_{irs}/L_{ir}$ and preserve the coarse row's average score. Applying the same weighted-variance identity within $r$ gives
\begin{equation}
 \mathcal L_{\mathrm{fine}}-\mathcal L_{\mathrm{coarse}}
 =\frac{\tau^2}{2K}\sum_{i,r}w_{ir}
       \Var_{s\mid ir}(q_{irs})\ge0,
 \label{eq:refinement}
\end{equation}
where the conditional variance uses these subrow weights.

At the reference, every row log-ratio vanishes. The gradient of the added variance is therefore zero, proving equality of the fixed-offset gradients. To prove uniqueness of $\alpha=1$, set $v_{ir}=\nabla\ell_{ir}(\theta_0)$ and $c_i=E_i+b$. The row and full-interaction gradients at the reference are
\[
 -\frac{\tau}{K}\sum_i\frac{c_i}{L_i}\sum_rL_{ir}^{1-\alpha}v_{ir},
 \qquad
 -\frac{\tau}{K}\sum_i c_iL_i^{-\alpha}\sum_rv_{ir}.
\]
These coefficients agree when $\alpha=1$. To prove necessity, choose $c_i\ne0$ and a row with $0<L_{ir}<L_i$. Vary only the score derivative of that row. Equality then requires $(L_{ir}/L_i)^{1-\alpha}=1$, which gives $\alpha=1$. The required local derivative can be realized by scaling a Bernoulli action logit. If $b$ is restricted to the exact initial group offset $-K^{-1}\sum_iE_i$, use two episodes with opposite nonzero energies and set the score derivative of one episode to zero. The same argument then applies.
\end{proof}

If the conditional score functions are twice differentiable at the reference parameters $\theta_0$, their Hessians show how splitting an episode changes the local curvature. With $J_{ir}=\nabla q_{ir}(\theta_0)$ and $J_i=\sum_rw_{ir}J_{ir}$,
\begin{equation}
 \nabla^2\mathcal L_{\mathrm{row}}-\nabla^2\mathcal L_{\mathrm{full}}
 =\frac{\tau^2}{K}\sum_{i,r}w_{ir}(J_{ir}-J_i)(J_{ir}-J_i)^\top
 \succeq0.
 \label{eq:row-hessian}
\end{equation}
In this Hessian difference, terms containing second score derivatives vanish at the reference. Equality of the gradients at initialization therefore does not imply that the gradients remain equal later in training. For instance, two singleton rows with scores $(a,-a)$, zero energy and offset, and $\tau=1$ have zero whole-episode loss but row loss $a^2/2$.

\paragraph{Context and rollout-score discrepancies.}
Let the actual row scores have consistency defect $e_i=\sum_rw_{ir}q_{ir}-q_i$, and write $u_i=\tau q_i-E_i-b$. Define $\bar q_i^{\mathrm{row}}=\sum_rw_{ir}q_{ir}$ and $\mathcal V_{\mathrm{row}}^{\mathrm{actual}}=K^{-1}\sum_{i,r}w_{ir}(q_{ir}-\bar q_i^{\mathrm{row}})^2$. Expanding around this mean gives the exact identity
\begin{equation}
 \mathcal L_{\mathrm{row}}-\mathcal L_{\mathrm{full}}
 -\frac{\tau^2}{2}\mathcal V_{\mathrm{row}}^{\mathrm{actual}}
 =\frac{\tau}{K}\sum_i e_i u_i+\frac{\tau^2}{2K}\sum_i e_i^2.
 \label{eq:consistency-identity}
\end{equation}
With $\varepsilon_q^2=K^{-1}\sum_i e_i^2$ and $U^2=K^{-1}\sum_i u_i^2$, the absolute value of the left-hand side is at most
$\tau\varepsilon_qU+\tau^2\varepsilon_q^2/2$ by Cauchy--Schwarz.
If the stopped offset uses rollout scores $\widetilde q_i$, then
$|b-\bar d|\le\tau[K^{-1}\sum_i(\widetilde q_i-q_i)^2]^{1/2}$.
For action-token averages, uniformly bounded token-score discrepancies of size $\varepsilon$ imply $|b-\bar d|\le\tau\varepsilon$, independently of length. These identities are conditional on the specified scores. When row formatting changes the conditioning history, the resulting score discrepancies must be included through $e_i$ and the offset error; exact invariance then need not hold.

\subsection{The normalized target and its causal restriction}
\label{app:geometry}
\begin{theorem}[Weighted relative-entropy geometry]
\label{thm:geometry}
On a finite probability simplex with positive reference $p_0$, positive weights $D$, scale $\tau>0$, and finite energy $E$, the unique maximizer of $\langle p,E\rangle-\tau\mathcal D_D(p\Vert p_0)$, denoted $p_E^{\mathrm{free}}$, is
\begin{equation}
 p^{\mathrm{free}}_{E,\xi}=p_{0\xi}\exp[D_\xi(E_\xi+b_E)/\tau],
 \qquad \sum_\xi p^{\mathrm{free}}_{E,\xi}=1.
 \label{eq:variational}
\end{equation}
For $E=\eta A+\beta v$ with fixed $A,v$,
\begin{equation}
 \frac{d}{d\eta}\E_{p_E^{\mathrm{free}}}A
 =\frac{\E_{p_E^{\mathrm{free}}}D}{\tau}\Var_{\widetilde p_E^{\mathrm{free}}}(A),
 \qquad
 \widetilde p_E^{\mathrm{free}}(\xi)=\frac{D_\xi p^{\mathrm{free}}_{E,\xi}}{\E_{p_E^{\mathrm{free}}}D}.
 \label{eq:monotone-verifier}
\end{equation}
\end{theorem}
\begin{proof}
Strict concavity gives uniqueness, and the entropy derivative at a zero coordinate ensures that the optimum is interior. The stationarity equations yield \eqref{eq:variational}. The normalization sum in that equation increases strictly from zero to infinity as $b_E$ ranges over $\mathbb R$. Differentiating the normalization condition gives $b_E'=-\E_{\widetilde p_E^{\mathrm{free}}}A$. Substituting this derivative into $\partial_\eta p^{\mathrm{free}}_{E,\xi}=D_\xi p^{\mathrm{free}}_{E,\xi}(A_\xi+b_E')/\tau$ proves the variance identity.
\end{proof}
The resulting target assigns positive probability to every leaf. Its normalization is defined over this full support, rather than only the sibling trajectories in a sampled training group. In a stochastic environment, this reweighting can change observation probabilities that the policy does not control. The causal feasible set below imposes the fixed-environment constraints.

\subsection{Causal response and finite improvement}
\label{app:causal-response}
Write $\xi\succeq v$ when the terminal interaction $\xi$ extends the history at node $v$. A causal leaf law must satisfy total mass one and, at every chance edge,
\begin{equation}
 \sum_{\xi\succeq co}p_\xi=P(o\mid c)\sum_{\xi\succeq c}p_\xi.
 \label{eq:causal-flow-constraint}
\end{equation}
Conversely, a nonnegative law satisfying these equalities is realized by its conditional action probabilities at reached histories. The policy may be chosen arbitrarily at histories that are never reached. We retain a linearly independent set of constraints and write
$\mathcal P_P=\{p\ge0:Bp=\mathbf c\}$ with full-row-rank $B$ and tangent space $T=\ker B$. The vector $\mathbf c$ contains the fixed right-hand sides of the causal constraints; the scalar $b$ remains the stopped row offset.
For positive feasible $p$, define
\begin{equation}
 H_D(p)=\operatorname{diag}\!\left(\frac1{D_\xi p_\xi}\right),\quad
 W_D=H_D^{-1},\quad
 R_D=W_D-W_DB^\top(BW_DB^\top)^{-1}BW_D.
 \label{eq:causal-response-matrix}
\end{equation}
This matrix is independent of the chosen basis of constraints.

\begin{proof}[Proof of Theorem~\ref{thm:causal-response}]
The objective is continuous and strictly concave on the compact feasible set, so the optimum exists and is unique. If the optimum had a zero coordinate, mixing it with $p_0$ would produce a positive entropy gain of order $-\epsilon\log\epsilon$ at that coordinate. Every other zero coordinate would also give a positive entropy gain, whereas changes at positive coordinates are $O(\epsilon)$. For a sufficiently small mixing weight, these gains contradict optimality. The optimum is therefore positive and obeys
\begin{equation}
 \eta A+\beta v-\tau\operatorname{diag}(D^{-1})\log(p/p_0)
 =B^\top\lambda,\qquad Bp=\mathbf c.
 \label{eq:causal-response-kkt}
\end{equation}
The Jacobian of these stationarity and constraint equations with respect to $(p,\lambda)$ is nonsingular. Indeed, a perturbation $(u,\delta\lambda)$ in its null space satisfies $Bu=0$ and $\tau H_Du+B^\top\delta\lambda=0$. Taking the inner product of the latter equality with $u$ gives $\tau u^\top H_Du=0$, so $u=0$. Full row rank of $B$ then gives $\delta\lambda=0$. The implicit-function theorem therefore gives differentiability. Differentiating the stationarity equations with respect to $\eta$ and eliminating the multiplier gives
\begin{equation}
 \dot p=\tau^{-1}R_D(p)A,\qquad
 \frac{d}{d\eta}\E_pA=\tau^{-1}A^\top R_D(p)A.
 \label{eq:causal-law-derivative}
\end{equation}
Equivalently, $R_DA$ is the $H_D$-orthogonal projection of $W_DA$ onto $T$, and
\begin{equation}
 A^\top R_DA
 =\max_{u\in T}\{2A^\top u-u^\top H_Du\}.
 \label{eq:causal-projection-variational}
\end{equation}

For $D=1$ and $u\in T$, let $s_\xi=u_\xi/p_\xi$. This tangent score has zero mean and satisfies $\E_p[s\mid co]=\E_p[s\mid c]$ on every chance edge. Decomposing it into successive changes in conditional expectation therefore leaves only centered increments at action nodes. Conversely, these action increments span the tangent score space. The projection of $A$ onto the increment at action history $h$ is
$\mathbf1\{\xi\succeq h\}(\E_p[A\mid h,a(\xi)]-\E_p[A\mid h])$.
Here $a(\xi)$ is the action taken at $h$ along the leaf path $\xi$. Each increment has conditional mean zero before its action, so increments from different histories are orthogonal. Their squared norms sum to $\mathfrak V_p(A)$, giving $A^\top R_1A=\mathfrak V_p(A)$. Since
$H_1/D_{\max}\preceq H_D\preceq H_1/D_{\min}$,
\eqref{eq:causal-projection-variational} bounds the response between the two stated multiples. Constant $D=d$ gives $R_D=dR_1$.

To establish sharpness with unequal weights, let a fixed chance transition split probability mass between a binary action branch and an uncontrollable leaf. Put all verifier variation in the action branch and assign its leaves weight $D_{\min}$, with the other leaf weighted $D_{\max}$. The entire response then has weight $D_{\min}$, which attains the lower bound. Exchanging the weights attains the upper bound. Adding forced deterministic actions realizes unequal path lengths without introducing additional policy choices.

The response is zero exactly when $A$ has zero inner product with every vector in $T$. This condition is equivalent to every causal law having the same expected score. One direction follows from $q-p\in T$. For the converse, $p_0+\epsilon u$ is feasible for sufficiently small signed $\epsilon$ and every $u\in T$, so equal expected scores force the inner product to vanish. Differentiating \eqref{eq:causal-response-kkt} with respect to $\beta$ similarly gives $dp/d\beta=R_Dv/\tau$.
\end{proof}

\begin{proof}[Proof of Corollary~\ref{cor:causal-flowrl-improvement}]
At $\beta=0$, take the inner product of \eqref{eq:causal-response-kkt} with $p^*-p_0$. Feasibility makes the constraint term vanish, leaving
\[
 \eta\langle p^*-p_0,A\rangle
 =\tau\sum_\xi
 \frac{(p^*_\xi-p_{0\xi})\log(p^*_\xi/p_{0\xi})}{D_\xi}.
\]
The sum on the right equals the symmetrized divergence in \eqref{eq:causal-flowrl-finite-gain}. This divergence vanishes exactly at $p^*=p_0$. By stationarity, this is equivalent to $A$ having zero inner product with every feasible tangent direction.
\end{proof}

\paragraph{Approximation error and uncontrollable variance.}
Let $p^*=p^{\mathrm c}_{\eta,\beta}$ maximize $J(p)=\langle p,\eta A+\beta v\rangle-\tau\mathcal D_D(p\Vert p_0)$. Stationarity and the Bregman identity give
\begin{equation}
 J(p^*)-J(q)=\tau\mathcal D_D(q\Vert p^*),\qquad q\in\mathcal P_P.
 \label{eq:causal-objective-gap}
\end{equation}
Each coordinate divergence is nonnegative, hence
$\mathcal D_D(q\Vert p^*)\ge D_{\max}^{-1}\KL(q\Vert p^*)$.
Pinsker's inequality gives, for any bounded leaf statistic $f$ and gap $\delta=J(p^*)-J(q)$,
\begin{equation}
 |\E_q f-\E_{p^*}f|
 \le\operatorname{osc}(f)\min\{1,\sqrt{D_{\max}\delta/(2\tau)}\}.
 \label{eq:causal-regret-outcome}
\end{equation}
A row loss measured on a sampled batch does not by itself bound this population objective gap. Proposition~\ref{prop:rowfit-outcome} gives an outcome bound when the population row loss and the sampling coverage are controlled. Terminal variance also need not equal controllable variance. The martingale decomposition includes the additional environment term
$\sum_cp(c)\Var_{o\sim P(\cdot\mid c)}(\E_p[A\mid c,o])$.
For two actions succeeding with probabilities $0.2,0.8$ under a uniform reference and $D=1$, zero-energy total variance is $0.25$, but $\tau\,d\E_pA/d\eta=0.09$. If both actions have the same success probability, the response is zero for every positive $D$.

\input{sections/appendix_tree_response}
\input{sections/appendix_mass_dynamic_program}

\subsection{Finite-group guidance calibration}
\label{app:finite-guidance}
We now compare the fixed energies and fitted normalized scores within one sampled group. Use the energies in \eqref{eq:energy}, with $\eta>0$, $\beta\ge0$, and standardized guidance satisfying $\sum_iG_i=0$ and $\nu^2=K^{-1}\sum_iG_i^2\le1$. Write $q_i$ for each episode's normalized log-ratio at the fitted policy.
\begin{theorem}[Binary-outcome separation]
\label{thm:binary-energy-margin}
For a binary-outcome group with $K$ episodes, $0<m<K$ successes, and $\sigma=\sqrt{(m/K)(1-m/K)}$, every successful episode $s$ and failed episode $f$ satisfy
\begin{align}
 E_s-E_f&\ge\mathcal M_{K,m}
 :=\frac{\eta}{\sigma+\epsilon}-\beta\nu\sqrt{2(K-2)},
 \label{eq:binary-energy-gap}\\
 \tau(q_s-q_f)&\ge\mathcal M_{K,m}
             -2\sqrt{K\mathcal L_{\mathrm{traj}}}.
 \label{eq:fitted-outcome-gap}
\end{align}
The energy constant is sharp. Under Theorem~\ref{thm:row-decomposition}'s conditions, $\mathcal L_{\mathrm{row}}$ may replace $\mathcal L_{\mathrm{traj}}$.
\end{theorem}
\begin{proof}
Let $C=I-\mathbf1\mathbf1^\top/K$ be the centering matrix, and let $e_i$ be the $i$th coordinate vector. Cauchy--Schwarz gives
$c^\top G=(Cc)^\top G\ge-\sqrt K\nu\|Cc\|$,
with equality for $G$ opposite to $Cc$. Choosing $c=e_s+e_f$ yields
$G_s+G_f\ge-\nu\sqrt{2(K-2)}$. Since
$E_s-E_f=\eta/(\sigma+\epsilon)+\beta(G_s+G_f)$,
this proves the first claim and its sharpness. The argument includes $K=2$, for which the guidance sum is zero. Writing $q=(q_i)_{i=1}^K$ and $E=(E_i)_{i=1}^K$, set $z=C(\tau q-E)$. Then
$\|z\|^2=2K\mathcal L_{\mathrm{traj}}$ and
$z_s-z_f\ge-\sqrt2\|z\|$,
which proves the residual bound. Equation~\eqref{eq:row-threeway} then gives the corresponding row-loss bound.
\end{proof}
For $\eta=15$, $\beta=0.5$, and $\epsilon=10^{-6}$, the lower bounds on energy margins in mixed binary groups are $15/(0.5+\epsilon)-1\approx29.00$ for $K=4$ and $15/(0.5+\epsilon)-\sqrt3\approx28.27$ for $K=8$. The fitted normalized scores preserve this success--failure ordering whenever $2\sqrt{K\mathcal L_{\mathrm{traj}}}<\mathcal M_{K,m}$. This condition does not establish improved task success from a finite neural update. For general utilities, including ALFWorld's shaped utility, writing $u_i=\sign(A_i)$ gives the analogous pair-specific bound
$E_i-E_j\ge\eta(A_i-A_j)-\beta\nu\sqrt{K(u_i^2+u_j^2)-(u_i-u_j)^2}$.

\paragraph{Availability of outcome contrast.}
\label{app:outcome-availability}
For $K$ independent binary samples with task success probability $p_\star$, a group contains both outcomes with probability $1-p_\star^K-(1-p_\star)^K$. A group is therefore most likely to contain both successes and failures when task reliability is intermediate. This calculation conditions on a single task and its success probability. Pooling tasks with different success probabilities, or evaluating trained policies, does not directly estimate the training gradient.

\input{sections/appendix_guidance_rowfit}

%% file: sections/appendix_tree_response.tex
\subsection{Exact tree decomposition and response algorithm}
\label{app:tree-response}
Fix any positive causal law $p$ with reach masses $m_h=p(h)$, conditional action probabilities $\pi_h$, and terminal weights $D$. For a terminal statistic $f$, compute $d_h$, $\rho_h$, and $z_h^f$ by \eqref{eq:tree-chance-messages}--\eqref{eq:tree-action-messages}. Each $d_h$ lies between the minimum and maximum weights of the descendant leaves, and each $\rho_h$ is a positive probability vector. In general, $z_h^f$ differs from $\E_p[f\mid h]$ because the recursion also reweights later policy choices.

\begin{proposition}[Local decomposition of the constrained metric]
\label{prop:tree-projection}
For terminal functions $f,g$,
\begin{equation}
 f^\top R_D(p)g
 =\sum_{h\in\mathcal H_{\mathrm{act}}}m_hd_h
       \Cov_{a\sim\rho_h}(z_{ha}^f,z_{ha}^g).
 \label{eq:tree-projection-covariance}
\end{equation}
\end{proposition}
\begin{proof}
To compute the quadratic objective on a subtree, fix its incoming signed mass $x$ at node $h$ and consider
\[
 \Psi_h^f(x)=\max_u\left\{
 2\sum_{\xi\succeq h}f_\xi u_\xi
 -\sum_{\xi\succeq h}\frac{u_\xi^2}{D_\xi p_\xi}\right\}
\]
where the maximization is over descendant signed masses $u_\xi$ with total $x$ that satisfy the homogeneous chance constraints. Signed masses may be negative: they represent feasible perturbations, rather than probabilities. Scaling the conditional law gives a feasible allocation for every real $x$. We prove by induction that
\begin{equation}
 \Psi_h^f(x)=2z_h^f x-\frac{x^2}{m_hd_h}+C_h^f.
 \label{eq:tree-quadratic-value}
\end{equation}
The leaf case has $d_\xi=D_\xi$, $z_\xi^f=f_\xi$, and $C_\xi^f=0$.
At a chance node, the environment constraint forces $x_o=P(o\mid c)x$. Summing the child quadratics therefore gives the harmonic formula for $d_c$, the ordinary average under $P$ for $z_c^f$, and $C_c^f=\sum_oC_{co}^f$.

At an action node, let $s_a=m_{ha}d_{ha}$ and $S=\sum_as_a=m_hd_h$. We are free to allocate signed mass among the actions, subject to $\sum_ax_a=x$. Maximizing the sum of the child quadratics under this constraint yields
\begin{equation}
 x_a=\frac{s_a}{S}x+s_a(z_{ha}^f-z_h^f),\qquad
 z_h^f=\frac{\sum_as_az_{ha}^f}{S}.
 \label{eq:tree-quadratic-allocation}
\end{equation}
Substitution gives \eqref{eq:tree-quadratic-value} with
$C_h^f=\sum_aC_{ha}^f+m_hd_h\Var_{\rho_h}(z_{ha}^f)$.
At the root, $x=0$, so the objective in \eqref{eq:causal-projection-variational} equals the sum of these local variances. The continuation scores $z_h^f$ depend linearly on $f$. Applying polarization to the resulting quadratic identity proves \eqref{eq:tree-projection-covariance}.
\end{proof}

\begin{proof}[Proof of Theorem~\ref{thm:tree-causal-response}]
At the optimizer $p$ for energy $E$, let $p_s$ be the optimizer for $E+sg$, where $g$ is a fixed terminal energy direction. Differentiating the stationarity equations gives $\left.dp_s/ds\right|_{s=0}=R_D(p)g/\tau$. Proposition~\ref{prop:tree-projection}, applied with $(f,g)=(A,A)$ and $(A,v)$, gives the two response identities. When $D=d$ is constant, induction through the tree gives $d_h=d$, $\rho_h=\pi_h$, and $z_h^f=\E_p[f\mid h]$.
\end{proof}

\paragraph{Two-pass computation.}
After computing the backward recursion, set the root derivative to $u_{\mathrm{root}}=0$ and propagate it forward using
\begin{equation}
 u_{co}=P(o\mid c)u_c,\qquad
 u_{ha}=\rho_h(a)u_h+
 \frac{m_{ha}d_{ha}}{\tau}(z_{ha}^f-z_h^f).
 \label{eq:tree-forward-action}
\end{equation}
This forward recursion computes the unique quadratic optimizer above with terminal function $f/\tau$. Its values at the leaves equal $R_Df/\tau$. Each pass visits every edge once, so the arithmetic cost and storage are linear in the size of the supplied finite tree. This cost assumes that the tree is available explicitly. It does not include the cost of enumerating the tree or optimizing an implicitly represented policy.

\begin{figure}[H]\centering
\includegraphics[width=0.9\linewidth]{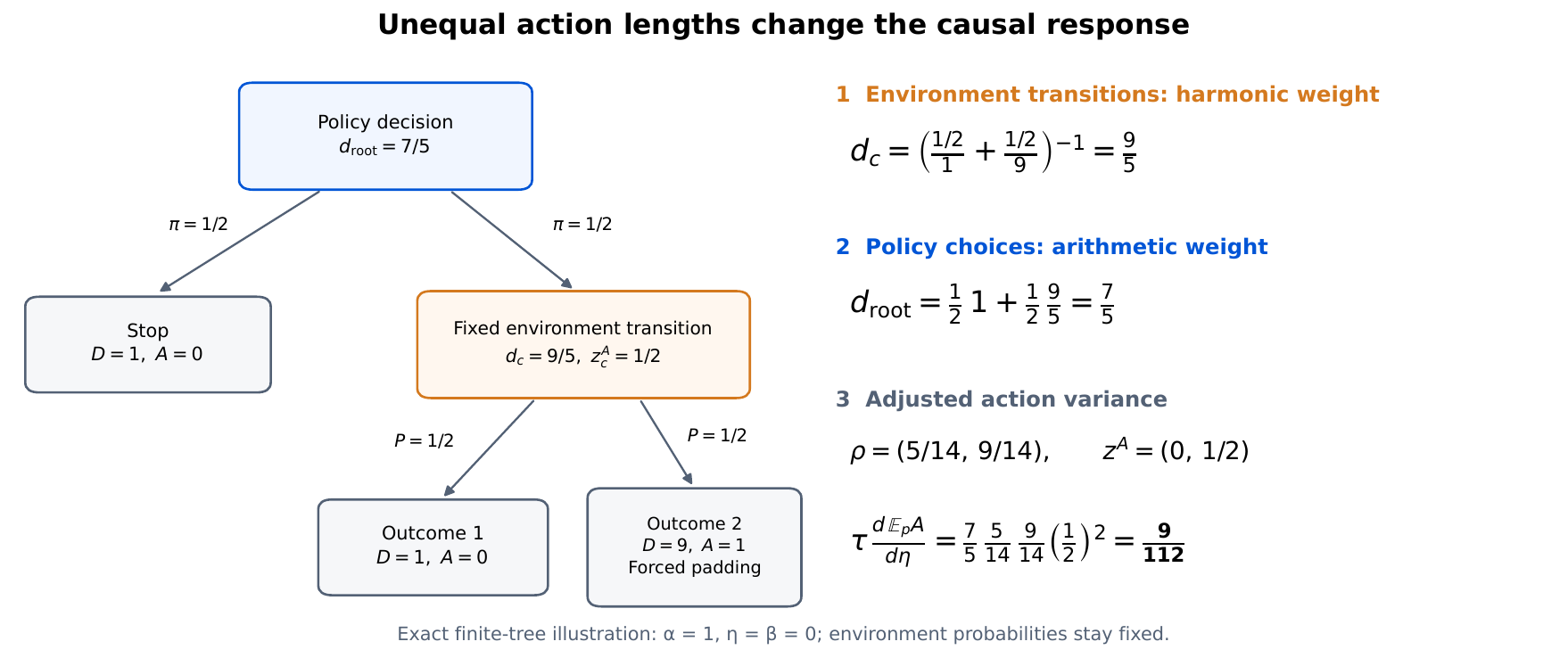}
\caption{\textbf{Unequal future lengths distinguish environment transitions from policy choices.} With $\alpha=1$ and zero energy, the reference is the causal optimum. The root chooses each action with probability $1/2$. The right action is followed by a random observation with equal probabilities fixed by the environment. Adding forced deterministic actions after its successful outcome produces action length nine without introducing another choice. The harmonic chance weight is $9/5$, the arithmetic root weight is $7/5$, and $\tau\,d\E_pA/d\eta=9/112$. The figure illustrates the exact finite-tree calculation; it does not report benchmark measurements.}
\label{fig:unequal-length-tree}
\end{figure}

In Figure~\ref{fig:unequal-length-tree}, $z_{\mathrm{right}}^A=1/2$ and $\rho_{\mathrm{root}}(\mathrm{right})=9/14$. Thus the exact response is $(7/5)(5/14)(9/14)(1/2)^2=9/112$, while $\tau\,d\pi(\mathrm{right})/d\eta=9/56$. The fair environment probabilities remain fixed. Replacing the harmonic chance weight by an arithmetic average gives an incorrect response.

\paragraph{Numerical verification.}
We compare the recursion with a dense computation of the constrained-metric projection on 48 random finite trees. These trees include variable lengths, chance branches, and multiple decisions. The checks cover derivatives of the full leaf distribution, cross-covariances, forward allocations, and feasible Newton directions. The maximum discrepancy between the compared full vectors is approximately $1.9\times10^{-14}$. These computations provide independent numerical checks of the finite-tree identities; they do not evaluate agent performance in the environments.

%% file: sections/appendix_mass_dynamic_program.tex
\subsection{Mass-dependent optimization and continuation coupling}
\label{app:causal-mass-dp}
The response algorithm takes a causal leaf distribution as input. We now give a dynamic program that characterizes the population optimum itself. For incoming mass $m\ge0$ at node $h$, define
\begin{equation}
 F_h(m)=\max_{\substack{\text{causal descendant masses }q\\
                        \sum_{\xi\succeq h}q_\xi=m}}
 \sum_{\xi\succeq h}\left[
 q_\xi E_\xi-\frac{\tau}{D_\xi}
 \left(q_\xi\log\frac{q_\xi}{p_{0\xi}}-q_\xi\right)\right].
 \label{eq:mass-value-function}
\end{equation}
The reference probabilities in this definition are the original unconditional probabilities of the leaves. We have omitted only constants that depend on the reference.

\begin{proposition}[Mass-dependent dynamic program]
\label{prop:mass-dynamic-program}
Set $F_h(0)=0$. For $m>0$,
\begin{align}
 F_\xi(m)&=mE_\xi-\frac{\tau}{D_\xi}
          \left(m\log\frac{m}{p_{0\xi}}-m\right),\label{eq:mass-leaf}\\
 F_c(m)&=\sum_oF_{co}(P(o\mid c)m),\label{eq:mass-chance}\\
 F_h(m)&=\max_{\substack{m_a\ge0\\\sum_am_a=m}}
                     \sum_aF_{ha}(m_a).\label{eq:mass-action}
\end{align}
Each $F_h$ is smooth and strictly concave on $(0,\infty)$. Each optimal action allocation is positive, unique, and satisfies
\begin{equation}
 F_{ha}'(m_a)=\lambda_h\quad\text{for every }a,\qquad \sum_am_a=m.
 \label{eq:mass-equal-marginals}
\end{equation}
The original optimum has value $F_{\mathrm{root}}(1)-\tau\sum_\xi p_{0\xi}/D_\xi$ and is recovered by following the optimizing allocations from root mass one.
\end{proposition}
\begin{proof}
At a leaf, the recursion is its objective contribution. At a chance node, the environment fixes the allocation to its children. At an action node, the allocation is optimized subject to its total mass. These three cases give the stated recursions. At a leaf, $F_\xi'(m)=E_\xi-(\tau/D_\xi)\log(m/p_{0\xi})$ and $F_\xi''(m)=-\tau/(D_\xi m)<0$. As the mass increases, the first derivative ranges from $+\infty$ to $-\infty$. Continuity at zero, smoothness, negative curvature, and these derivative limits are preserved at a chance node, where
\mbox{$F_c''(m)=\sum_oP(o\mid c)^2F_{co}''(P(o\mid c)m)<0$}.

At an action node, strict concavity gives a unique maximizer on the compact allocation simplex. This maximizer is interior. Indeed, moving a small amount of mass from a positive child to a child with zero mass increases the objective because the latter's derivative diverges to $+\infty$. The stationarity condition is therefore \eqref{eq:mass-equal-marginals}. Each inverse marginal function $r_a(\lambda)=(F_{ha}')^{-1}(\lambda)$ is smooth, positive, strictly decreasing, and ranges from infinity to zero. Consequently, $\sum_ar_a(\lambda)=m$ has exactly one solution. The implicit-function theorem gives smooth allocations and
\[
 F_h'(m)=\lambda_h,\qquad
 F_h''(m)=\left(\sum_a\frac1{F_{ha}''(m_a)}\right)^{-1}<0.
\]
The inverse relation between incoming mass and the common marginal value gives the derivative limits. Continuity at zero follows because all child masses lie in $[0,m]$ and their values converge to zero. This completes the induction.
\end{proof}

These allocations can be computed by nested one-dimensional root searches because the marginal functions are monotone. This characterizes how to find the optimum, but it does not give a linear-time bound for that optimization.

\paragraph{Continuation policies depend on incoming mass.}
At an optimizing allocation, define $d_h(m)=-\tau/[mF_h''(m)]$ and $\pi_h(a;m)=m_a/m$. In the following identities, $d_{ha}$ is evaluated at the optimizing child mass $m_a$, and $d_h$ at the incoming mass $m$. The preceding curvature identities give the same harmonic chance and arithmetic action recursions as the response calculation. Holding the energy, reference, and environment fixed, differentiating \eqref{eq:mass-equal-marginals} yields
\begin{equation}
 \frac{dm_a}{dm}=\frac{m_ad_{ha}}{md_h},\qquad
 \frac{\partial\log\pi_h(a;m)}{\partial\log m}
 =\frac{d_{ha}}{d_h}-1.
 \label{eq:mass-policy-coupling}
\end{equation}
The action probabilities are therefore unchanged to first order by a change in the probability of reaching the node exactly when the effective weights of its children agree.

For an equivalent energy interpretation, let $m_0=p_0(h)$ and let $q,q_0$ be the conditional leaf distributions within the subtree under the candidate and reference laws. Thus $p_\xi=mq_\xi$ and $p_{0\xi}=m_0q_{0\xi}$. Substituting these factorizations into the subtree's contribution to the original regularized objective, including its reference constants, gives
\begin{equation}
 m\!\left[\left\langle q,E-\tau D^{-1}\log(m/m_0)\right\rangle
       -\tau\mathcal D_D(q\Vert q_0)\right]
 +\tau(m-m_0)\E_{q_0}D^{-1}.
 \label{eq:mass-continuation-energy}
\end{equation}
The final term is independent of $q$. When the terminal weights are unequal, changing the incoming mass therefore changes the relative energies of the possible continuations. For two terminal actions with $D=(1,9)$, zero energy, and reference masses $(1/4,1/4)$, the conditional optimum at $m=1/2$ is uniform. Nevertheless, the logarithmic derivatives of its two action probabilities with respect to incoming mass are $-4/5$ and $4/5$.

When $D=d$ is constant, every continuation receives the same energy shift. The recursion then reduces to the reference-regularized Bellman equations:
\[
 V_c=\sum_oP(o\mid c)V_{co},\qquad
 V_h=\frac{\tau}{d}\log\sum_a\pref(a\mid h)e^{dV_{ha}/\tau},
 \qquad V_\xi=E_\xi.
\]
Indeed, $F_h(m)=mV_h-(\tau/d)m\log(m/p_0(h))+(\tau/d)m$. The ordinary regularized Bellman construction is established prior work~\citep{geist2019regularized}. The dependence on incoming mass in the unequal-weight case arises from the terminal inverse-length weighting.

\paragraph{A constructive ascent direction.}
At any positive causal law $p$, let $J(p)=\langle p,E\rangle-\tau\mathcal D_D(p\Vert p_0)$ and let its gradient have coordinates
$g_\xi(p)=E_\xi-(\tau/D_\xi)\log(p_\xi/p_{0\xi})$. The two-pass vector
\begin{equation}
 u=\tau^{-1}R_D(p)g(p),\qquad
 g(p)^\top u=\tau u^\top H_D(p)u\ge0
 \label{eq:tree-newton-direction}
\end{equation}
is the exact equality-constrained Newton direction. To verify this statement, maximize
$g^\top u-(\tau/2)u^\top H_Du$ over $Bu=0$ and apply the stationarity equation for this quadratic problem. The Newton direction is zero exactly at the unique optimum. Otherwise, taking a sufficiently small positive step in this direction keeps every probability positive, preserves $Bp=\mathbf c$, and increases $J$. This calculation applies to an explicitly supplied population tree. It does not provide a global iteration bound or a convergence guarantee for neural training.

%% file: sections/appendix_guidance_rowfit.tex
\subsection{Finite outcome protection from terminal anchoring}
\label{app:guidance-anchoring}
All features, terminal weights, reference probabilities, and environment
kernels in this subsection are fixed. The feature $v$ includes the stopped
sign factor in the FlowBalance energy. The results concern the causal
population target, not convergence of the neural training procedure.

\begin{proof}[Proof of Theorem~\ref{thm:finite-guidance-anchoring}]
Write $e=v-\kappa A$, $a=\eta+\kappa\beta$, $p=p^{\mathrm c}_{\eta,\beta}$, and $T=\|p-p_0\|_{\mathrm{TV}}$.
At this positive causal optimizer, the stationarity equation has the form
\[
 aA+\beta e-\tau D^{-1}\log(p/p_0)=B^\top\lambda.
\]
Taking its inner product with $p-p_0$ removes the constraint term and gives
the exact identity
\begin{equation}
 a\langle p-p_0,A\rangle
 =\tau[\mathcal D_D(p\Vert p_0)+\mathcal D_D(p_0\Vert p)]
       -\beta\langle p-p_0,e\rangle.
 \label{eq:guided-reference-identity}
\end{equation}
For any multiplier $\lambda'$, feasibility implies
\[
 \langle p-p_0,e\rangle
 =\langle p-p_0,e-B^\top\lambda'\rangle
 \le T\operatorname{osc}(e-B^\top\lambda').
\]
Taking the infimum over the multiplier bounds this guidance inner product by
$T\varepsilon_{\mathrm c}(e)=T\varepsilon_\kappa$.

Each coordinate of the symmetrized weighted divergence is nonnegative.
The sharp Jeffreys--total-variation inequality
\citep{sason2015tight}, with Jeffreys divergence here defined as the full
sum of the two KL directions, therefore gives
\begin{align*}
 \mathcal D_D(p\Vert p_0)+\mathcal D_D(p_0\Vert p)
 &\ge D_{\max}^{-1}
       [\KL(p\Vert p_0)+\KL(p_0\Vert p)]\\
 &\ge\frac{4}{D_{\max}}T\operatorname{atanh}(T).
\end{align*}
We give a proof of the same binary-reduction inequality in
\eqref{eq:jeffreys-tv-sharp}. Substituting this divergence bound into the exact identity above proves
\eqref{eq:guided-finite-gain-lower}. Since $\operatorname{atanh}T\ge T$,
\[
 \frac{4\tau}{D_{\max}}T\operatorname{atanh}T
       -\beta\varepsilon_\kappa T
 \ge\frac{4\tau}{D_{\max}}
       \left(T-\frac{D_{\max}\beta\varepsilon_\kappa}{8\tau}\right)^2
       -\frac{D_{\max}\beta^2\varepsilon_\kappa^2}{16\tau}.
\]
Dividing the resulting inequality by $a>0$ proves the quadratic bound. If
$\varepsilon_\kappa=0$, then $v-\kappa A\in\operatorname{range}(B^\top)$,
because this row space is closed and contains the constant vector.
Thus $p=p^{\mathrm c}_{a,0}$. The finite FlowRL identity gives strict gain
exactly when causal policies can attain different expectations of $A$.
\end{proof}

\paragraph{Sharpness and a positive-gain condition.}
Fix positive $\eta,\beta,\tau,d$ and use a binary simplex, uniform reference,
and constant terminal weight $D=d$. For $\varepsilon>0$, take
\[
 A_\varepsilon=\left(\frac{\beta\varepsilon}{4\eta},
                       -\frac{\beta\varepsilon}{4\eta}\right),\qquad
 v_\varepsilon=(-\varepsilon/2,\varepsilon/2),\qquad\kappa=0.
\]
Then $\varepsilon_{\mathrm c}(v_\varepsilon)=\varepsilon$ and
$\eta A_\varepsilon+\beta v_\varepsilon
=(-\beta\varepsilon/4,\beta\varepsilon/4)$. Direct normalization yields
\begin{equation}
 \E_pA_\varepsilon-\E_{p_0}A_\varepsilon
 =-\frac{\beta\varepsilon}{4\eta}
      \tanh\!\left(\frac{d\beta\varepsilon}{4\tau}\right)
 =-\frac{d\beta^2\varepsilon^2}{16\tau\eta}+O(\varepsilon^4).
 \label{eq:guided-sharp-binary}
\end{equation}
No smaller universal quadratic coefficient is possible. The coefficient is
sharp over the class of admissible feature pairs. In this construction,
the verifier feature varies with $\varepsilon$. The argument does not
claim that arbitrarily small guidance harms a fixed nonconstant verifier.
Adding a suitable constant to $A_\varepsilon$ leaves the gain unchanged and puts it
in $[0,1]$ for sufficiently small $\varepsilon$.

The nonquadratic bound is strictly positive whenever
\[
 T>\tanh\!\left(\frac{D_{\max}\beta\varepsilon_\kappa}{4\tau}\right).
\]
The condition compares the magnitude of the change in the causal law with
the residual guidance misalignment. Table~\ref{tab:cross-model-gains} does not
estimate the population quantities needed to evaluate this condition or
the bound. The coefficient $\kappa$ is chosen for the analysis; it is not
an additional parameter fitted by the implemented method.

\paragraph{Positive trajectory correlation can still give harmful guidance.}
Consider a four-leaf tree with an initial fair chance variable
$c\in\{-1,1\}$, followed by a policy action $a\in\{-1,1\}$. The reference
chooses both actions uniformly, and $D=1$. Set
$A(c,a)=2c+a$ and $v(c,a)=2c-a$.
The term $2c$ has expectation zero under every causal policy. Consequently,
the target action law in either chance branch is
\[
 \pi_{\eta,\beta}(a\mid c)
 =\frac{\exp[(\eta-\beta)a/\tau]}
        {2\cosh[(\eta-\beta)/\tau]}.
\]
Let $s=(\eta-\beta)/\tau$. Then
\[
 \Cov_p(A,v)=4-\operatorname{sech}^2(s)>0,
 \qquad
 \frac{d}{d\beta}\E_pA
 =-\frac{1}{\tau}\operatorname{sech}^2(s)<0.
\]
At $\eta=\beta>0$, the causal target equals the reference. The raw covariance
is $3$ and the correlation is $3/5$, even though the guidance response is $-1/\tau$.
The same sign discrepancy
holds at every finite $\eta>0$ and $\beta\ge0$.
The positive trajectory correlation comes from the shared environment
component. The action-level response instead captures the opposing
preferences over the two available actions. This finite
tree illustrates the distinction; its construction is separate from the
benchmark traces.

\subsection{A population row-loss bound for terminal outcomes}
\label{app:rowfit-outcome-proof}
Fix one task and the same finite causal set. Let $q>0$ be any causal law
and let $\mu_\xi>0$ be a probability distribution over its feasible leaves.
The action mask must contain every variable policy-decision factor; omitted
factors may instead be fixed and cancel. Environment kernels and the initial
observation law are the same for $q$ and $p_0$. Thus the complete masked
action log-ratio equals $\log(q_\xi/p_{0\xi})$.

For episode $\xi$, let its nonoverlapping rows have positive counts
$L_{\xi r}$, weights $w_{\xi r}=L_{\xi r}/L_\xi$, and masked log-ratios
$\ell_{\xi r}$ evaluated with the original conditional histories. Then
$\sum_r\ell_{\xi r}=\log(q_\xi/p_{0\xi})$ and
$\sum_rL_{\xi r}=L_\xi$. Set $D_\xi=L_\xi$, and define
\begin{align}
 r_\xi&=\frac{\tau}{L_\xi}\log\frac{q_\xi}{p_{0\xi}}
             -\eta A_\xi-\beta v_\xi-b,
 \label{eq:rowfit-full-residual}\\
 \mathcal L_{\mu,\mathrm{row}}(q;b)
 &=\frac12\sum_\xi\mu_\xi\sum_rw_{\xi r}
 \left(\tau\frac{\ell_{\xi r}}{L_{\xi r}}
                    -\eta A_\xi-\beta v_\xi-b\right)^2.
 \label{eq:rowfit-population-loss}
\end{align}
The energies and task offset are stopped and fixed. This population loss
averages over a sampling distribution that assigns positive probability
to every feasible leaf. A loss observed on a finite training batch need
not equal this population quantity.

\begin{proof}[Proof of Proposition~\ref{prop:rowfit-outcome}]
Write $e=v-\kappa A$ and $a=\eta+\kappa\beta$. The definition of $r$ and
the equality $\langle q-p_0,\mathbf1\rangle=0$ give, for arbitrary $q$,
\[
 a\langle q-p_0,A\rangle
 =\tau[\mathcal D_D(q\Vert p_0)+\mathcal D_D(p_0\Vert q)]
       -\beta\langle q-p_0,e\rangle-\langle q-p_0,r\rangle.
\]
The absolute inner product $|\langle q-p_0,e\rangle|$ is at most
$\varepsilon_\kappa\|q-p_0\|_{\mathrm{TV}}$, as in the previous proof.
Weighted Cauchy--Schwarz bounds the final term by
\[
 |\langle q-p_0,r\rangle|
 \le\left(\sum_\xi\frac{(q_\xi-p_{0\xi})^2}{\mu_\xi}\right)^{1/2}
     \left(\sum_\xi\mu_\xi r_\xi^2\right)^{1/2}.
\]
The residual for a complete episode equals the token-weighted mean of
its row residuals. Jensen's
inequality, or the exact row decomposition, gives
$\sum_\xi\mu_\xi r_\xi^2\le2\mathcal L_{\mu,\mathrm{row}}(q;b)$.
Combining the exact identity with the guidance and residual bounds proves the result.
\end{proof}

\paragraph{Separate fitting error from row dispersion and causal offsets.}
We can sharpen the residual bound by separating within-episode score
dispersion from the error in fitting the complete episode. For a leaf-indexed vector $u$, write $\|u\|_{L^2(\mu)}^2=\sum_\xi\mu_\xi u_\xi^2$, and define
\[
 V_\mu=\sum_\xi\mu_\xi\sum_rw_{\xi r}
 \left(\frac{\ell_{\xi r}}{L_{\xi r}}
      -\frac{1}{L_\xi}\log\frac{q_\xi}{p_{0\xi}}\right)^2,
 \qquad
 \sigma_{\mu,\mathrm c}(r)
 =\inf_\lambda\|r-B^\top\lambda\|_{L^2(\mu)}.
\]
Using the coverage factor $C_\mu(q,p_0)$ from \eqref{eq:rowfit-coverage}, the variance identity and feasibility give
\begin{equation}
 \sigma_{\mu,\mathrm c}(r)^2
 \le\|r\|_{L^2(\mu)}^2
 =2\mathcal L_{\mu,\mathrm{row}}(q;b)-\tau^2V_\mu,
 \qquad
 |\langle q-p_0,r\rangle|
 \le\sqrt{C_\mu(q,p_0)}\,\sigma_{\mu,\mathrm c}(r).
 \label{eq:rowfit-residual-variance}
\end{equation}
Thus within-episode score dispersion contributes an additional penalty
to the row loss, even when the complete episode is fitted exactly.
At the exact causal optimizer, stationarity places $r$ in the row space
of the constraint matrix. The projected residual term therefore vanishes
even if the raw row loss is positive.
Under consistent row refinement with the same energies and offset,
$2\mathcal L_{\mu,\mathrm{row}}-\tau^2V_\mu=\|r\|_{L^2(\mu)}^2$
is unchanged, even when the row loss itself increases.
This conclusion agrees with the causal-feasibility analysis. An
unconstrained target with zero residual need not be attainable when the
environment is stochastic.

\paragraph{Why coverage is necessary.}
Consider three terminal actions, reference
$p_0=(1/2,2/5,1/10)$, policy law $q=(1/2,1/10,2/5)$, fixed score
$A=(0,1,0)$, and $\eta=\tau=D=1$, $\beta=b=0$.
If fitting observes only the first leaf, its residual and row loss are
zero, although $\E_qA-\E_{p_0}A=-3/10$.
For positive sampling laws $\mu=(1-2\epsilon,\epsilon,\epsilon)$,
the population loss tends to zero as $\epsilon\downarrow0$ but
$C_\mu(q,p_0)=0.18/\epsilon$ diverges. The product appearing in the bound
therefore retains the effect of the unobserved error. This example shows
why a guarantee based on training loss also requires a coverage or
generalization condition.

The proposition gives a conditional terminal-outcome guarantee in terms of
the represented objective and sampling coverage. Applying it to a trained
policy requires a population-loss estimate and a sampling-coverage bound.
The benchmark evaluation reports terminal outcomes rather than a certificate
of these conditions.

\paragraph{Controlled finite-tree checks.}
We check 1,000 variable-length causal targets and 1,000 arbitrary positive causal row fits, verifying the identities, both guidance bounds, the projected residual, and invariance under row refinement. The largest discrepancy in an identity is below $10^{-13}$. We check binary sharpness and the correlation and coverage examples separately. All of these checks use specified population constructions; they do not add benchmark measurements.

%% file: sections/appendix_statistical.tex
\subsection{Energy perturbations modulo causal constraints}
\label{app:statistical-energy}
Throughout this section, $\mathcal P_P=\{p\ge0:Bp=\mathbf c\}$ denotes the fixed causal polytope of a finite tree. This set is contained in the probability simplex and contains a positive reference $p_0$. The rows of $B$ are linearly independent and include the constraint that total mass equals one. We hold the terminal weights $D_\xi>0$, scale $\tau>0$, reference, and environment dynamics fixed. For a finite energy vector $E$, define the objective $J_E$, its optimizer $p_E$, and its optimal value $\mathcal G(E)$ by
\[
 J_E(p)=\langle p,E\rangle-\tau\mathcal D_D(p\Vert p_0),\qquad
 p_E=\arg\max_{p\in\mathcal P_P}J_E(p),\qquad
 \mathcal G(E)=J_E(p_E).
\]
The earlier positivity and stationarity arguments apply to every finite $E$. They give
\begin{equation}
 \nabla\mathcal G(E)=p_E,\qquad
 \nabla^2\mathcal G(E)=\tau^{-1}R_D(p_E).
 \label{eq:energy-value-hessian}
\end{equation}
The matrix $R_D(p)$ has image $\ker B$ and null space $\operatorname{range}(B^\top)$. These spaces do not depend on $p$.

\paragraph{Energy errors that leave the target unchanged.}
For every feasible $p$,
$\langle p,B^\top\lambda\rangle=\lambda^\top\mathbf c$.
Consequently,
\begin{equation}
 p_{E+B^\top\lambda}=p_E,\qquad
 \mathcal G(E+B^\top\lambda)=\mathcal G(E)+\lambda^\top\mathbf c.
 \label{eq:energy-gauge-invariance}
\end{equation}
Since the constant vector belongs to $\operatorname{range}(B^\top)$,
\begin{equation}
 \varepsilon_{\mathrm c}(e)
 =2\inf_\lambda\|e-B^\top\lambda\|_\infty.
 \label{eq:energy-quotient-norm}
\end{equation}
To see this equality, subtract the midpoint of a vector's largest and smallest entries. The resulting sup norm is half the vector's oscillation, and this constant shift is already allowed by the constraint row space. Thus $\varepsilon_{\mathrm c}$ is a norm on the quotient by that row space: it measures energies up to changes that leave the target unchanged. It vanishes precisely for vectors in that row space, which is closed in finite dimensions. An energy error can therefore have large entries while leaving the target distribution unchanged.

\begin{proof}[Proof of Theorem~\ref{thm:causal-energy-stability}]
The sufficient condition for $p_E=p_F$ follows from \eqref{eq:energy-gauge-invariance}. To prove necessity, suppose the two targets agree and subtract their stationarity equations at the common positive optimizer. The log-ratio terms cancel, giving $E-F=B^\top(\lambda_E-\lambda_F)$.

When the targets differ, subtract their stationarity equations and take the inner product with $p_E-p_F$. Feasibility gives $B(p_E-p_F)=0$, so
\[
 \langle p_E-p_F,E-F\rangle
 =\tau\sum_\xi
 \frac{(p_{E,\xi}-p_{F,\xi})\log(p_{E,\xi}/p_{F,\xi})}{D_\xi}.
\]
The sum equals the symmetrized weighted divergence, proving
\eqref{eq:causal-energy-finite-identity}. Set $v=\|p_E-p_F\|_{\mathrm{TV}}$, where $\|p-q\|_{\mathrm{TV}}=\frac12\|p-q\|_1$, and let $\varepsilon=\varepsilon_{\mathrm c}(E-F)$. For any multiplier,
\[
 \langle p_E-p_F,E-F\rangle
 =\langle p_E-p_F,E-F-B^\top\lambda\rangle
 \le v\,\operatorname{osc}(E-F-B^\top\lambda).
\]
Taking the infimum over the multiplier gives the upper bound $v\varepsilon$ for this inner product.

For the lower bound, each coordinate of the symmetrized divergence is nonnegative, hence
\[
 \mathcal D_D(p\Vert q)+\mathcal D_D(q\Vert p)
 \ge D_{\max}^{-1}\,[\KL(p\Vert q)+\KL(q\Vert p)].
\]
We use the sharp relation
\begin{equation}
 \KL(p\Vert q)+\KL(q\Vert p)
 \ge4\|p-q\|_{\mathrm{TV}}\operatorname{atanh}\|p-q\|_{\mathrm{TV}}.
 \label{eq:jeffreys-tv-sharp}
\end{equation}
To verify the inequality for positive $p,q$, set $v=\|p-q\|_{\mathrm{TV}}$, partition the leaves into $S=\{\xi:p_\xi>q_\xi\}$ and its complement, and apply the log-sum inequality. Set $a=p(S)$ and $c=q(S)$, so $a-c=v$. The resulting two Bernoulli KL terms sum to
$v\log[a(1-c)/(c(1-a))]$. For fixed $v\in(0,1)$, the ratio inside the logarithm equals $1+v/[c(1-v-c)]$. It is minimized at $c=(1-v)/2$ and $a=(1+v)/2$, which gives $4v\operatorname{atanh}(v)$. When $v=0$, both sides of the desired inequality are zero. Since all target coordinates are positive, $v<1$.

Combining these inequalities yields
$4\tau v\operatorname{atanh}(v)/D_{\max}\le v\varepsilon$.
When $v>0$, divide this inequality by the positive total-variation distance and apply the monotonicity of $\tanh$ to obtain \eqref{eq:causal-energy-tv}. When the distance is zero, the bound already holds. The simpler bound
$v\le D_{\max}\varepsilon/(4\tau)$ follows from $\tanh x\le x$.

The loss from using the target for energy $F$ in the objective for energy $E$ satisfies
\begin{equation}
 J_E(p_E)-J_E(p_F)
 =\tau\mathcal D_D(p_F\Vert p_E)
 =\mathcal G(E)-\mathcal G(F)-\langle p_F,E-F\rangle.
 \label{eq:energy-one-sided-gap}
\end{equation}
This identity follows from the weighted Bregman identity and stationarity, or directly by expanding its terms. To obtain the finite bound, let $e=F-E$ and $p_s=p_{E+se}$. The fundamental theorem of calculus gives
\[
 J_E(p_E)-J_E(p_F)
 =\int_0^1\langle p_F-p_s,e\rangle\,ds
 \le\varepsilon\int_0^1
 \tanh\!\left(\frac{D_{\max}(1-s)\varepsilon}{4\tau}\right)\,ds.
\]
The final inequality applies the total-variation result to the energy difference $(1-s)e$ after removing any constraint-row component of $e$. Evaluating the integral gives
$(4\tau/D_{\max})\log\cosh[D_{\max}\varepsilon/(4\tau)]$.
The quadratic bound follows from $\log\cosh x\le x^2/2$. This inequality follows by integrating $\tanh x\le x$ for $x\ge0$ and then using the evenness of the two sides.
\end{proof}

\paragraph{Sharpness and the statistical curvature.}
Let the feasible set be a binary simplex with reference $(1/2,1/2)$ and constant $D=d$. For
$E=(t/4,-t/4)$ and $F=(-t/4,t/4)$, the quotient error is $|t|$ and
\[
 \|p_E-p_F\|_{\mathrm{TV}}=\tanh(d|t|/(4\tau)).
\]
Thus this example attains the finite total-variation bound for every perturbation size. To establish sharpness of the quadratic objective coefficient, take $F=0$ and $E=(t/2,-t/2)$. Then
\[
 J_E(p_E)-J_E(p_F)=\frac{\tau}{d}\log\cosh(dt/(2\tau))
 =\frac{dt^2}{8\tau}+O(t^4).
\]
This expansion proves that the quadratic coefficient $1/8$ is locally sharp. It does not establish sharpness of the intermediate log-cosh bound.

The quadratic constant also follows directly from the local geometry. For $r=e-B^\top\lambda$,
\begin{equation}
 e^\top R_D(p)e=r^\top R_D(p)r
 \le D_{\max}\mathfrak V_p(r)
 \le D_{\max}\Var_p(r)
 \le\frac{D_{\max}}4\operatorname{osc}(r)^2.
 \label{eq:energy-curvature-bound}
\end{equation}
Taking the infimum over the constraint-row component and integrating the Hessian along $F+s(E-F)$ with weight $1-s$ gives the same $1/8$ coefficient. The constrained metric therefore controls both finite target stability and the local statistical response.

\begin{proposition}[Combining energy error and imperfect optimization]
\label{prop:energy-optimization-error}
Let $q\in\mathcal P_P$ satisfy $J_F(p_F)-J_F(q)\le\delta$. With $\varepsilon=\varepsilon_{\mathrm c}(E-F)$,
\begin{equation}
 J_E(p_E)-J_E(q)
 \le\left(\sqrt\delta+
           \varepsilon\sqrt{\frac{D_{\max}}{8\tau}}\right)^2.
 \label{eq:energy-optimization-error}
\end{equation}
\end{proposition}
\begin{proof}
Decompose the true objective gap using the intermediate target $p_F$. The true-objective loss of this intermediate target is bounded by
$D_{\max}\varepsilon^2/(8\tau)$. The remaining term is
$J_F(p_F)-J_F(q)+\langle p_F-q,E-F\rangle$.
Its energy perturbation is at most $\varepsilon\|p_F-q\|_{\mathrm{TV}}$.
Since $J_F(p_F)-J_F(q)=\tau\mathcal D_D(q\Vert p_F)$, the earlier Pinsker bound gives
$\|p_F-q\|_{\mathrm{TV}}\le\sqrt{D_{\max}\delta/(2\tau)}$.
Adding these bounds and completing the square yields the stated inequality.
\end{proof}
The proposition separates error in the estimated target from error in population optimization. A separate argument would be needed to relate the sampled stopped row loss to $\delta$. The proposition alone therefore does not establish convergence of the implemented trainer.

\subsection{Asymptotic uncertainty in the causal target}
\label{app:energy-asymptotics}
Let $M=|\Omega|$ be the fixed number of feasible leaves, and let $N$ index the amount of information used to estimate the frozen energy. Define the Euclidean projection onto the tangent space by
\[
 \Pi_T=I-B^\top(BB^\top)^{-1}B,\qquad T=\ker B.
\]
The Euclidean projection removes the component of an energy perturbation in the constraint row space. The target's response is determined by the scaled Jacobian $\mathsf R=R_D(p_E)$, which satisfies $\mathsf R\Pi_T=\Pi_T\mathsf R=\mathsf R$.

\begin{theorem}[Causal delta law and quadratic objective loss]
\label{thm:causal-energy-clt}
Suppose
\begin{equation}
 \sqrt N\,\Pi_T(\widehat E_N-E)\Rightarrow Z\sim\mathcal N(0,\Sigma_T).
 \label{eq:energy-quotient-clt}
\end{equation}
Then
\begin{align}
 \sqrt N(p_{\widehat E_N}-p_E)
 &\Rightarrow\mathcal N(0,\mathsf R\Sigma_T\mathsf R/\tau^2),
 \label{eq:energy-law-clt}\\
 \sqrt N(\langle p_{\widehat E_N},f\rangle-\langle p_E,f\rangle)
 &\Rightarrow\mathcal N(0,f^\top \mathsf R\Sigma_T\mathsf R f/\tau^2),
 \label{eq:energy-statistic-clt}\\
 N[J_E(p_E)-J_E(p_{\widehat E_N})]
 &\Rightarrow Z^\top \mathsf R Z/(2\tau).
 \label{eq:energy-regret-limit}
\end{align}
The second line holds for every fixed leaf statistic $f$. If the scaled objective losses are uniformly integrable, their expectations converge to $\operatorname{tr}(\mathsf R\Sigma_T)/(2\tau)$.
\end{theorem}
\begin{proof}
Set $h_N=\Pi_T(\widehat E_N-E)$. Equation~\eqref{eq:energy-gauge-invariance} gives
$p_{\widehat E_N}=p_{E+h_N}$ exactly. This equality holds even if the removed error in the constraint row space does not converge. The assumed central limit theorem gives $h_N=O_p(N^{-1/2})$. Differentiating the stationarity equations yields the expansion
\[
 p_{E+h_N}=p_E+\tau^{-1}\mathsf R h_N+o_p(N^{-1/2}).
\]
The ordinary finite-dimensional delta method~\citep{vandervaart1998asymptotic} proves the first two limits.

For the objective loss, let $\Delta p_N=p_{E+h_N}-p_E$. By \eqref{eq:energy-one-sided-gap} and a second-order expansion at the positive law $p_E$,
\[
 J_E(p_E)-J_E(p_{E+h_N})
 =\frac{\tau}{2}\Delta p_N^\top H_D(p_E)\Delta p_N
       +o_p(\|\Delta p_N\|^2).
\]
The response matrix satisfies $\mathsf R H_D\mathsf R=\mathsf R$. This identity follows from its constrained inverse-Hessian formula, or equivalently from its characterization as a metric projection. Substituting the first-order expansion of the target distribution gives
\[
 N[J_E(p_E)-J_E(p_{E+h_N})]
 =\frac{1}{2\tau}(\sqrt N h_N)^\top \mathsf R(\sqrt N h_N)+o_p(1).
\]
The continuous mapping theorem proves \eqref{eq:energy-regret-limit}. Uniform integrability then permits convergence of expectations. For the centered Gaussian vector $Z$, the expected quadratic form is $\E[Z^\top \mathsf R Z]=\operatorname{tr}(\mathsf R\Sigma_T)$.
\end{proof}

A central limit theorem for the full energy vector with covariance $\Sigma$ implies \eqref{eq:energy-quotient-clt} with $\Sigma_T=\Pi_T\Sigma\Pi_T$. Since $\mathsf R$ is zero on the constraint row space, the covariance and trace formulas may use $\Sigma$ directly. Conversely, an error entirely in that row space leaves the target unchanged even for finite $N$.

The limiting objective loss generally follows a weighted chi-square distribution. If $\lambda_j$ are the nonzero eigenvalues of
$\Sigma_T^{1/2}\mathsf R\Sigma_T^{1/2}$, it equals in distribution
$(2\tau)^{-1}\sum_j\lambda_j U_j^2$ for independent $U_j\sim\mathcal N(0,1)$.
A sufficient condition for the expectation limit is
$\sup_N\E\|\sqrt N h_N\|^{2+\kappa}<\infty$ for some $\kappa>0$:
the finite quadratic bound controls the scaled objective loss by a constant times $\|\sqrt N h_N\|^2$, which gives uniform integrability.

For a fixed statistic $f$ with $f^\top\mathsf R\Sigma_T\mathsf R f>0$, consistent estimators of $\mathsf R$ and $\Sigma_T$ also give the usual asymptotic Wald interval with variance
$f^\top \mathsf R\Sigma_T\mathsf R f/(N\tau^2)$. This interval concerns uncertainty in the estimated population target. The empirical tables instead report standard deviations across training seeds.

\subsection{Allocating noisy energy measurements}
\label{app:energy-allocation}
The asymptotic law gives a sampling criterion when measurements can be requested at specified leaves. We state this measurement model explicitly; it is not an assumption about the deterministic benchmark verifiers. At each leaf $\xi$, suppose one can request independent identically distributed bounded measurements $X_{\xi j}$ with
$\E X_{\xi j}=E_\xi$ and variance $\sigma_\xi^2$. Samples are also independent across leaves. Use their mean for $\widehat E_\xi$ and deterministic sample counts $m_\xi$ satisfying $\sum_\xi m_\xi=N$ and $m_\xi/N\to w_\xi>0$. Then
\[
 \sqrt N(\widehat E-E)\Rightarrow
 \mathcal N\!\left(0,\operatorname{diag}(\sigma_\xi^2/w_\xi)\right).
\]
Because the measurements are bounded and every limiting sampling fraction is positive, the scaled errors have uniformly bounded fourth moments. The expectation conclusion of Theorem~\ref{thm:causal-energy-clt} therefore applies.

\begin{proposition}[Oracle allocation in the causal entropy metric]
\label{prop:causal-energy-allocation}
Under this measurement model,
\begin{equation}
 \lim_{N\to\infty}N\,\E[J_E(p_E)-J_E(p_{\widehat E})]
 =\frac1{2\tau}\sum_\xi\frac{\sigma_\xi^2\mathsf R_{\xi\xi}}{w_\xi}.
 \label{eq:energy-allocation-risk}
\end{equation}
Write $a_\xi=\sigma_\xi\sqrt{\mathsf R_{\xi\xi}}$ and $A_*=\sum_\xi a_\xi$.
If every $a_\xi>0$, the unique minimizing allocation is
\begin{equation}
 w_\xi^*=\frac{a_\xi}{A_*},\qquad
 \inf_w\lim_{N\to\infty}N\,\E[J_E(p_E)-J_E(p_{\widehat E})]
 =\frac{A_*^2}{2\tau}.
 \label{eq:energy-oracle-allocation}
\end{equation}
If some $a_\xi=0$ and $A_*>0$, the same value is the infimum over strictly positive fractions and is attained by allocating asymptotically only to the positive-$a_\xi$ coordinates, with the zero-coordinate treatment below.
\end{proposition}
\begin{proof}
Substituting the diagonal covariance into the trace formula gives the risk expression. To justify convergence of expectations directly, consider the centered bounded measurements $Y_{\xi j}=X_{\xi j}-E_\xi$. They satisfy
\[
 \E\left(\frac{\sqrt N}{m_\xi}\sum_{j=1}^{m_\xi}Y_{\xi j}\right)^4
 =\frac{N^2}{m_\xi^4}
 \left[m_\xi\E Y_{\xi1}^4+
       3m_\xi(m_\xi-1)\sigma_\xi^4\right]=O(1).
\]
There are finitely many coordinates, so the required moment bound follows.
Cauchy--Schwarz gives
$(\sum_\xi a_\xi)^2\le(\sum_\xi a_\xi^2/w_\xi)(\sum_\xi w_\xi)$,
with equality precisely at $w_\xi\propto a_\xi$ when all $a_\xi>0$.
If some coefficients are zero, assigning positive sampling fractions to those coordinates reduces the fraction available to the active set. The allocation that concentrates on the active set lies on the boundary, so its risk is an infimum over the strictly positive simplex.
\end{proof}

\paragraph{Zero sensitivity is an exact property.}
Because $\mathsf R$ is positive semidefinite,
\[
 \mathsf R_{\xi\xi}=0
 \ \Longleftrightarrow\ \mathsf R e_\xi=0
 \ \Longleftrightarrow\ e_\xi\in\operatorname{range}(B^\top),
\]
where $e_\xi$ is the coordinate vector. Equivalently, every causal policy assigns the same probability to that leaf. Changing its energy therefore leaves the target unchanged, and that coordinate of $\widehat E$ may be assigned any fixed finite value without sampling. This characterization does not depend on the particular positive causal law used to form $\mathsf R$. When $\mathsf R_{\xi\xi}>0$ but $\sigma_\xi=0$, one measurement returns $E_\xi$ almost surely. An allocation restricted to the active set therefore uses at most a fixed number of measurements on these noiseless coordinates and no measurements on coordinates that cannot affect the target. It assigns the remaining $N-O(1)$ measurements in proportions $a_\xi/A_*$ to the active set. Applying the quotient central limit theorem after removing the coordinates with no effect proves attainment of \eqref{eq:energy-oracle-allocation}. If $A_*=0$, this procedure recovers the exact target and the objective loss is zero.

This is a Neyman-type allocation~\citep{neyman1934representative}, with sensitivity weights determined by the causal inverse-length geometry. The result assumes an oracle because $R_D(p_E)$ and the measurement variances are population quantities. It also assumes that measurements can be requested at arbitrary leaves, which need not be possible through environment rollouts. The formula therefore does not establish an adaptive rollout algorithm, and the reported experiments do not assume such an algorithm.

\subsection{A finite-confidence consequence for bounded measurements}
\label{app:energy-finite-confidence}
Under the same independent bounded model with predetermined positive counts, let each measurement range have known width $c_\xi$. For $0<\gamma<1$ and confidence level $1-\gamma$, define
\[
 r_\xi=c_\xi\sqrt{\frac{\log(2M/\gamma)}{2m_\xi}},
 \qquad r_{\max}=\max_\xi r_\xi .
\]
Hoeffding's bound~\citep{hoeffding1963probability} and a union bound imply
$|\widehat E_\xi-E_\xi|\le r_\xi$ simultaneously for all $M$ leaves with probability at least $1-\gamma$. On that event,
$\varepsilon_{\mathrm c}(\widehat E-E)\le
\operatorname{osc}(\widehat E-E)\le2r_{\max}$, so
\begin{equation}
 \|p_{\widehat E}-p_E\|_{\mathrm{TV}}
 \le\tanh\!\left(\frac{D_{\max}r_{\max}}{2\tau}\right),
 \qquad
 J_E(p_E)-J_E(p_{\widehat E})
 \le\frac{D_{\max}r_{\max}^2}{2\tau}.
 \label{eq:energy-finite-confidence}
\end{equation}
If every measurement range has width $c$ and every leaf has $m$ observations, the objective-loss bound becomes
$D_{\max}c^2\log(2M/\gamma)/(4\tau m)$.
For any bounded statistic $f$, multiply the total-variation bound by $\operatorname{osc}(f)$ to control its expectation error.

The sample counts must be fixed in advance for the stated inequality; arbitrary adaptive stopping requires a separate argument. For correlated estimates, one may combine any valid simultaneous confidence set for the energies with the deterministic quotient bound. A deterministic verifier evaluated at a fully specified leaf has zero variance across repeated calls, so repeated evaluation provides no statistical benefit under this model. Random judges, uncertain auxiliary scores, or estimated conditional feedback can create energy uncertainty. We do not assume or identify these sources of uncertainty in the existing benchmark runs.

The boundedness assumption applies to the energy measurements themselves. Bounded terminal rewards alone do not bound an energy that also contains reference log-likelihoods or other unbounded auxiliary scores. If the measurements are clipped, $E$ denotes the expectation of the clipped measurements. Any resulting bias relative to the desired energy is a separate perturbation covered by Theorem~\ref{thm:causal-energy-stability}.

%% file: sections/appendix_statistical_checks.tex
\subsection{A finite-tree check of stability and statistical risk}
\label{app:statistical-checks}
We examine the theory in a small causal system where the target can be solved to numerical precision. An initial environment variable takes values $z_0,z_1$ with probabilities $1/4,3/4$. The agent observes this variable and selects one of two terminal actions. With leaves ordered as $(z_0,a_0),(z_0,a_1),(z_1,a_0),(z_1,a_1)$, the independent constraints, reference, lengths, and energies are
\begin{align*}
 B&=\begin{pmatrix}1&1&1&1\\1&1&0&0\end{pmatrix},
 &\mathbf c&=(1,1/4)^\top,\\
 p_0&=(.10,.15,.30,.45),
 &D&=(1,3,2,8),\\
 E&=(.2,1.1,-.4,.6),
 &\tau&=1.2.
\end{align*}
The unequal lengths give different local curvatures even within each observed context. The optimized law is approximately $(.05183,.19817,.06298,.68702)$. Its probabilities of the two contexts remain exactly $1/4,3/4$. Write $\mathsf R=R_D(p_E)$ for the scaled energy-response Jacobian at this optimizer.

\begin{figure}[H]
 \centering
 \includegraphics[width=\linewidth]{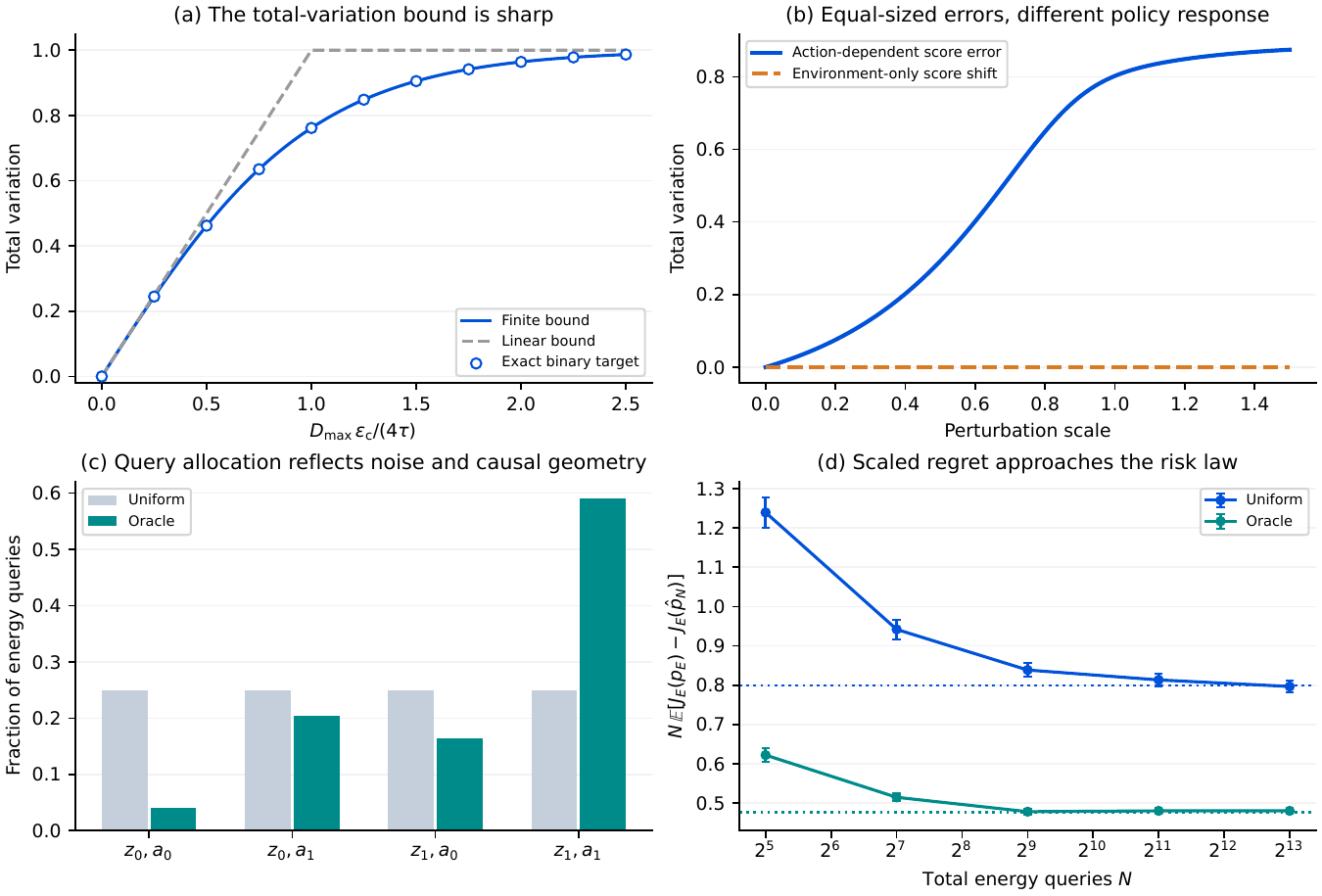}
 \caption{\textbf{Finite-tree verification of the statistical theory.}
 (a) Symmetric binary targets attain the finite total-variation bound; the linear bound is looser away from zero.
 (b) Energy perturbations with the same Euclidean norm can have different effects. A shift that depends only on the initial environment leaves the target unchanged, whereas action-dependent error changes it.
 (c) Oracle sampling fractions depend on both measurement variance and the diagonal entries of the causal response matrix.
 (d) After multiplication by the sample budget, the estimated objective loss approaches the predicted constants for uniform and oracle allocations. Bars show two Monte Carlo standard errors across 20,000 independent repetitions per point. Dotted lines show the theoretical limits. These calculations use a specified population model and are separate from the ALFWorld and AppWorld experiments.}
 \label{fig:statistical-response}
\end{figure}

\paragraph{Finite perturbations and invisible error.}
For this tree, the quotient span equals the larger of the two within-context energy ranges. Independent shifts of the context scores belong to $\operatorname{range}(B^\top)$ and therefore do not affect the target. The implementation checks 400 finite energy perturbations against the symmetrized identity, the true-objective Bregman identity, and the finite stability bounds. The maximum absolute discrepancies in the two identities are $1.34\times10^{-15}$ and $3.34\times10^{-16}$. Fifty additional shifts in the constraint row space preserve the target to $1.12\times10^{-16}$. A Jacobian computed by central differences agrees with $\mathsf R/\tau$ to $7.19\times10^{-12}$, and the matrix identities $B\mathsf R=0$ and $\mathsf R H_D\mathsf R=\mathsf R$ hold to numerical precision. A separate binary example verifies equality in the total-variation bound and the local $1/8$ objective coefficient. These numerical checks supplement the proofs; they do not establish convergence of neural training.

\paragraph{Noise, allocation, and the risk law.}
At leaf $\xi$, each oracle measurement is $X_{\xi j}=E_\xi+\sigma_\xi Z_{\xi j}$, where each $Z_{\xi j}$ independently equals $-1$ or $1$ with probability $1/2$, and $\sigma=(.2,1,.5,1.8)$. We compare uniform allocation with the oracle fractions from Proposition~\ref{prop:causal-energy-allocation}, approximately $(.04085,.20423,.16411,.59081)$. Every leaf receives a positive integer sample count that is fixed in advance and rounded to preserve the total budget. For each $N\in\{32,128,512,2048,8192\}$, we estimate the target and its true objective loss in 20,000 independent repetitions. The leading risk constants are $0.79894$ for uniform allocation and $0.47627$ for oracle allocation, a 40.4\% reduction in this constructed system. At $N=8192$, the observed scaled losses are $0.79660$ and $0.48024$. The empirical covariance matrices of $\sqrt N(p_{\widehat E}-p_E)$ have relative Frobenius errors of 0.24\% and 1.44\% against $\mathsf R\Sigma_N\mathsf R/\tau^2$, where $\Sigma_N=\operatorname{diag}(\sigma_\xi^2N/m_\xi)$ uses the actual rounded sampling fractions. Each relative error is the Frobenius norm of the covariance difference divided by the norm of the predicted covariance. The predicted improvement assumes that the oracle can query energies at specified leaves and knows the population allocation weights. It does not imply that an agent can freely sample arbitrary leaves or that the same gains occur in the benchmark training runs.

\paragraph{Numerical solution.}
Within each context, the target solver applies bisection to the logit parameter to avoid numerical cancellation when a probability is near a boundary. The population inputs, measurement model, sample budgets, and repetition counts are specified above.

%% file: sections/appendix_causal_feasibility.tex
\section{Causal Feasibility and Terminal Uncertainty}
\label{app:causal-feasibility}
Action masking identifies the probability factors controlled by the policy, but it does not make every reweighting of successful trajectories attainable. We apply the distinction between trajectory inference and stochastic control~\citep{levine2018control,pan2023stochastic} to the targets and stopped row loss used in this paper. The forward-KL projection below measures whether a reweighted trajectory distribution can be generated under the fixed environment dynamics. This projection differs from the length-weighted causal variational optimizer in Equation~\eqref{eq:causal-variational-target}.

\subsection{Backward partitions and the environment constraint}
\label{sec:causal-target}
Fix one task and a finite full-history tree. At an action node $h$, the policy selects $a$. At a chance node $c=(h,a)$, the environment selects $o$ with fixed probability $P(o\mid c)$. If the initial observation is random and has not been conditioned on, we represent it by another chance node. Let $\mathcal H_{\mathrm{act}}$ and $\mathcal H_{\mathrm{env}}$ be the sets of action and chance nodes, respectively. Remove environment edges with zero probability, and let $P_0$ be the leaf law of a reference policy $\pi_0$ that assigns positive probability to every feasible action. For finite frozen energy $E$, $\tau>0$, and any history prefix $v$, define
\begin{equation}
 Q_E(\xi)=\frac{P_0(\xi)e^{E(\xi)/\tau}}{Z_E},\quad
 Z_E=\E_{P_0}e^{E/\tau},\quad
 F_E(v)=\E_{P_0}[e^{E/\tau}\mid v].
 \label{eq:causal-target-partition}
\end{equation}
The ordinary exponential target corresponds to summed scores, $\alpha=0$. Its backward reference partitions satisfy
\begin{equation}
 F_E(\xi)=e^{E(\xi)/\tau},\qquad
 F_E(h)=\sum_a\pi_0(a\mid h)F_E(ha),\qquad
 F_E(c)=\sum_oP(o\mid c)F_E(co).
 \label{eq:causal-backward-partitions}
\end{equation}
These reference partition recursions describe the reweighted law. An admissible control policy must still retain the original chance kernels.

\begin{theorem}[Exact causal feasibility and forward-KL projection]
\label{thm:causal-target}
The conditional observation probabilities under the target are
\begin{equation}
 Q_E(o\mid c)=P(o\mid c)\frac{F_E(co)}{F_E(c)}.
 \label{eq:chance-tilt}
\end{equation}
A causal full-history policy realizes $Q_E$ if and only if
\begin{equation}
 F_E(co)=F_E(c)
 \quad\text{at every positive-probability chance transition.}
 \label{eq:chance-constancy}
\end{equation}
For every causal policy $\pi$ with leaf law $P_\pi$,
\begin{align}
 \KL(Q_E\Vert P_\pi)
 &=\mathfrak C(E)+\sum_{h\in\mathcal H_{\rm act}}Q_E(h)
       \KL\bigl(Q_E(\cdot\mid h)\Vert\pi(\cdot\mid h)\bigr),
 \label{eq:causal-kl-decomposition}\\
 \mathfrak C(E)
 &=\sum_{c\in\mathcal H_{\rm env}}Q_E(c)
       \KL\bigl(Q_E(\cdot\mid c)\Vert P(\cdot\mid c)\bigr).
 \label{eq:environment-mismatch}
\end{align}
Consequently,
\begin{equation}
 \inf_\pi\KL(Q_E\Vert P_\pi)=\mathfrak C(E),\qquad
 \pi_E(a\mid h)=\pi_0(a\mid h)\frac{F_E(ha)}{F_E(h)}
 \label{eq:causal-kl-projection}
\end{equation}
attains the infimum. The mismatch is zero exactly under Equation~\eqref{eq:chance-constancy}.
\end{theorem}
\begin{proof}
Summing the target over descendants of any prefix $v$ gives
$Q_E(v)=P_0(v)F_E(v)/Z_E$. Taking the ratio of this quantity at a child and its parent gives both Equation~\eqref{eq:chance-tilt} and
$Q_E(a\mid h)=\pi_0(a\mid h)F_E(ha)/F_E(h)$.
Every causal policy preserves the chance kernels, so target realizability requires Equation~\eqref{eq:chance-constancy}. Conversely, under that condition the policy $\pi_E$ matches every target action conditional while the environment matches every target chance conditional. Multiplying these factors along a path proves $P_{\pi_E}=Q_E$.

For a general policy $\pi$, factor $Q_E/P_\pi$ along each trajectory and take the expected log-ratio under $Q_E$. Each action node contributes its conditional action KL, weighted by the probability of visiting that node. Each chance node contributes the corresponding weighted conditional observation KL. This proves Equation~\eqref{eq:causal-kl-decomposition}. If $\pi$ assigns zero probability to an action with positive target probability, both sides are $+\infty$. Otherwise, every action term is nonnegative, and all of them vanish at $\pi_E$. Every target visitation probability is positive, so the chance terms vanish exactly when each target observation distribution agrees with the fixed environment kernel.
\end{proof}

The policy in Equation~\eqref{eq:causal-kl-projection} uses a Doob-style partition ratio at action nodes. Its observations are still generated according to $P$. Unless Equation~\eqref{eq:chance-constancy} holds, matching the target action probabilities therefore does not reproduce its leaf distribution. Restricting the policy to a neural model class can introduce approximation error beyond $\mathfrak C(E)$. This projection and its minimum KL value describe feasibility; neither is identified with the squared-loss training objective.

\paragraph{Action-normalized targets and exact action likelihoods.}
\label{cor:normalized-causal-target}
The proof requires only that the leaf reweighting factors are positive. For the normalized target in Theorem~\ref{thm:geometry}, let
\begin{equation}
 \omega_D(\xi)=\exp[D_\xi(E_\xi+b_E)/\tau],\qquad
 Q_D=P_0\omega_D,\qquad F_D(v)=\E_{P_0}[\omega_D\mid v],
 \label{eq:normalized-causal-weight}
\end{equation}
where $b_E$ is the unique constant satisfying $\E_{P_0}\omega_D=1$. Repeating the descendant-sum and chain-rule arguments with $\omega_D$ gives the feasibility condition $F_D(co)=F_D(c)$ and the projection value
$\sum_cQ_D(c)\KL(Q_D(\cdot\mid c)\Vert P(\cdot\mid c))$.
This extends the feasibility test to unequal action lengths. It does not identify $Q_D$ or its forward-KL projection with the weighted causal optimum.
If the initial history is fixed and observations are deterministic, every chance node has one child, so the feasibility condition holds automatically. More generally, the common environment probabilities cancel in the trajectory likelihood ratio, giving
\begin{equation}
 \log\frac{P_\pi(\xi)}{P_0(\xi)}
 =\sum_t\log\frac{\pi(a_t\mid h_t)}{\pi_0(a_t\mid h_t)}.
 \label{eq:masked-path-ratio}
\end{equation}
A token mask represents this exact ratio only if it covers every variable policy-decision factor. Any excluded factors must be fixed so that they cancel. Even with this correct likelihood factorization, the reweighted target must satisfy the environment constraints to be feasible.

\paragraph{Uncontrollable success.}
\label{app:uncontrollable-coin}
Suppose either of two actions is followed by the same independent $O\sim\operatorname{Bernoulli}(p)$, with $0<p<1$, and the episode ends. With uniform reference actions and energy $E=\lambda O$, $\lambda>0$, every policy succeeds with probability $p$, but
\begin{equation}
 Q_E(O=1)=q_\lambda=\frac{pe^{\lambda/\tau}}{1-p+pe^{\lambda/\tau}}>p,\qquad
 \mathfrak C(E)=\KL\bigl(\operatorname{Bernoulli}(q_\lambda)\Vert\operatorname{Bernoulli}(p)\bigr)>0.
 \label{eq:coin-causal-example}
\end{equation}
For $p=1/2$ and $\lambda/\tau=\log3$, the reweighted target assigns success probability $3/4$, with irreducible forward KL $0.1308$ nats. Reweighting successful records has therefore changed an observation probability that no action controls.

\subsection{What terminal uncertainty leaves in the squared objective}
\label{sec:causal-floor}
Let $\mathcal F$ be the sigma-field generated by the history through the last generated action, before a final random environment outcome. Fix the candidate parameters before observing this outcome. Suppose the action score $S_\theta$ is measurable with respect to $\mathcal F$, absorbing any $\mathcal F$-measurable offset into this score. For square-integrable energy $E$ and score $S_\theta$, we have
\begin{equation}
 \E\bigl[(S_\theta-E)^2\bigr]
 =\E\bigl[\Var(E\mid\mathcal F)\bigr]
  +\E\bigl[(S_\theta-\E[E\mid\mathcal F])^2\bigr].
 \label{eq:terminal-noise-floor}
\end{equation}
To prove this identity, write $E=m+\varepsilon$ with $m=\E[E\mid\mathcal F]$ and $\E[\varepsilon\mid\mathcal F]=0$. The cross term then vanishes after conditioning. In the coin example, let $U$ denote the random policy action. Then
\begin{equation}
 \inf_{\pi,c}\E_{P_\pi}
 \left[\left(\tau\log\frac{\pi(U)}{\pi_0(U)}-\lambda O+c\right)^2\right]
 =\lambda^2p(1-p),
 \label{eq:coin-square-floor}
\end{equation}
and this value is attained at $\pi=\pi_0$, $c=\lambda p$. For this variance term to give a positive lower bound after policy optimization, its expectation must be bounded away from zero uniformly over feasible policies. Variance under one policy is insufficient if another can avoid the histories that produce it.

\paragraph{The group offset uses the same terminal outcomes.}
The implemented group offset depends on the terminal outcomes, so it cannot be treated as information available before those outcomes. We instead condition on a sigma-field $\mathcal F$ containing all $K$ preterminal histories, the action scores under the fixed current and rollout policies, and the row partitions and weights. For action-token averages and a consistent partition, write
\[
 S_{ir}=\tau\ell_{ir}/L_{ir},\quad S_i=\sum_rw_{ir}S_{ir},\quad
 S_i^{\rm old}=\tau q_i^{\rm old},\quad
 b=\overline S^{\rm old}-\overline E.
\]
Let $\mathbf S=(S_1,\ldots,S_K)^\top$ and $\mathbf E=(E_1,\ldots,E_K)^\top$; bars denote averages over the $K$ episodes. Define the centering matrix $C=I-\mathbf1\mathbf1^\top/K$, the predictable energy vector $m=\E[\mathbf E\mid\mathcal F]$, and
$\Sigma=\operatorname{Cov}(\mathbf E\mid\mathcal F)$.
We do not assume that the energies are conditionally independent. Standardizing them within a group can introduce dependence.

\begin{proposition}[Terminal uncertainty under the stopped row offset]
\label{prop:stopped-row-noise}
For square-integrable $\mathbf E$ and the measurable scores and row weights above, with $w_{ir}>0$ and $\sum_rw_{ir}=1$,
\begin{align}
 \E[\mathcal L_{\rm row}\mid\mathcal F]
 &=\frac{\|C(\mathbf S-m)\|_2^2}{2K}
  +\frac{\operatorname{tr}(C\Sigma C)}{2K}\notag\\
 &\quad+\frac1{2K}\sum_{i,r}w_{ir}(S_{ir}-S_i)^2
  +\frac12(\overline S-\overline S^{\rm old})^2.
 \label{eq:stopped-row-noise}
\end{align}
The first term measures how well the centered scores fit the predictable energies. The second measures terminal uncertainty that remains after conditioning. The third measures score dispersion among rows of the same episode. The fourth measures the difference between the current policy's mean score and the rollout policy's mean score. In particular,
$\E\mathcal L_{\rm row}\ge(2K)^{-1}\E\operatorname{tr}(C\Sigma C)$.
\end{proposition}
\begin{proof}
Weighted variance within each episode gives
\[
 \mathcal L_{\rm row}
 =\frac{\|\mathbf S-\mathbf E-b\mathbf1\|^2}{2K}
  +\frac1{2K}\sum_{i,r}w_{ir}(S_{ir}-S_i)^2.
\]
Substituting $b$ decomposes the first vector as
$C(\mathbf S-\mathbf E)+(\overline S-\overline S^{\rm old})\mathbf1$.
These two vector components are orthogonal because the first has zero mean. Conditional on $\mathcal F$, the scores and weights are fixed. Expanding the remaining centered square around $m$ gives a cross term with zero conditional mean, and
$\E[\|C(\mathbf E-m)\|^2\mid\mathcal F]=\operatorname{tr}(C\Sigma C)$.
Combining these identities proves Equation~\eqref{eq:stopped-row-noise}. Every term is nonnegative, which gives the lower bound.
\end{proof}

The same orthogonality argument without row dispersion yields
\begin{equation}
 \E\frac{\|C(\mathbf S-\mathbf E)\|^2}{2K}
 =\E\frac{\|C(\mathbf S-m)\|^2}{2K}
  +\frac1{2K}\E\operatorname{tr}(C\Sigma C).
 \label{eq:group-noise-floor}
\end{equation}
For conditionally independent energies with $v_i=\Var(E_i\mid\mathcal F)$, the final term is
$(1-1/K)(2K)^{-1}\sum_i\E v_i$. For purely shared noise, $\Sigma=v\mathbf1\mathbf1^\top$, it is zero. Centering removes common uncertainty while retaining trajectory-specific terminal variation, even when the stopped offset uses those same outcomes.

These population statements fix the candidate parameters before taking the expectation. They do not rule out a flexible model fitting a particular realized batch exactly. If the candidate parameters are selected using the same terminal outcomes, the conditioning must include that selection, which can change the conditional covariance. The energy may depend on hindsight, but if the score or row representation also uses the final outcome, that information must likewise be included in the conditioning. With deterministic dynamics and a deterministic verifier given the complete preterminal history, the conditional lower bound is zero. Variation from evaluation sampling in ALFWorld or AppWorld is therefore not identified with irreducible environment randomness by this theorem.

%% file: sections/appendix_setup.tex
\section{Experimental Setup and Method Configurations}
\label{app:setup}
\subsection{Environments and evaluation units}
The ALFWorld and AppWorld experiments used a cluster of 12 nodes, each equipped with eight NVIDIA A100 GPUs (96 GPUs in total).

ALFWorld evaluations use a fixed 64-task development subset of the seen validation split and four sampled episodes per task. The reported scores refer to this subset. We evaluate the final checkpoint after ten updates with 64 training episodes per update. Each episode is allowed up to twenty turns. The stopping rule tracks steps without a new state and resets that count whenever a new state is reached. The policy generates a single action line per turn, with thinking disabled and at most 128 new tokens. We exclude the action marker and environment text, along with other masked-out tokens, when counting action tokens for normalization. The main comparisons exclude runs that used the earlier premature-stopping protocol.

AppWorld's normal evaluation contains 168 tasks and 672 sampled episodes per evaluation. The separate challenge split contains 139 tasks and 556 episodes. Each training update contains eighteen tasks and eight episodes per task. To compute success for one trained policy, we average the four binary outcomes for each task and then average the task-level rates. Training uses binary terminal task success as its reward; partial-completion scores are retained for analysis. Episodes are limited to thirty agent turns, with AppWorld's own interaction cap set to fifty.

\paragraph{Matched training budgets.}
\label{app:training-budgets}
For the AppWorld headline comparison, we evaluate methods after 50 updates on Qwen3-4B, Qwen3-8B, and Qwen3-4B-Instruct-2507, and after 25 updates on Qwen3.5-4B and Qwen3.5-9B (stored checkpoint indices 49 and 24). Each update uses 144 episodes, so methods have the same update and rollout counts within each backbone. Generated-token counts and runtime can still differ. The marked Qwen3.5-9B OPSD result comes from a single ten-update run evaluated just before collapse and is excluded from comparisons that require matched budgets. The additional instruction-model challenge evaluation uses 25 updates. Training curves show only updates with recorded rewards for all compared runs within these budgets, and update numbers start at one.

\paragraph{Reproducibility and cross-study comparisons.}
We will open-source the training implementation and configurations, with instructions for data preparation and evaluation. Cross-paper scores depend on both the evaluation subset and the rollout protocol. Our ALFWorld training and evaluation disable thinking and cap episodes at 20 turns and 128 new tokens per turn, whereas ProCeedRL documents default Qwen3 thinking mode, a 50-step embodied horizon, and a 4,096-token per-step limit~\citep[Appendix~C]{gao2026proceedrl}. For context, the Qwen3-8B baseline reported in ProCeedRL achieves 44.22\% in-distribution and 47.07\% out-of-distribution success~\citep{gao2026proceedrl}. Our scores use the 64-task seen-validation subset above, so we assess method improvements against baselines evaluated under our documented setup.

\subsection{Terminal utility and the GRPO controls}
The accompanying ALFWorld launcher uses terminal utility
\[
 R(\xi)=S(\xi)+0.10g_T+0.25\bigl(1-S(\xi)\bigr)\Phi_T,
\]
where $S(\xi)$ is binary task success, $g_T$ is the fraction of goal conditions satisfied at termination, and $\Phi_T$ is the fraction of verified subgoal phases. All terms are evaluated at termination; the subgoal term is applied only to unsuccessful episodes. The headline GRPO control includes terminal subgoal progress across all four model tiers. Additional control runs omit this term. The ALFWorld execution diagnostics also use configured GRPO, but evaluate their original full set of matched runs rather than the subset used for headline scores. We compare each method with GRPO on the same backbone and under the same rollout and reward configuration.

The ALFWorld policy-gradient baselines use an entropy coefficient of $0.001$, whereas the trajectory-balance loss has no entropy bonus. We have not separately measured the effect of this difference. In AppWorld, the documented entropy coefficient is zero for both method families.

\subsection{FlowBalance hyperparameters and scoring variants}
\label{app:variants}
\label{app:flowbalance-configurations}
FlowBalance combines an outcome-dependent energy with a squared-residual objective evaluated on action tokens. Its variants change the guidance feature and its positive coefficient. The feature is held fixed during each policy update, so gradients do not pass through its computation. We treat the choice of scoring policy and conditioning context as a categorical hyperparameter. Score aggregation, standardization, and guidance strength are additional hyperparameters. These choices preserve how the method compares episodes and fits training rows, although they can provide different information for training. FlowRL uses zero guidance weight and is reported separately as the outcome-only method.
\begin{center}
\small
\begin{tabularx}{\linewidth}{p{.24\linewidth}cX}
\toprule
Configuration & $\beta$ & Guidance definition\\
\midrule
Multi-Turn FlowRL & 0 & No guidance contribution.\\
FlowBalance with reference guidance & 0.5 & Frozen-reference action log-likelihood, summed over the action mask and standardized within the task group.\\
FlowBalance with hindsight guidance & 0.5 & Successful recorded actions rescored with a training-only preamble under a frozen rollout-policy snapshot; reference guidance otherwise.\\
FlowBalance with alternative scoring or strength & 0.5 or 0.7 & Recorded alternatives to reference-score aggregation, standardization, or the positive guidance coefficient.\\
\bottomrule
\end{tabularx}
\end{center}

\paragraph{Guidance scores and context.}
Reference guidance aggregates frozen-reference log-likelihoods over the action tokens selected by the mask. The settings use either their sum or their mean per action token. This choice defines the guidance feature and is separate from the action-log-ratio exponent $\alpha$ in \eqref{eq:action-logratio}. Equation~\eqref{eq:energy} gives the within-task standardized form used in the main comparisons. Experiments without standardization are treated as separate configurations. Hindsight guidance keeps the sampled action sequence fixed and rescores successful interactions using the configured preamble. The hindsight score is used only for successful interactions with a valid rescore; all other episodes use reference guidance. The preamble is used only to rescore training interactions; it is absent from policy rollouts and evaluation.

\paragraph{Configurations in the reported comparisons.}
The primary guided configurations use outcome scale $\eta=15$. The completed AppWorld headline comparison uses reference-guided FlowBalance with $\beta=.5$, summed reference action scores, and within-task standardization across all five reported backbones, including the instruction model. FlowRL uses $\beta=0$. Both methods average over action tokens when fitting the log-ratio. Earlier experiments with hindsight, alternative prompts, and alternative guidance scales are configurations of the same FlowBalance approach, with their settings recorded separately. They do not contribute scores to the completed reference-guided comparison. The reference-guided configuration requires neither a hindsight preamble nor a teacher-generated action trajectory.

The ALFWorld rows summarize the guided configurations with $\beta=0.5$. They do not isolate the effect of reference guidance from that of hindsight context. We therefore use the reference-guided AppWorld comparison to draw conclusions about that specific guidance source. The ALFWorld normalization ablation compares action-score aggregation within each fixed guidance configuration.

\subsection{Reporting and evaluation details}
\label{app:alfworld-reporting}
\label{app:completed-provenance}
We report three-seed means and sample standard deviations wherever available. ALFWorld uses the three highest-scoring runs per fixed configuration, or all available runs if fewer than three; Qwen3-8B GRPO and SDPO each have two. AppWorld uses the reported three-run averages. Following OPSD collapse in the Qwen3.5 AppWorld experiments, we did not extend these settings to three seeds: Qwen3.5-9B has one ten-update run evaluated just before collapse, and Qwen3.5-4B is reported as a zero-success point estimate. Standard deviations describe the retained runs.

The relative change from GRPO is $100(\mu_{\mathrm{method}}-\mu_{\mathrm{GRPO}})/\mu_{\mathrm{GRPO}}$, where $\mu$ is the mean success rate for the same model and environment. For the per-setting table entries, we use displayed means for AppWorld and unrounded means for ALFWorld. The eight-setting averages in Section~\ref{sec:intro} use displayed means throughout. The earlier single-run OPSD result has no matched-budget relative comparison.

\subsection{Additional instruction-model experiment}
\label{app:instruction-results}
Qwen3-4B-Instruct-2507 provides an additional AppWorld comparison under the matched budget above. Reference-guided FlowBalance reaches $25.30\pm0.54\%$ success, compared with $20.34\pm1.88\%$ for GRPO and $20.14\pm0.90\%$ for FlowRL. These differences are gains of 4.96 and 5.16 percentage points, respectively. Using the displayed means, FlowBalance improves on GRPO by $24.4\%$. RLSD and SDPO score $19.69\pm1.38\%$ and $11.86\pm2.16\%$. In this additional setting, guidance improves performance while outcome-only FlowRL scores slightly below the reported GRPO average. Appendices~\ref{app:all-results} and~\ref{app:cases} examine the model's reward history and execution diagnostics.

\input{tables/appworld_completed_instruction}

\subsection{Complete action-normalization ablation}
\label{app:normalization-results}
Table~\ref{tab:alf-normalization} reports every available ALFWorld comparison between action-token averaging and summation for each model and guidance setting. The available matched seeds differ between FlowRL and FlowBalance, so each row measures a change within one method. The Qwen3.5-4B improvements highlighted in the main text form part of this complete eight-row comparison. The table also includes the negative Qwen3-4B effects and intervals that cross zero. These comparisons change aggregation of the action log-ratio; they do not change aggregation of the reference score used for guidance.

\input{tables/alfworld_normalization}

\subsection{Implementation details and the row representation}
\label{app:implementation}
The ALFWorld and AppWorld launchers use AdamW with coefficients $(0.9,0.95)$, weight decay $0.1$, and global gradient clipping at $1.0$. The constant learning rate is $5\times10^{-7}$ for ALFWorld and $10^{-6}$ for AppWorld. AppWorld uses the latter rate in both parameter groups, with 144 episodes per update in the 45 FlowBalance, FlowRL, and GRPO runs in the reward analysis. Both launchers use flow coefficients $\eta=15$, $\tau=1$, and $\alpha=1$ for action-token averaging, with one optimizer step per rollout update. FlowRL sets $\beta=0$; the main guided configurations set $\beta=0.5$ and standardize scores within the task group. The completed AppWorld comparison uses the reference-guided configuration specified in Appendix~\ref{app:variants}. Table~\ref{tab:protocol} summarizes these settings alongside the comparison budgets in Appendix~\ref{app:training-budgets}.

ALFWorld training uses temperature $1.0$, top-$p=0.95$, and top-$k=20$; sampled evaluation uses temperature $0.85$ with the same truncation settings. AppWorld training uses temperature $1.0$ without top-$p$ or top-$k$ truncation; evaluation uses temperature $0.7$, top-$p=0.8$, and top-$k=20$. AppWorld allows up to 8,192 generated tokens per turn in training and evaluation, with thinking disabled, the official ReAct scaffold, and strict Python-block parsing. Its input budget is 40,960 tokens for Qwen3-4B-Instruct-2507 and both Qwen3.5 models, and 32,768 for Qwen3-4B and Qwen3-8B. Total context capacity adds the 8,192-token generation allowance to these input budgets.

ALFWorld selects parsed command tokens, excluding the action marker and special tokens. AppWorld selects generated assistant-response tokens and masks environment observations. If an AppWorld episode's final generation ends with a non-normal stop reason, the overlong filter removes its token loss while retaining its terminal reward.

The implementation uses $\max(L_i,1)$ in action-length divisors to avoid division by zero. Rows with no unmasked action tokens contribute no token loss. Equation~\eqref{eq:row-loss} includes a factor $1/2$ for analysis, while the implementation uses the unhalved squared loss. Log-probabilities from the rollout server determine the group offset, and log-probabilities from the training model determine the loss. The implementation gathers contributions across context-parallel workers and requires episodes from the same sibling group to remain on one data-parallel rank. It currently enforces data-parallel size one. This restriction comes from the implementation rather than the mathematical formulation of distributional policy learning.

AppWorld stores each episode in one merged training row. ALFWorld also merges histories, but stores an action span in an additional row when it cannot be placed exactly into the merged history. The converters retain task and episode identifiers and total action-token counts. After conversion, the flow implementation aggregates masked scores by episode, computes energies and offsets over complete task groups, and assigns these quantities to rows before policy-loss fitting. The common loss reducer gives row $r$ the action-token weight $L_{ir}/L_i$ within its episode.

Equation~\eqref{eq:row-loss} describes the weighted row surrogate under the stated token-partition and scoring conditions. Even under these conditions, independently fitting rows generally differs from fitting one complete-episode squared residual: the decomposition in Section~\ref{sec:theory} includes a within-episode score-variance penalty. The mean-versus-sum ablation changes this row objective. The mathematical correspondence also requires consistent action-token coverage, row weights, and rollout and training log-probabilities.

\subsection{Baseline objectives and interactive adaptations}
The baselines share a policy-gradient training implementation and differ in the token advantage. GRPO uses the outcome advantage. OPSD replaces it with a clipped sampled-token divergence signal. RLSD multiplies the outcome advantage by a clipped teacher-likelihood factor. The SDPO adaptation adds a teacher divergence term to the outcome advantage. Teacher contexts either restate the task goal or add privileged information. In ALFWorld, OPSD uses privileged context for Qwen3-4B and Qwen3.5-9B, RLSD for Qwen3.5-9B, and SDPO for Qwen3-4B. The remaining ALFWorld baseline configurations use goal restatement.

These comparisons use teacher log-probabilities for the sampled tokens, whereas some published implementations distill from the full set of token logits. The teacher is a snapshot of the rollout policy. For OPSD, RLSD, and SDPO, only successful episodes are eligible for teacher rescoring. Goal-restatement contexts use the task request and state that the sampled episode succeeded. Privileged contexts use terminal-state facts in ALFWorld and, when enabled, a task reference-solution plan in AppWorld. These contexts are used only during training rescoring. Baseline hyperparameters adapt the imported recipes without a separate sweep, while the flow family was developed across configurations. The evaluated OPSD and SDPO adaptations modify the advantage and can differ from the published loss implementations. The results compare the interactive adaptations evaluated here and do not establish how the original methods perform under every appropriate agentic configuration.

\paragraph{The implemented token advantages.}
For sampled action token $y_k$ in episode $i$, let $h_k$ be its conditioning history and let $s_k$ and $t_k$ be its rollout-policy and teacher log-probabilities, held fixed during the update. Set $\delta_k=s_k-t_k$. Let $c_{\mathrm{IS}}$ cap the importance ratio and $c_D$ cap the divergence estimate. With a mixture coefficient $\gamma\in[0,1]$, distinct from the action-length exponent $\alpha$, the sampled-token surrogate is
\begin{equation}
 D_k=\gamma\delta_k+(1-\gamma)\min(e^{-\delta_k},c_{\mathrm{IS}})(-\delta_k),
 \qquad \widetilde D_k=\min(D_k,c_D).
\end{equation}
We clip this divergence estimate from above only. Let $A_i$ be the episode advantage in \eqref{eq:advantage}. The RLSD mixture weight is $\lambda$, its likelihood-factor clipping width is $\epsilon_{\mathrm{RLSD}}$, and the SDPO divergence weight is $c$. Writing $\operatorname{clip}(z,a,b)=\min\{\max\{z,a\},b\}$, the advantage passed to the common policy-gradient loss is
\begin{align}
 A_k^{\mathrm{GRPO}}&=A_i, &
 A_k^{\mathrm{OPSD}}&=-\widetilde D_k,\\
 A_k^{\mathrm{RLSD}}&=A_i\bigl[(1-\lambda)+\lambda\,
 \operatorname{clip}(e^{\sign(A_i)(t_k-s_k)},1-\epsilon_{\mathrm{RLSD}},1+\epsilon_{\mathrm{RLSD}})\bigr],\nonumber\\
 A_k^{\mathrm{SDPO}}&=A_i-c\widetilde D_k.\nonumber
\end{align}
Rows without a valid teacher rescore receive zero advantage under OPSD and retain $A_i$ under RLSD and SDPO. Let $N$ be the number of episodes in the update, let $M_{ir}$ contain the unmasked token positions in a nonempty row, and set $L_{ir}=|M_{ir}|$ and $w_{ir}=L_{ir}/L_i$. With lower and upper clipping widths $\epsilon_-$ and $\epsilon_+$ and ratio $\rho_k=\pi_\theta(y_k\mid h_k)/\pold(y_k\mid h_k)$, these advantages enter the common policy-gradient surrogate,
\[
 \mathcal L_{\mathrm{PG}}
 =-\frac1N\sum_i\sum_r\frac{w_{ir}}{L_{ir}}
 \sum_{k\in M_{ir}}
 \min\!\left(\rho_k A_k,\operatorname{clip}(\rho_k,1-\epsilon_-,1+\epsilon_+)A_k\right).
\]
Each nonempty episode has total weight $1/N$, with row contributions weighted by their action-token shares. Zero-token rows contribute no token loss.

Both launchers set $(\epsilon_-,\epsilon_+)=(0.20,0.28)$. OPSD uses $\gamma=0$, $c_{\mathrm{IS}}=2$, and $c_D=0.06$. RLSD uses $\lambda=0.5$ and $\epsilon_{\mathrm{RLSD}}=0.2$. SDPO uses $\gamma=0.5$, $c_{\mathrm{IS}}=2$, $c=1$, and no upper divergence cap. Exponent arguments are clipped to $[-20,20]$ for numerical stability. These launcher settings define the sampled-token adaptations. Their divergence mixture does not equal an exact generalized Jensen--Shannon divergence, and replacing a distillation loss with a clipped advantage term need not preserve its optimization properties.

\begin{table}[t]
\centering\small
\caption{Training and evaluation settings. $T$ denotes sampling temperature. Implementation settings follow the accompanying launchers; comparison budgets refer to the reported experiments. Optimizer settings are shared across environments, with different learning rates. AppWorld uses the model-specific budgets in Appendix~\ref{app:training-budgets}; the marked OPSD exception is specified in Table~\ref{tab:cross-model-gains}.}
\label{tab:protocol}
\begin{tabularx}{\linewidth}{lXX}
\toprule
Setting & ALFWorld & AppWorld\\
\midrule
Training episodes/update & $16\times4=64$ & $18\times8=144$\\
Comparison budget & 10 updates & 50 (Qwen3); 25 (Qwen3.5)\\
Main evaluation checkpoint & After 10 updates & End of the comparison budget\\
Tasks/samples per task & 64 / 4 & Normal 168 / 4; challenge 139 / 4\\
Maximum interaction turns & 20 & 30\\
Maximum response tokens/turn & 128 & 8,192\\
Training sampling & $T=1$, top-$p=.95$, top-$k=20$ & $T=1$; no top-$p$ or top-$k$ truncation\\
Evaluation sampling & $T=.85$, top-$p=.95$, top-$k=20$ & $T=.7$, top-$p=.8$, top-$k=20$\\
Learning rate / optimizer & $5\times10^{-7}$ / AdamW & $10^{-6}$ / AdamW\\
Optimizer coefficients / decay & $(.9,.95)$ / $.1$ & $(.9,.95)$ / $.1$\\
Gradient clipping & Global norm $1.0$ & Global norm $1.0$\\
Flow energy and fit & $\eta=15$, $\tau=1$, $\alpha=1$, $\beta\in\{0,.5\}$ & $\eta=15$, $\tau=1$, $\alpha=1$, $\beta\in\{0,.5\}$\\
Entropy coefficient & Baselines $.001$; flow absent & Zero for both families\\
\bottomrule
\end{tabularx}
\end{table}

\subsection{Evidence provenance and uncertainty}
We verify the reported arithmetic against recorded task outcomes and training histories. Behavioral statistics use the evaluation populations specified with each analysis; Appendix~\ref{app:appworld-completed-diagnostics} distinguishes those populations from the headline estimates. The release described above concerns the training implementation, configurations, and preparation and evaluation instructions.

\paragraph{Qualitative records and reproducible measurements.}
The task-family, application, reliability, failure-category, and case analyses use recorded evaluation outcomes. ALFWorld's normalization diagnostics use measurements from the same eleven FlowRL and ten guided-FlowBalance pairs as the success ablation. We identify revisits by comparing logged state fingerprints. Recognized command counts include attempted commands and depend on the source parser. Appendix~\ref{app:cases} gives these definitions and specifies which evaluations contribute to each analysis. The four ALFWorld case pairs include exact action strings. The AppWorld case study uses 264 structured episode summaries containing terminal success, partial-completion scores, turns, recorded response tokens, completion-call indicators, and stop reasons. These fields support comparisons of completion behavior and interaction cost.

The figure-generation scripts verify that success and failure counts sum to the total number of evaluated rollouts for all nine AppWorld combinations of method and model. They include every selected case record and separate failures according to whether \code{complete_task} was called. Per-application means and evaluation costs use the same diagnostic episodes. Reward curves cover all 45 logged AppWorld runs and use the same runs at every displayed update. Reward changes compare the first and final five updates of each complete history. The Qwen3.5-9B panel compares the final five updates, the common recorded window across all nine runs. The ALFWorld reward analysis includes all eleven FlowRL and ten FlowBalance normalization pairs. The earlier five-seed instruction-model reliability study uses the evaluations specified in its original records. We group repeated evaluation samples by their original training seed. These analyses use existing records and require no additional environment evaluation or model training.

For $n\ge2$ common training seeds, let $y_s^{\mathrm{method}}$ and $y_s^{\mathrm{control}}$ be the seed-level measurements and let $s_\Delta$ be the sample standard deviation of their paired differences. Let $t_{n-1,0.975}$ be the 97.5th percentile of the Student-$t$ distribution with $n-1$ degrees of freedom. We compute the mean paired difference as $\overline\Delta=n^{-1}\sum_s(y_s^{\mathrm{method}}-y_s^{\mathrm{control}})$ and its descriptive 95\% interval as $\overline\Delta\pm t_{n-1,0.975}s_\Delta/\sqrt n$. These intervals summarize variation between training seeds for the fixed tasks and selected configurations. They do not adjust for configuration exploration, unequal evaluation precision, or dependence between comparisons that share a training seed. A minimum detectable effect specifies the effect size a test is designed to detect; it does not bound the effect when the test fails to reject the null hypothesis.

%% file: tables/appworld_completed_instruction.tex
\begin{table}[t]
\centering\small
\caption{\textbf{Additional AppWorld instruction-model comparison.} Each entry reports task success (\%) as mean $\pm$ sample standard deviation across three training seeds and the relative percentage change from GRPO, using the same format as Table~\ref{tab:cross-model-gains}. Appendix~\ref{app:completed-provenance} gives the reporting details.}
\label{tab:appworld-completed-instruction}
\providecommand{\headlinestat}[3]{\mbox{$#1$\,{\scriptsize\normalfont$\pm\,#2$}\,{\scriptsize\normalfont #3}}}
\setlength{\tabcolsep}{14pt}
\begin{tabular}{lc}
\toprule
Method & Qwen3-4B-Instruct-2507\\
\midrule
\method & \headlinestat{\mathbf{25.30}}{0.54}{\textcolor{green!45!black}{$(+24.4\%)$}}\\[3pt]
\flowrl & \headlinestat{20.14}{0.90}{\textcolor{red!75!black}{$(-1.0\%)$}}\\[3pt]
\addlinespace[2pt]
GRPO & \headlinestat{20.34}{1.88}{\textcolor{black!55}{$(0.0\%)$}}\\[3pt]
OPSD & \headlinestat{2.23}{2.87}{\textcolor{red!75!black}{$(-89.0\%)$}}\\[3pt]
RLSD & \headlinestat{19.69}{1.38}{\textcolor{red!75!black}{$(-3.2\%)$}}\\[3pt]
SDPO & \headlinestat{11.86}{2.16}{\textcolor{red!75!black}{$(-41.7\%)$}}\\[3pt]
\bottomrule
\end{tabular}
\end{table}

%% file: tables/alfworld_normalization.tex
\begin{table}[t]
\centering
\small
\caption{ALFWorld action-length normalization ablation. Each row compares averaging and summation of the action-token log-ratio, using all training seeds available under both settings. The effect is success with averaging minus success with summation, in percentage points (pp). Aggregation of the reference guidance score is a separate parameter. The intervals describe variation in paired differences across seeds and are not adjusted for testing multiple comparisons.}
\label{tab:alf-normalization}
\begin{tabular}{lcrrr}
\toprule
Model & $\beta$ & Pairs & Mean $-$ sum (pp) & 95\% interval \\
\midrule
Qwen3-4B & 0 & 18 & -0.78 & [-1.45, -0.11] \\
Qwen3-4B & 0.5 & 26 & -0.25 & [-0.77, +0.27] \\
Qwen3-8B & 0 & 7 & +0.47 & [-1.35, +2.30] \\
Qwen3-8B & 0.5 & 13 & +0.46 & [-0.39, +1.31] \\
Qwen3.5-4B & 0 & 11 & +3.40 & [+1.20, +5.60] \\
Qwen3.5-4B & 0.5 & 10 & +4.38 & [+3.22, +5.55] \\
Qwen3.5-9B & 0 & 47 & +0.92 & [+0.04, +1.80] \\
Qwen3.5-9B & 0.5 & 8 & +1.48 & [-1.22, +4.18] \\
\bottomrule
\end{tabular}
\end{table}

%% file: sections/appendix_dynamics_x22.tex
\Needspace{12\baselineskip}
\section{Reward Learning and Complete-Task Execution}
\label{app:all-results}
\label{app:dynamics}
We examine how reward changes during training and how the resulting policies complete multi-turn tasks. The reward curves summarize sampled training interactions. Repeated task evaluations show whether a trained policy can complete the requested workflow across several attempts. We study these quantities through AppWorld training histories and selected task executions, followed by an ALFWorld comparison that changes action-token normalization while holding the guidance setting fixed.

\subsection{Reward progression across AppWorld backbones}
\label{app:completed-training}
\begin{figure}[H]
\centering
\includegraphics[width=\linewidth]{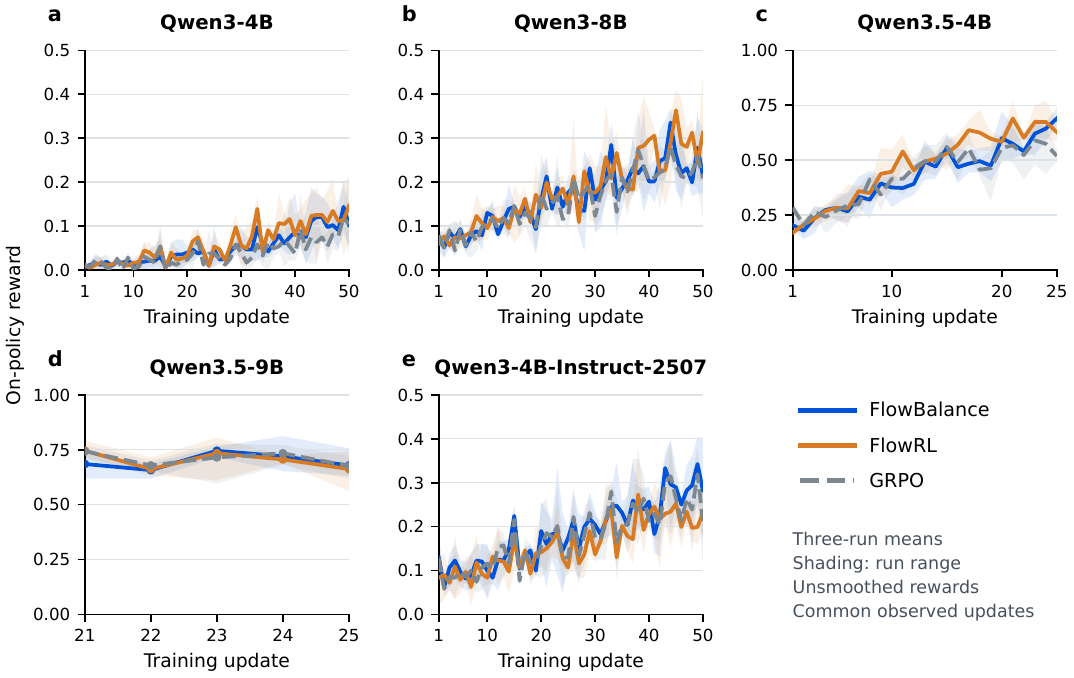}
\caption{\textbf{Reward learning across five AppWorld backbones.}
Each line shows the unsmoothed mean on-policy reward over three training runs for one method and backbone. The shaded region spans the minimum and maximum reward across those runs. Every displayed update has a recorded reward for all nine runs in its panel, and update numbers start at one. The Qwen3.5-9B panel compares the final five updates, the common recorded window across all nine runs.}
\label{fig:app-completed-training}
\end{figure}

Figure~\ref{fig:app-completed-training} shows reward histories for all five AppWorld backbones, with three recorded training runs per method. On four backbones, the histories span the training budgets specified in Appendix~\ref{app:training-budgets}. For Qwen3.5-9B, we compare the final five updates, the common recorded window across all nine runs. Every one of the \textbf{24 flow-method runs} on these four backbones has a higher mean reward over the final five updates than over the first five updates. We use these same periods to summarize each complete history. On each of the four backbones, at least one flow method has the highest mean reward over the final five updates among the three methods shown.

\Needspace{3\baselineskip}
On Qwen3.5-4B, FlowBalance's mean reward rises from \textbf{0.235 to 0.613} and FlowRL's from \textbf{0.232 to 0.653}, compared with 0.252 to 0.555 for GRPO. These values average the first five and final five updates, respectively. Both flow methods have lower mean reward than GRPO during the initial period and higher mean reward during the final period. On Qwen3-8B, FlowRL rises from 0.068 to 0.287, compared with 0.071 to 0.222 for GRPO. On the instruction model, FlowBalance rises from 0.104 to 0.290, compared with 0.090 to 0.250 for GRPO. For Qwen3.5-9B, mean reward is near 0.70 over the final five recorded updates; Appendix~\ref{app:appworld-complementarity} reports completion rates and interaction costs.

\subsection{Repeated completion across training runs}
\label{app:repeated-completion}
\begin{figure}[H]
\centering
\includegraphics[width=\linewidth]{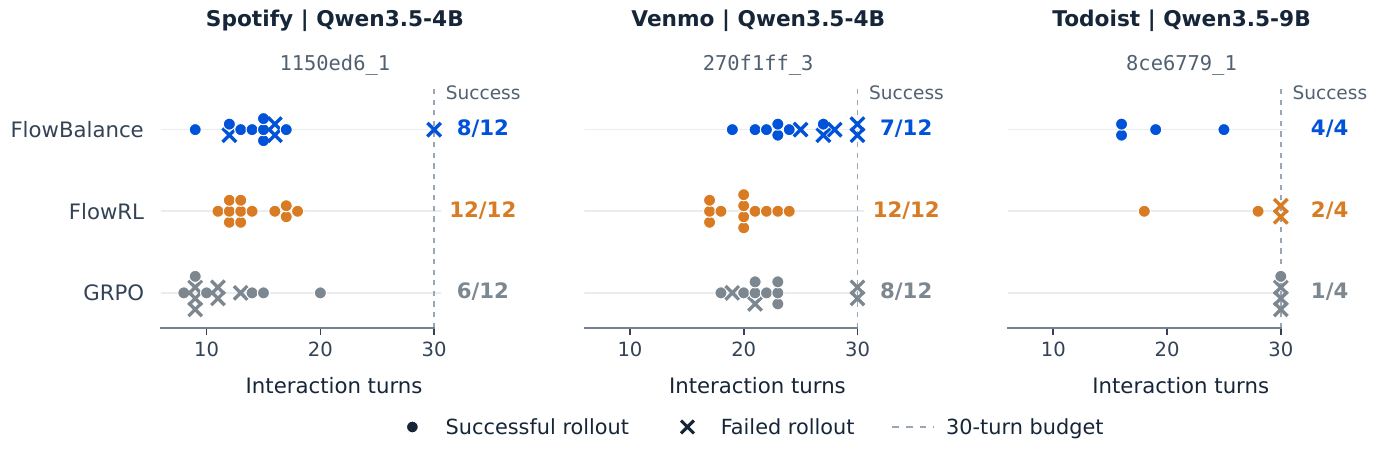}
\caption{\textbf{Repeated successful workflows and their interaction cost.}
Each marker represents one recorded rollout. Circles indicate success, and crosses indicate failure. Markers with the same turn count are stacked vertically so that each rollout remains visible. The two Qwen3.5-4B tasks use four draws under each method's three recorded training runs. The Qwen3.5-9B task uses four draws at one common training seed. We show every supplied draw for these selected tasks. The dashed line marks the 30-turn budget, and Appendix~\ref{app:qualitative-populations} specifies the evaluation samples for these cases.}
\label{fig:app-repeated-completion}
\end{figure}

The selected AppWorld cases show successful completion across repeated evaluations. On Qwen3.5-4B, FlowRL completes Spotify task \code{1150ed6_1} and Venmo task \code{270f1ff_3} in \textbf{all four draws under each of three training runs}. This gives 12/12 successes on each task, compared with 6/12 and 8/12 for GRPO. FlowBalance succeeds on 8/12 and 7/12 draws, respectively. Figure~\ref{fig:app-repeated-completion} shows the outcome and interaction length of every draw.

On the Venmo task, FlowRL also completes the repeated evaluations at lower interaction cost. Across the twelve draws, it uses \textbf{29.6\% fewer recorded response tokens} than GRPO and reduces mean interaction length from 22.6 to 19.9 turns. On Spotify, FlowRL completes all twelve attempts despite differences in interaction length. In both examples, success is determined by the terminal task checks.

On Qwen3.5-9B Todoist task \code{8ce6779_1}, FlowBalance completes all four draws in \textbf{16--25 turns}. GRPO reaches the 30-turn limit on every draw and succeeds once. Its three unsuccessful draws stop without a completion call and receive a partial-completion score of $\approx4/9$. On Phone task \code{b9c5c9a_1}, FlowBalance again succeeds in all four draws, compared with one for GRPO. Two of GRPO's unsuccessful draws call completion with a partial-completion score of $\approx6/7$. These records illustrate the execution requirement rewarded by the outcome-based objective: the agent must satisfy the full set of task checks to complete the task successfully.

The full diagnostic evaluation also shows more successful completions at lower interaction cost. Across the 2,016 Qwen3.5-9B rollouts per method, FlowBalance produces 54 more successes than GRPO and reduces episodes reaching the turn cap from 315 to 217. Its total interaction turns per successful rollout fall by \textbf{11.9\%}, including turns spent on unsuccessful attempts. Appendix~\ref{app:appworld-complementarity} reports turn and response-token costs for every method and model in the diagnostic evaluation.

\subsection{Action normalization improves training utility and task success}
\label{app:alf-training-diagnostics}
\begin{figure}[H]
\centering
\includegraphics[width=\linewidth]{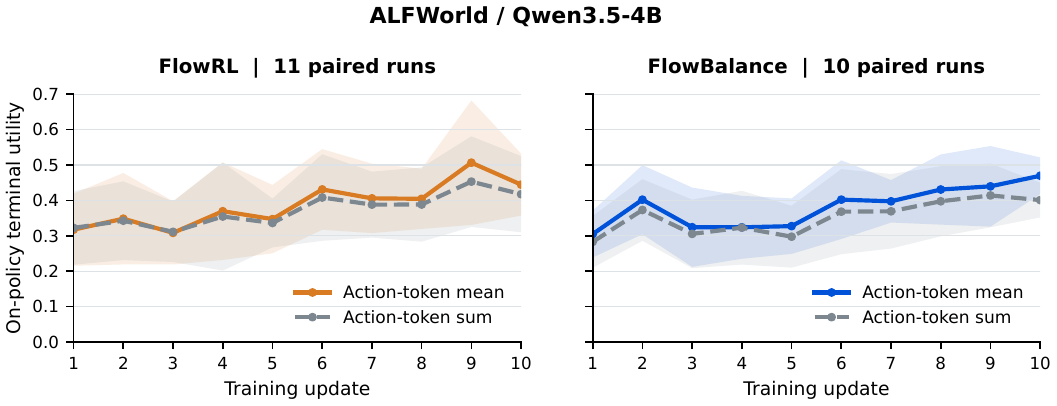}
\caption{\textbf{Action-token averaging improves utility during the final training updates in matched ALFWorld runs.}
All eleven FlowRL and ten FlowBalance pairs contribute at every update on Qwen3.5-4B. Each pair compares averaging and summation at the same training seed and guidance setting. Both panels show terminal training utility. Lines give the mean across runs with equal weight for each run, and shading shows one sample standard deviation. Table~\ref{tab:alf-normalization} reports task success for the same matched training runs.}
\label{fig:alf-training-diagnostics}
\end{figure}

The ALFWorld/Qwen3.5-4B comparison changes how action-token log-ratios are aggregated while holding the guidance setting fixed. Figure~\ref{fig:alf-training-diagnostics} uses the same eleven FlowRL and ten FlowBalance matched run pairs at every training update. Over the final five updates, averaging increases mean terminal training utility by \textbf{0.0275} for FlowRL and \textbf{0.0380} for FlowBalance relative to summation. Averaging gives higher utility in eight of eleven FlowRL pairs and nine of ten FlowBalance pairs.

In the separate task evaluation, averaging improves success by \textbf{3.40 percentage points} for FlowRL and \textbf{4.38 points} for FlowBalance relative to summation. Episodes also revisit fewer recorded states. A selected case illustrates how task completion can differ after identical initial actions: after the same first ten commands, normalized FlowBalance places both requested bottles on the shelf in eighteen commands, while the summed configuration remains unsuccessful after twenty (Figure~\ref{fig:normalization-prefix-case}). The matched comparison measures the effect of normalization on reward and task success, while the recorded commands illustrate the actions required to complete the task. The row analysis in Section~\ref{sec:theory} explains how action-token weighting and episode segmentation affect the fitted objective.

\subsection{Completion on the challenge split}
The additional instruction-model challenge evaluation compares reference-guided FlowBalance and GRPO at one common training seed on 139 tasks, with four draws per task and the training budget specified in Appendix~\ref{app:training-budgets}. FlowBalance increases success from \textbf{5.04\% to 7.73\%}. The fraction of tasks with at least one successful draw increases from \textbf{8.63\% to 15.83\%}. This comparison extends the completion results to the supplied challenge tasks and is based on a single pair of trained policies.
\FloatBarrier

%% file: sections/appendix_qualitative.tex
\section{Execution Analysis and Case Studies}
\label{app:cases}
\subsection{Populations and example selection}
\label{app:qualitative-populations}
We use ALFWorld/Qwen3.5-4B as a focused setting for extensive qualitative and behavioral analysis. The larger set of repeated runs supports this detailed study; we do not seek the same level of qualitative coverage for every model--environment setting. The primary comparison uses Multi-Turn FlowRL and configured GRPO at checkpoint 9. It uses nine common training seeds and 64 tasks, giving 576 combinations of task and training seed. Repeated evaluations provide 6,144 FlowRL episodes and 3,072 GRPO episodes. We average the repeated outcomes for each task and training seed before comparing success rates. FlowRL improves success for 155 combinations, lowers it for 99, and ties GRPO for 322. An earlier AppWorld diagnostic compares reference-guided FlowBalance with GRPO on Qwen3-4B-Instruct-2507. It uses five common seeds, 168 tasks, and four evaluation samples per task and seed. The resulting 840 combinations contain 3,360 episodes per method. FlowBalance improves success for 171 combinations, lowers it for 157, and ties GRPO for 512. We use this earlier five-seed evaluation only for the reliability analysis below, separately from the headline averages. The completed AppWorld execution analysis covers the instruction model and both Qwen3.5 tiers, with 2,016 episodes per method and tier. Additional tasks and repeated episodes do not increase the number of independent training runs.

For the ALFWorld cases, we select the training run with the median improvement over GRPO and then select two tasks with the largest improvements and two with the largest declines within that run. The displayed trace is the first sampled episode from the first evaluation repetition, while success frequencies use every recorded repetition. The four ALFWorld cases comprise 48 episode records. The completed AppWorld case analysis uses 264 structured episode summaries. These cover seven Qwen3.5-9B tasks with four draws per method at one common training seed and five Qwen3.5-4B tasks with twelve draws per method across three seeds. The selected cases illustrate differences in execution and outcome; they do not estimate how frequently each behavior occurs. The AppWorld summaries contain terminal success, partial-completion scores, interaction turns, recorded response tokens, completion-call indicators, and stop reasons. We use these fields to compare completion behavior and interaction cost.

\subsection{Where success changes}
\label{app:qualitative-reliability}
We use GRPO's success rate to group tasks by control reliability. For task $j$ and training seed $s$, let $\widehat p_{j,-s}$ be GRPO's mean success rate over the other training seeds. We assign the reliability group using this rate and then compare the methods' outcomes in seed $s$. This procedure uses different control observations to assign the group and to measure the success difference. Groups can still be statistically dependent because they share tasks and training seeds. We order the groups as low, intermediate, and high reliability. The ALFWorld boundaries are approximately 0.094 and 0.578. The boundaries for the earlier five-seed instruction-model AppWorld evaluation are 0 and 0.25, with all zero-rate tasks assigned to the low-reliability group.

\begin{figure}[H]
\centering
\includegraphics[width=.94\linewidth]{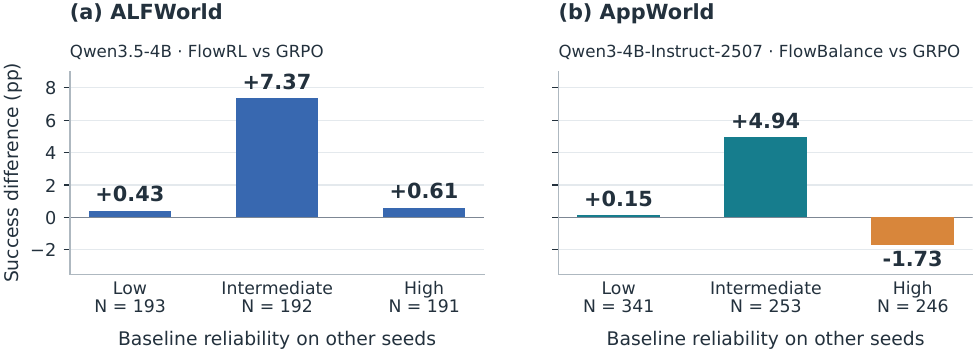}
\caption{\textbf{Gains concentrate at intermediate control reliability.} We assign each combination of task and training seed to a reliability group using GRPO success on the other seeds. The ALFWorld comparison uses nine training seeds and FlowRL. The AppWorld comparison uses the earlier five-seed instruction-model evaluation and reference-guided FlowBalance, separately from the headline averages. The counts give the number of task and seed combinations within each group, which share the underlying training runs. AppWorld's lowest-reliability group contains many tasks with zero estimated GRPO success.}
\label{fig:difficulty}
\end{figure}

\begin{figure}[H]
\centering
\includegraphics[width=\linewidth]{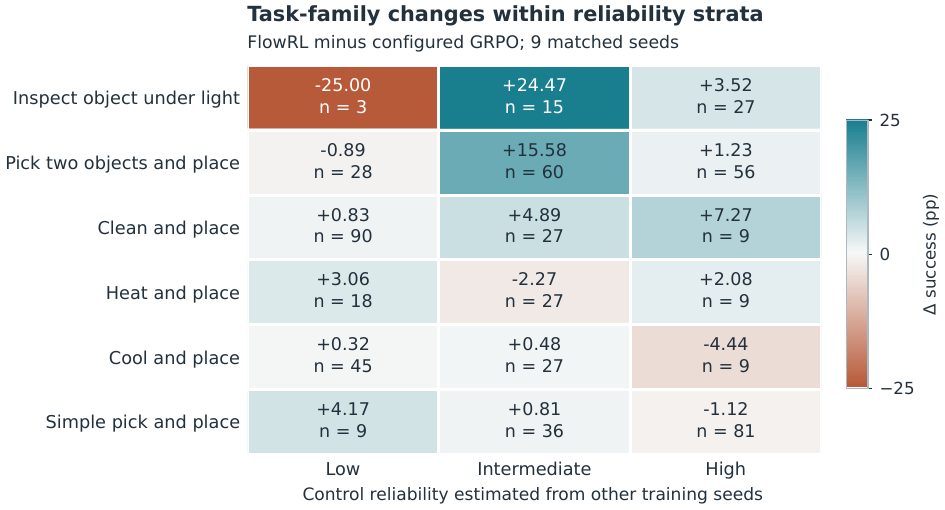}
\caption{\textbf{ALFWorld success changes within task families.} Each entry gives the difference in success between FlowRL and configured GRPO, together with the number of task and seed combinations. The figure shows all six task families and all three reliability groups, which are defined using GRPO outcomes from other training seeds. The counts describe the evaluations within each group; repeated tasks share the same trained policies.}
\label{fig:alf-goal-reliability}
\end{figure}

\paragraph{ALFWorld task requirements.}
The largest gains occur in tasks that require inspecting an object under a light ($+8.60$ percentage points across 45 task and seed combinations) and placing two objects ($+6.80$ across 144 combinations). Clean-and-place success improves by 2.16 points across 126 combinations. Heat-and-place changes by $+0.23$ points across 54 combinations, cool-and-place by $-0.15$ across 81, and simple placement by $-0.19$ across 126. Figure~\ref{fig:alf-goal-reliability} further separates each of the six task families by control reliability. Within the intermediate-reliability group, light-inspection and two-object success improve by 24.47 and 15.58 points across 15 and 60 combinations, respectively. Some subgroups are small: the lowest-reliability light-inspection group contains only three combinations of task and seed. Their sizes should therefore be considered when comparing subgroup estimates.

\subsection{Action normalization and recorded behavior}
\label{app:normalization-behavior}
The normalization comparison uses eleven FlowRL and ten FlowBalance seed pairs. Each pair compares the same method with action-token averaging and summation, separately from the GRPO comparison above. Averaging reduces the fraction of episodes that revisit a recorded state by 5.11 and 4.98 percentage points for FlowRL and FlowBalance, respectively. The fraction decreases in ten of eleven FlowRL pairs and nine of ten FlowBalance pairs. Table~\ref{tab:alf-behavior-diagnostics} also reports success, interaction length, invalid actions, and recognized manipulation commands for these runs.

To count revisits, we first record the state identifier, or fingerprint, before the episode's initial action. After each action, we count the resulting state fingerprint as a revisit if it has already appeared in the episode. This definition also counts returns that are necessary to complete a task. We pool the measurements within each training seed and then average them with equal weight for each seed. Each normalization setting has 6,912 evaluated episodes without guidance and 11,008 with guidance, including repeated evaluations of the same trained policies. These repetitions do not increase the number of independent training runs.

\input{tables/alfworld_behavior_diagnostics}

Mean episode length is nearly unchanged, while invalid actions per turn increase by 1.16 and 1.31 percentage points for FlowRL and FlowBalance, respectively. The parser recognizes take, placement, and examine commands by their command patterns, including attempts that the environment rejects. These counts therefore measure attempted actions rather than completed subgoals. The paired comparison establishes that normalization changes success and revisit frequency in these runs, but it does not establish that fewer revisits cause the success improvement.

\subsection{ALFWorld: completing required state changes}
\label{app:alf-case-atlas}
\label{app:alf-all-samples}
Table~\ref{tab:x22-alf-case-summary} reports all four tasks selected by the rule above, success frequencies across every recorded evaluation, and the interaction cost of the displayed sample. In the clean-and-place example, FlowRL takes a butterknife from countertop 4, cleans it at sinkbasin 1, and replaces it on countertop 4 in six actions. The GRPO execution visits and opens cabinets for twenty actions. Figure~\ref{fig:actions-case} shows the complete successful sequence and the action shares from the full ALFWorld diagnostic evaluation. Relative to GRPO, the shares of take and move commands increase by 3.00 and 2.40 percentage points, while examine and inventory commands decrease by 6.34 and 2.78. These frequencies measure attempted commands, including commands that do not complete a subgoal.

\input{tables/x22_alf_case_summary}

\paragraph{Omitted transformation.}
The displayed heating trace takes a tomato, moves it into and out of a microwave, and places it in a fridge without issuing a heat command. This execution fails, although FlowRL succeeds on five of its eight recorded samples for the task. The evaluation summary records two invalid actions. The displayed GRPO sample also fails after nine actions.

\paragraph{Wrong object and incomplete multiplicity.}
In the object-selection example, FlowRL repeatedly attempts \code{put cloth 1 on toiletpaperhanger 1}. GRPO succeeds by retrieving \code{toiletpaper 1} from cabinet 1 and placing it on the hanger. In the two-object case, the displayed FlowRL trace places one remote control on the ottoman and then alternates between the sofa and ottoman without taking another object. Both displayed traces fail, although two other GRPO samples succeed. These examples show that successful navigation and placement are insufficient when the agent uses the wrong object or leaves a required object unplaced.

\subsection{A shared action prefix under normalization}
\label{app:normalization-prefix-case}
\begin{figure}[H]\centering
\includegraphics[width=\linewidth]{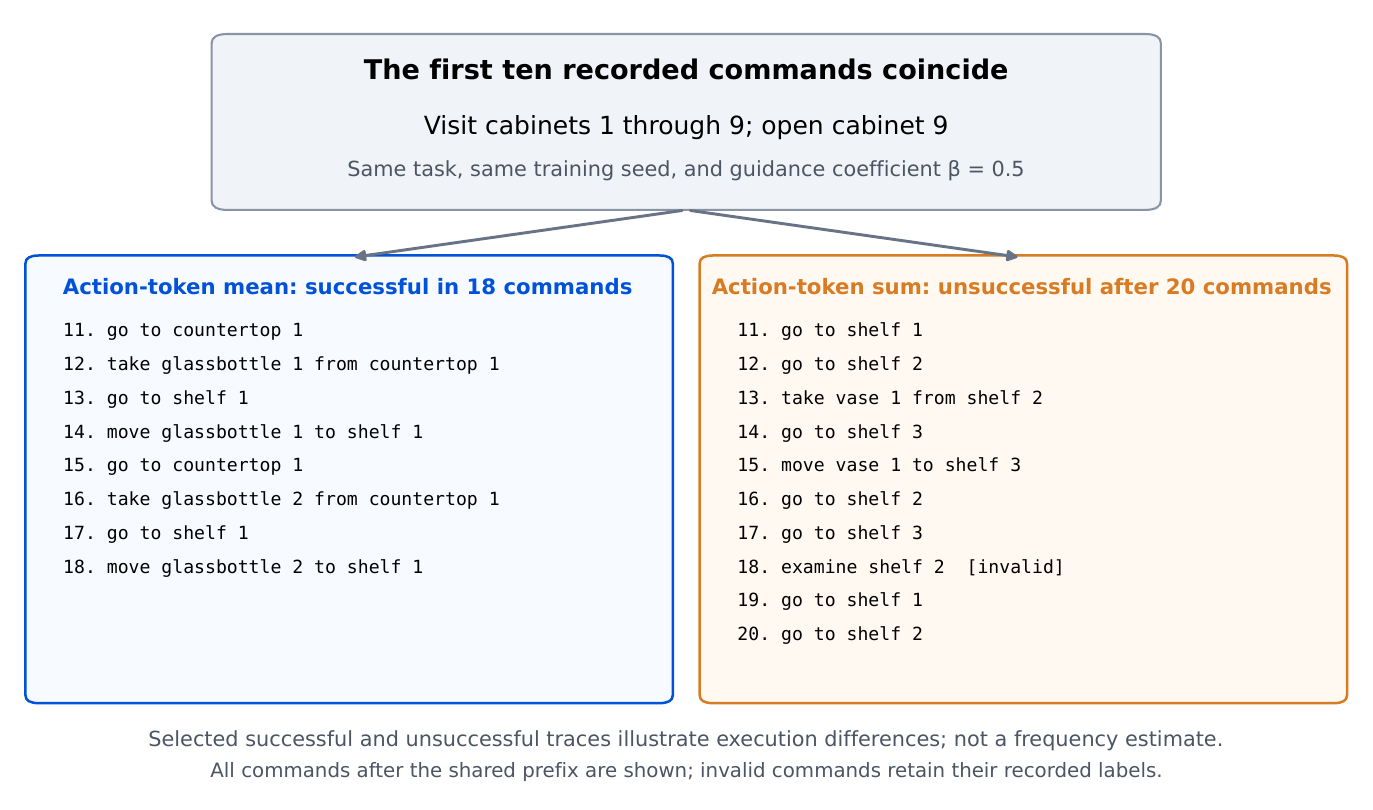}
\caption{\textbf{Shared initial actions, different task completion.} Both guided configurations use the same task and training seed. After the ten-command shared prefix, the configuration with action-token averaging completes both bottle placements. The configuration with summation moves a vase and remains unsuccessful. We show every recorded command after the prefix. The selection rule for this pair is given above.}
\label{fig:normalization-prefix-case}
\end{figure}

In the two-bottle placement example, the guided-FlowBalance traces use the same training seed and $\beta=.5$. Both begin with the same ten commands: visit cabinets 1 through 9, then open cabinet 9. The policy trained with averaged action-token log-ratios then places both glass bottles on the shelf and succeeds after eighteen commands in total. The policy trained with summed log-ratios visits shelves and moves a vase, remaining unsuccessful after twenty commands. Figure~\ref{fig:normalization-prefix-case} shows every command after the common prefix.

We compare a selected successful episode with averaging and an unsuccessful episode with summation from a task whose aggregate success improves under averaging. The comparison illustrates two recorded executions rather than matching their evaluation randomness. The selected pair illustrates how task completion can differ after a shared sequence of initial actions. The ten-seed comparison estimates the aggregate effect of normalization.

\paragraph{Completing the remaining light-inspection requirement.}
A second selected normalization example concerns a light-inspection task. Both FlowBalance configurations use the same training seed and begin with four identical commands: \code{go to desk 1}, \code{look}, \code{examine desk 1}, and \code{use desklamp 1}. The configuration with averaging then issues \code{take alarmclock 2 from desk 1} and succeeds in five turns. The configuration with summation continues examining the desk and alarm clock and remains unsuccessful after nine turns. Here the shared initial actions satisfy part of the light-inspection requirement. The successful continuation performs the remaining action needed to satisfy the terminal condition.

\input{sections/appendix_appworld_completed}
\FloatBarrier

%% file: tables/alfworld_behavior_diagnostics.tex
\begin{table}[H]
\centering\small
\setlength{\tabcolsep}{4pt}
\begin{tabular}{lrrc}
\toprule
Diagnostic & Sum & Action-token mean & Difference [95\% interval]\\
\midrule
\multicolumn{4}{l}{\textbf{FlowRL, $\beta=0$; 11 paired training seeds}}\\
Task success (\%) & 40.91 & 44.31 & $+3.40\;[+1.20,+5.60]$\\
Episodes with a repeated fingerprint (\%) & 54.20 & 49.09 & $-5.11\;[-7.52,-2.70]$\\
Repeated fingerprints / episode & 2.31 & 2.00 & $-0.31\;[-0.44,-0.17]$\\
Actions / episode & 13.83 & 13.93 & $+0.10\;[-0.12,+0.32]$\\
Invalid actions (\% of actions) & 5.00 & 6.16 & $+1.16\;[+0.68,+1.64]$\\
Recognized take actions / episode & 1.56 & 1.96 & $+0.40\;[+0.28,+0.52]$\\
Recognized placement actions / episode & 1.28 & 1.59 & $+0.32\;[+0.21,+0.42]$\\
Recognized examine actions / episode & 0.81 & 0.42 & $-0.39\;[-0.63,-0.15]$\\
\midrule
\multicolumn{4}{l}{\textbf{FlowBalance, $\beta=0.5$; 10 paired training seeds}}\\
Task success (\%) & 39.75 & 44.14 & $+4.38\;[+3.22,+5.55]$\\
Episodes with a repeated fingerprint (\%) & 54.56 & 49.57 & $-4.98\;[-7.47,-2.50]$\\
Repeated fingerprints / episode & 2.30 & 2.01 & $-0.29\;[-0.43,-0.15]$\\
Actions / episode & 14.01 & 13.99 & $-0.01\;[-0.16,+0.13]$\\
Invalid actions (\% of actions) & 4.57 & 5.88 & $+1.31\;[+0.76,+1.87]$\\
Recognized take actions / episode & 1.56 & 1.91 & $+0.35\;[+0.23,+0.47]$\\
Recognized placement actions / episode & 1.28 & 1.57 & $+0.29\;[+0.20,+0.38]$\\
Recognized examine actions / episode & 0.74 & 0.54 & $-0.20\;[-0.40,-0.01]$\\
\bottomrule
\end{tabular}
\caption{\textbf{Behavior under action-token normalization on ALFWorld/Qwen3.5-4B.} We compare all common training seeds separately for each guidance setting. Measurements are pooled across repeated evaluations within each seed, after which means and paired differences assign equal weight to each seed. Differences are action-token mean minus sum; differences between percentages are measured in percentage points. Descriptive intervals use the Student-$t$ distribution on paired seed differences without adjustment for multiple comparisons. Each normalization setting contains 6,912 episodes at $\beta=0$ and 11,008 at $\beta=0.5$. A repeated fingerprint is a logged post-action state identifier that appeared earlier in the same episode, including returns needed to complete the task. Recognized action counts include valid and invalid attempts that match the source parser's command patterns. These counts do not verify that a subgoal was completed.}
\label{tab:alf-behavior-diagnostics}
\end{table}

%% file: tables/x22_alf_case_summary.tex
\begin{table}[H]
\centering\small
\setlength{\tabcolsep}{4pt}
\begin{tabularx}{\linewidth}{Xccccc}
\toprule
Task / source identifier & \multicolumn{2}{c}{Successes / draws} & \multicolumn{2}{c}{Actions / invalid} & Outcome\\
 & FlowRL & GRPO & FlowRL & GRPO & (FR / G)\\
\midrule
Clean and place\newline\texttt{105559\_983897} & 5/8 & 0/4 & 6 / 0 & 20 / 1 & S / F\\
Heat and place\newline\texttt{020200\_054379} & 5/8 & 0/4 & 20 / 2 & 9 / 0 & F / F\\
Object-selection regression\newline\texttt{122858\_883968} & 2/8 & 3/4 & 17 / 4 & 8 / 0 & F / S\\
Two-object placement\newline\texttt{182952\_858723} & 0/8 & 2/4 & 11 / 0 & 20 / 2 & F / F\\
\bottomrule
\end{tabularx}
\caption{\textbf{All four ALFWorld cases with repeated-outcome context.} FlowRL and configured GRPO use the same training seed. Success frequencies include all eight FlowRL episodes and four GRPO episodes per task. Action counts, invalid-action counts, and S/F (success/failure) describe the first sampled episode from the first evaluation repetition; FR/G denotes FlowRL/GRPO. Source IDs have the prefix \texttt{trial\_T20190909\_} in the first two rows, \texttt{trial\_T20190908\_} in the third, and \texttt{trial\_T20190906\_} in the fourth. The selected traces illustrate execution differences; the success frequencies use all recorded outcomes for these tasks and training runs.}
\label{tab:x22-alf-case-summary}
\end{table}

%% file: sections/appendix_appworld_completed.tex
\subsection{Completed AppWorld diagnostics}
\label{app:appworld-completed-diagnostics}
\label{app:appworld-behavior-tiers}
\label{app:appworld-failure-accounting}

\paragraph{Evaluation populations.}
The completed execution analysis covers Qwen3.5-4B, Qwen3.5-9B, and Qwen3-4B-Instruct-2507. For each method and model, we evaluate 168 tasks with four draws per task and three training seeds, giving 2,016 rollouts. The success counts, application averages, failure categories, and costs below all use these evaluations. These evaluation populations give 57.19\% success for Qwen3.5-4B FlowBalance and 21.63\% for instruction-model GRPO, compared with headline estimates of 57.79\% and 20.34\%, respectively. We compute the behavioral statistics below from the stated episodes and retain the headline estimates in the performance tables.

\paragraph{Failure categories.}
A failure with a completion call has zero task success and at least one
recorded call to the completion API. A failure without a completion call
has zero task success and no recorded call.
Every unsuccessful rollout belongs to exactly one category. These
categories describe completion behavior without identifying a unique
cause of failure. A failure with a completion call can reflect more than
an early stopping decision. A failure without a completion call can occur
before the turn limit.
Let $S_m$ be the number of successful rollouts under method $m$. Let
$F_{m,C}$ count its failed rollouts with a completion call and
$F_{m,\neg C}$ count its failed rollouts without one.
When the methods have the same number of evaluated rollouts, their success counts satisfy
\begin{equation}
  S_m-S_{\mathrm{GRPO}}
  = \bigl(F_{\mathrm{GRPO},C}-F_{m,C}\bigr)
    + \bigl(F_{\mathrm{GRPO},\neg C}-F_{m,\neg C}\bigr).
\end{equation}
Figure~\ref{fig:app-completed-failures} uses this identity to show how changes
in the two failure counts account for the success difference.
For the instruction model, FlowBalance has 97 fewer failures with a
completion call and 23 more failures without one, giving 74 additional
successes over GRPO in the diagnostic evaluation. FlowRL has 29 more
failures with a completion call and one more failure without a completion
call than GRPO.

\subsection{AppWorld: complementary routes to task completion}
\label{app:appworld-case-atlas}
\begin{figure}[H]
  \centering
  \includegraphics[width=\linewidth]{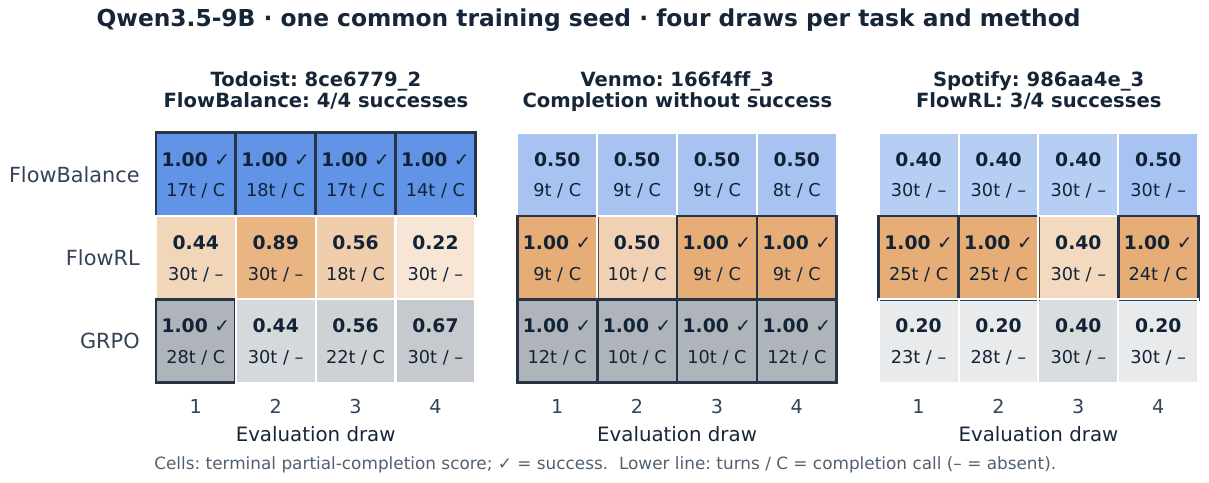}
  \caption{\textbf{FlowBalance and FlowRL complete complementary workflows.}
  We evaluate each of three selected Qwen3.5-9B tasks with four draws at one
  common training seed. Each entry shows the terminal partial-completion
  score and turn count. A check mark and dark border indicate success,
  and C indicates a completion call. The examples show successful
  FlowBalance executions, unsuccessful executions that call completion,
  and successful FlowRL executions. These selected cases do not estimate
  how often each behavior occurs. Draw numbers identify recorded samples;
  equal draw numbers across methods do not imply the same evaluation
  randomness.}
  \label{fig:app-completed-cases}
\end{figure}

Figure~\ref{fig:app-completed-cases} shows all four recorded draws
for three selected Qwen3.5-9B tasks at one common training seed.
On Todoist task \texttt{8ce6779\_2}, FlowBalance succeeds on all four draws
in 14--18 turns, compared with zero successes for FlowRL and one for GRPO.
On Venmo task \texttt{166f4ff\_3}, every FlowBalance draw calls completion
after 8--9 turns but receives a partial-completion score of only 0.5.
FlowRL and GRPO succeed on three and four draws, respectively.
On Spotify task \texttt{986aa4e\_3}, FlowRL succeeds on three draws in
24--25 turns, while FlowBalance and GRPO succeed on none.
The examples show why task-state verification, completion decisions, and
continued interaction must be considered together. They also motivate
reporting FlowRL and FlowBalance as separate methods, since each completes
some tasks that the other does not.

\begin{figure}[H]
  \centering
  \includegraphics[width=.95\linewidth]{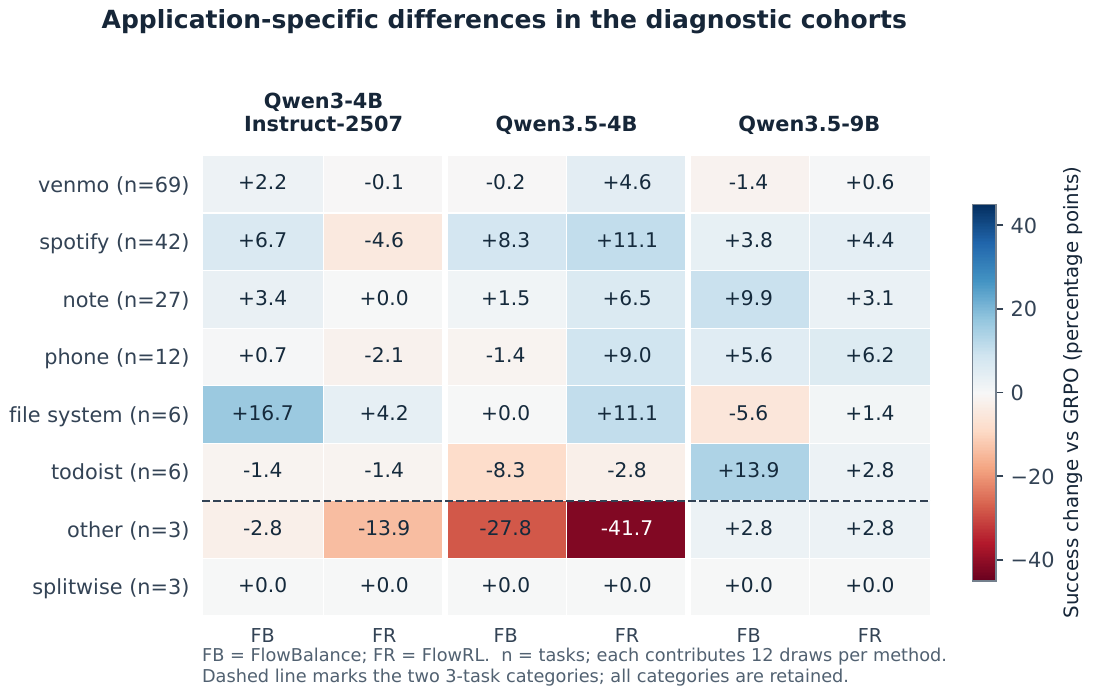}
  \caption{\textbf{Application-level success changes in the execution analysis.}
  Each entry gives the percentage-point change from GRPO using the same
  model and application group. Every task contributes 12 evaluation draws
  per method. Counts beside the row labels are numbers of tasks, not
  rollouts. All eight groups are shown. The dashed line separates the
  two three-task groups from larger groups. FB and FR denote FlowBalance
  and FlowRL. Appendix~\ref{app:appworld-completed-diagnostics} describes
  the evaluations used to compute these rates.}
  \label{fig:appworld-completed-per-app}
\end{figure}

\paragraph{Application coverage.}
Figure~\ref{fig:appworld-completed-per-app} reports all eight application
groups and their task counts.
On Qwen3.5-9B, FlowRL improves success in seven groups and ties GRPO on
Splitwise. FlowBalance's largest gains over GRPO occur on Todoist and Note.
It produces ten additional successes among 72 draws on Todoist and 32
among 324 on Note, corresponding to gains of 13.89 and 9.88 percentage points.
On Qwen3.5-4B, FlowRL improves Spotify, Venmo, Note, Phone, and File System,
including 11.11-point gains on both Spotify and File System and a
9.03-point gain on Phone.
The figure shows the success change for every application group, including
groups where success decreases. The displayed task counts identify the
two groups that contain only three tasks each.

\subsection{Complementary completion and evaluation cost}
\label{app:appworld-complementarity}
To quantify which tasks each method completes consistently, we count tasks
with at least six successes among their twelve diagnostic draws. On
Qwen3.5-4B, 3 tasks meet this threshold only for FlowBalance, 21 only for
FlowRL, 96 for both methods, and 48 for neither. On Qwen3.5-9B, 4 tasks
meet it only for FlowBalance, 5 only for FlowRL, 126 for both, and 33 for
neither. On the instruction model, 13 tasks meet it only for FlowBalance,
6 only for FlowRL, 28 for both, and 121 for neither. Each method therefore
meets the threshold on tasks where the other falls below it. A task below
the threshold can still have successful draws.

\begin{figure}[H]
  \centering
  \includegraphics[width=\linewidth]{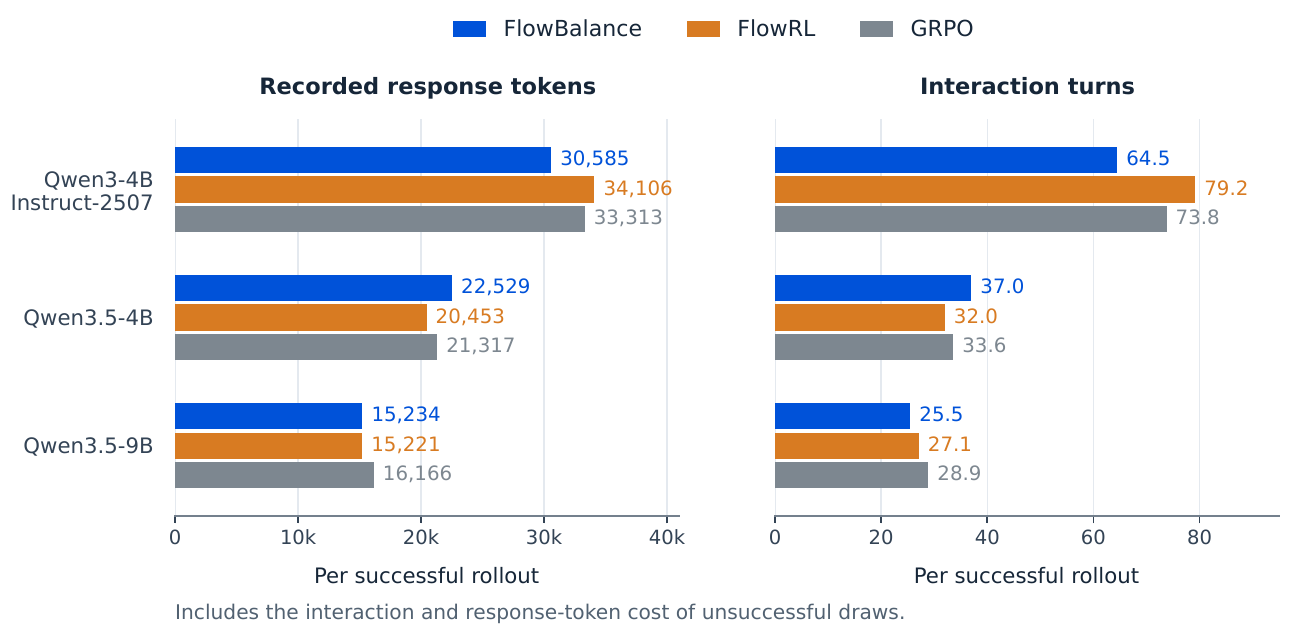}
  \caption{\textbf{Measured evaluation cost per successful rollout.}
  Total recorded response tokens (left) and interaction turns (right)
  across all 2,016 diagnostic rollouts are divided by the number of
  successful rollouts for each method and model. Both measures include
  the tokens and turns spent on unsuccessful draws. Lower values indicate
  less measured evaluation cost per successful rollout. All three methods and all three
  diagnostic backbones are shown.}
  \label{fig:appworld-execution-cost}
\end{figure}

\paragraph{Interaction and response-token cost.}
We divide total recorded response tokens or interaction turns across all
diagnostic rollouts by the number of successful rollouts. Both measures
include unsuccessful draws. Recorded response tokens count the interaction transcript after the initial prompt through the last assistant response, including intermediate environment observations and chat-format tokens.
Figure~\ref{fig:appworld-execution-cost} reports both costs for every
method and model in the diagnostic evaluation.
On Qwen3.5-9B, FlowBalance reduces response tokens per successful rollout
from 16,166 to 15,234 and interaction turns per successful rollout from
28.88 to 25.45 relative to GRPO. These are reductions of
\textbf{5.8\%} and \textbf{11.9\%}.
It also reduces mean rollout length from 18.82 to 17.27 turns and the
number of episodes reaching the turn cap from 315 to 217 out of 2,016.
The number of successful rollouts increases from 1,314 to 1,368.
The benefit therefore combines more successful rollouts with less interaction.

Relative to GRPO, FlowRL lowers response tokens per successful rollout on both Qwen3.5
tiers: from 21,317 to 20,453 on 4B and from 16,166 to 15,221 on 9B.
On the instruction model, FlowBalance reduces the same cost from 33,313
to 30,585, an improvement of \textbf{8.2\%} over GRPO.
These ratios measure recorded response tokens and interaction turns
during evaluation. They exclude the initial prompt, training cost, and wall-clock time.

\paragraph{Additional selected task outcomes.}
The completed case analysis contains 264 detailed episode records.
Seven Qwen3.5-9B tasks have four draws per method at one common training seed.
Five Qwen3.5-4B tasks have 12 draws per method across three recorded
training seeds.
Among the additional 9B examples, Todoist \texttt{8ce6779\_1} has
4/4, 2/4, and 1/4 successes for FlowBalance, FlowRL, and GRPO, respectively.
Note \texttt{d194965\_3} has 3/4, 0/4, and 2/4 successes for the same methods,
and Phone \texttt{b9c5c9a\_1} has 4/4, 3/4, and 1/4.
For Qwen3.5-4B, FlowRL succeeds on all four draws under each of three
training runs on Spotify \texttt{1150ed6\_1} and Venmo
\texttt{270f1ff\_3}. Figure~\ref{fig:app-repeated-completion} places
these repeated outcomes alongside interaction length.
Table~\ref{tab:appworld-completed-additional-cases} reports those two tasks
and the three additional selected 4B tasks. FlowRL also succeeds on
10/12 and 8/12 draws of the two Note tasks, compared with 3/12 and
4/12 for GRPO.

\begin{table}[t]
  \centering
  \caption{\textbf{Additional Qwen3.5-4B cases.}
  Each entry gives the number of successful draws out of 12 per method,
  using four evaluations under each of three recorded training seeds.
  These selected tasks illustrate the
  FlowRL advantage within this model tier.}
  \label{tab:appworld-completed-additional-cases}
  \begin{tabular}{llccc}
    \toprule
    Application & Task & FlowBalance & FlowRL & GRPO \\
    \midrule
    Spotify & \texttt{1150ed6\_1} & 8/12 & 12/12 & 6/12 \\
    Venmo & \texttt{270f1ff\_3} & 7/12 & 12/12 & 8/12 \\
    Note & \texttt{f323bae\_1} & 5/12 & 10/12 & 3/12 \\
    Note & \texttt{6f4b9a5\_3} & 2/12 & 8/12 & 4/12 \\
    Phone & \texttt{b9c5c9a\_2} & 4/12 & 8/12 & 3/12 \\
    \bottomrule
  \end{tabular}
\end{table}

\paragraph{Training-seed-matched task changes.}
We also compare task success rates between policies trained with the same training seed. For one Qwen3.5-9B seed, FlowBalance improves success on 47 tasks, lowers it on 32, and ties GRPO on 89. FlowRL improves success on 41 tasks, lowers it on 29, and ties GRPO on 98. For another seed, FlowBalance improves and lowers success on 44 tasks each, while producing one additional successful draw overall. These counts record only the direction of the success-rate difference for each of the 168 tasks. The overall difference also depends on the size of each task's gain or decline. Evaluation draws are sampled separately under each policy.